\ifdefined\pdfminorversion\pdfminorversion=7\relax\fi
\documentclass{article}

\usepackage{microtype,graphicx,subcaption,booktabs,array,multirow,needspace}
\usepackage[hyperfootnotes=false]{hyperref}

\let\AppendixContentsLine\addcontentsline
\usepackage[preprint]{icml2027}
\ifdefined\ispreprint
  \usepackage{etoolbox}
  \hypersetup{pdfsubject={Preprint}}
  \patchcmd{\printAffiliationsAndNotice}
    {{\bf AUTHORERR: Missing \textbackslash{}icmlcorrespondingauthor.}}
    {}{}{\PackageWarning{preprint}{Check the correspondence line in the author footnote}}
\fi
\usepackage{amsmath,amssymb,mathtools,amsthm}
\usepackage[capitalize,noabbrev]{cleveref}

\theoremstyle{plain}
\newtheorem{theorem}{Theorem}[section]
\newtheorem{proposition}[theorem]{Proposition}
\newtheorem{localproposition}{Proposition}[subsection]
\crefname{localproposition}{Proposition}{Propositions}
\newtheorem{lemma}[theorem]{Lemma}
\newtheorem{corollary}[theorem]{Corollary}
\theoremstyle{definition}
\newtheorem{definition}{Definition}
\theoremstyle{remark}

\newcommand{\R}{\mathbb R}
\newcommand{\E}{\mathbb E}
\newcommand{\N}{\mathcal N}

\newcommand{\PaperTitle}{Loop Connections: Improving In-Context Learning with Layer-Wise Memory}
\newcommand{\LTproofref}[2][theorem]{%
  \AddToHookNext{env/#1/begin}{\LTlinkhead{#2}}}
\newcommand{\LTlinkhead}[1]{%
  \let\LToriginalhead\thmhead
  \def\thmhead##1##2##3{\LToriginalhead{##1}{\hyperref[#1]{##2}}{##3}}}

\newcommand{\LTcurrent}[1]{#1}
\newcommand{\LTprior}[1]{#1}
\newcommand{\LTresidualtext}[1]{#1}
\newcommand{\LTlooptext}[1]{#1}
\NewDocumentCommand{\LTstart}{O{10.5pt} O{5.2pt} m}{}
\newcommand{\LTend}[1]{}
\ifdefined\ispreprint\else\expandafter \fi

\usepackage{tikz}
\usepackage{zref-savepos,zref-abspage}
\definecolor{LTcite}{HTML}{254C8A}
\definecolor{LTinternal}{HTML}{9A3B30}
\hypersetup{citecolor=LTcite,linkcolor=LTinternal,urlcolor=LTcite}

\definecolor{LTgreen}{HTML}{2C6056}
\definecolor{LTpurple}{HTML}{634C83}
\definecolor{LTfresh}{HTML}{DEEEE7}
\definecolor{LTcached}{HTML}{EAE4F5}
\renewcommand{\LTresidualtext}[1]{\textcolor{LTgreen}{#1}}
\renewcommand{\LTlooptext}[1]{\textcolor{LTpurple}{#1}}
\newsavebox{\LTterm}
\newcommand{\LThighlight}[2]{%
  \begingroup
  \def\LTshade{#1}%
  \mathpalette\LTmarkterm{#2}%
  \endgroup}
\newcommand{\LTmarkterm}[2]{%
  \begingroup
  \setlength{\fboxsep}{1.25pt}%
  \sbox{\LTterm}{\mathsurround=0pt$#1#2$}%
  \rlap{\smash{\kern-\fboxsep\colorbox{\LTshade}{\phantom{\usebox{\LTterm}}}}}%
  \usebox{\LTterm}%
  \endgroup}
\renewcommand{\LTcurrent}[1]{\LThighlight{LTfresh}{#1}}
\renewcommand{\LTprior}[1]{\LThighlight{LTcached}{#1}}

\makeatletter
\zref@addprop{savepos}{abspage}
\newcommand{\LTframes}{}
\RenewDocumentCommand{\LTstart}{O{10.5pt} O{5.2pt} m}{%
  \leavevmode\zsavepos{#3-start}%
  \g@addto@macro\LTframes{\LTframe{#1}{#3}{#2}}}
\renewcommand{\LTend}[1]{\zsavepos{#1-end}}
\newcommand{\LTframe}[3]{%
  \ifnum\zref@extractdefault{#2-start}{abspage}{0}=\value{abspage}\relax
    \ifnum\zref@extractdefault{#2-end}{abspage}{0}=\value{abspage}\relax
      \begingroup
      \dimen0=\dimexpr1in+\oddsidemargin\relax
      \if@twocolumn
        \ifdim\zposx{#2-start}sp>.5\paperwidth
          \advance\dimen0 by \dimexpr\columnwidth+\columnsep\relax
        \fi
      \fi
      \ifdim\zposx{#2-end}sp>\dimexpr\dimen0-1pt\relax
        \ifdim\zposx{#2-end}sp<\dimexpr\dimen0+\columnwidth+1pt\relax
          \edef\LTleft{\the\dimexpr\dimen0-3.6pt\relax}%
          \edef\LTright{\the\dimexpr\dimen0+\columnwidth+3.6pt\relax}%
          \edef\LTtop{\the\dimexpr\zposy{#2-start}sp-\paperheight+#1\relax}%
          \edef\LTbottom{\the\dimexpr\zposy{#2-end}sp-\paperheight-#3\relax}%
          \put(0,0){\begin{tikzpicture}[overlay]
            \path[rounded corners=3pt,fill=black!3.5,draw=black!22,line width=.4pt]
              (\LTleft,\LTtop) rectangle (\LTright,\LTbottom);
          \end{tikzpicture}}%
        \fi
      \fi
      \endgroup
    \fi
  \fi}
\AddToHook{shipout/background}{\LTframes}
\makeatother

\begin{document}

\ifx\PaperTitle\empty
  \icmltitlerunning{}
  \thispagestyle{plain}
\else
  \twocolumn[
    \icmltitle{\PaperTitle}
    \begin{icmlauthorlist}
      \icmlauthor{Xianhe Chen}{sjtu,cambridge}
      \icmlauthor{Hao Chen}{tencent}
      \icmlauthor{Yucheng Xia}{nju}
      \icmlauthor{Yihong Dong}{sjtu}
    \end{icmlauthorlist}
    \icmlaffiliation{sjtu}{Shanghai Jiao Tong University}
    \icmlaffiliation{cambridge}{University of Cambridge}
    \icmlaffiliation{tencent}{Tencent}
    \icmlaffiliation{nju}{Nanjing University}
    \ificmlshowauthors\else\icmlcorrespondingauthor{}{}\fi
    \icmlkeywords{}
    \vskip 0.3in
  ]
\fi

\renewcommand{\today}{December 30, 2026}
\printAffiliationsAndNotice{}

\begin{abstract}
Looped Transformers (LTs) have proven effective for both in-context linear regression and language modelling.
Standard LTs repeatedly apply the same layers and accumulate their updates in a shared hidden state.
This design presents two challenges.
(i) In linear regression, subsequent loops can no longer access each layer's gradient update separately.
(ii) In language modelling, updates from the same layer tend to align across loops, leading to excessive growth of hidden-state norms.
We introduce the Looped Transformer with \textit{Loop Connection} (LT-LC), which directly links each layer's update in one loop to its input in the next.
LT-LC enables momentum-based optimisation in linear regression and encourages iterative refinement in language modelling.
We prove that LT-LC can achieve lower population risk and faster training than standard LTs in linear regression, and derive an upper bound on hidden-state norms.
Experiments on numerical in-context learning and language modelling tasks demonstrate that LT-LC improves both predictive performance and training efficiency with minimal \mbox{computational overhead}.
\end{abstract}

\section{Introduction}

Experiments on in-context learning (ICL) show that both standard Transformers \citep{garg2022what} and looped Transformers (LTs) \citep{yang2024looped} can fit unseen linear functions from examples in a prompt.
\citet{akyurek2023what} and \citet{vonoswald2023transformers} constructed Transformers that fit such functions by running gradient descent on the examples during a forward pass.
In the latter construction, each linear self-attention layer implements one gradient step, so tying the weights across layers yields a single-layer LT.
By analysing population gradient flow, \citet{gatmiry2024can} proved that such an LT can learn a near-optimal shared preconditioner for multi-step gradient descent.
In language modelling, LTs increase their effective depth by passing token representations through the same stack of layers multiple times \citep{saunshi2025reasoning,bae2025mor}.

\begin{figure}[!t]
  \centering
  \includegraphics[width=\columnwidth]{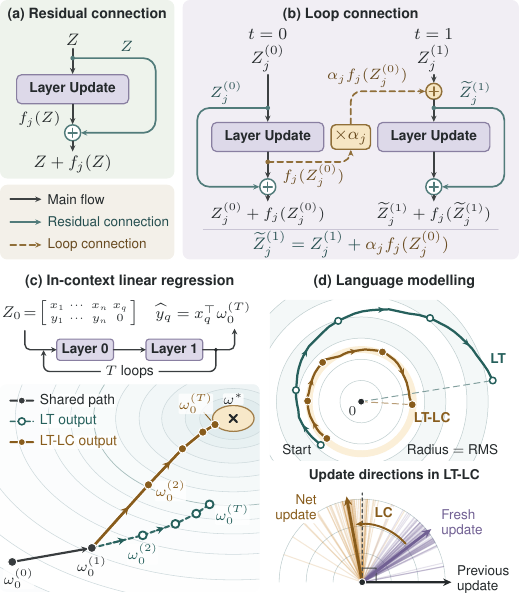}
  \caption{\textbf{How loop connections reuse layer updates.}
    (a) The residual connection adds the layer update $f_j(Z)$ to $Z$.
    (b) LC passes a weighted copy of this update to the same layer in the next loop.
    (c) LT and LT-LC share the first loop, then follow separate trajectories. Circles mark loop outputs.
    (d) In the upper plot, radius gives RMS. Each turn shows the angle between successive hidden states, drawn clockwise by convention.
    In the lower plot, LC shifts the median angle with the same layer's previous update towards a right angle.}
  \label{fig:residual-comparison}
\end{figure}

A standard LT accumulates residual updates in a single hidden state, leaving each layer without direct access to its own update from the previous loop.
In linear regression, each update encodes a preconditioned gradient step, so past gradients influence the next step only through the current estimate.
In language modelling, this accumulation can cause hidden-state norms to grow rapidly.
At initialisation, residual updates are positively correlated across loops. Without residual scaling, they reinforce one another and the hidden-state norm grows approximately linearly with the loop count \citep{wang2026loopmup}.
Even after training, the outputs of the same attention layer tend to align across consecutive loops \citep{chai2026deltaloop}.
As the hidden-state norm grows, bounded residual updates have less influence on the direction of the state, which can limit the gains from additional loops \citep{sharma2026dense}.
Controlling this growth can stabilise training \citep{fu2026simply} and lower validation loss \citep{wang2026loopmup}.

To give each layer direct access to its previous update, we introduce \emph{Loop Connection} (LC).
LC caches the update and adds a learned multiple of it to the layer's next input (Figure~\ref{fig:residual-comparison}a,b).
In linear regression, a cached gradient can change the update direction without an extra gradient evaluation (Figure~\ref{fig:residual-comparison}c).
In language modelling, LC lets each layer revise its earlier contribution, enabling iterative refinement while limiting hidden-state norm growth (Figure~\ref{fig:residual-comparison}d).
We~study whether this direct access improves prediction at a fixed loop count and reduces the training time needed to reach a target loss.

\Needspace{5\baselineskip}
Our contributions are:
\begin{itemize}
  \item \textbf{Theoretical results.}
  For in-context linear regression, LC enables linear LTs to implement a wider range of iterative methods.
  To our knowledge, we give the first analysis of population gradient flow for linear LTs with two separately parameterised layers per loop.
  We prove that LT-LC can achieve lower population loss and reach target losses faster than LT, even with varying input scales or mild label noise.
  For language modelling, we derive an upper bound on hidden-state norms across loops.

  \item \textbf{Empirical results.}
  Extensive experiments across input scales, noise levels and loop counts support our theoretical predictions.
  In numerical ICL, LT-LC reduces regression error and reaches target losses in fewer steps.
  In language modelling, LT-LC stabilises hidden-state norms, lowers validation loss on FineWeb-Edu and improves mean zero-shot accuracy across five benchmarks while adding less than $1.4\%$ to inference latency.
\end{itemize}

\section{Related Work}
\label{sec:related_work}

\paragraph{In-context learning of linear regression.}
\citet{garg2022what} showed that Transformers pretrained on synthetic regression tasks generalise to unseen linear functions with accuracy comparable to least squares.
Subsequent work established explicit connections between
self-attention and classical learning algorithms, including
gradient descent and ridge regression
\citep{akyurek2023what,vonoswald2023transformers}.
\citet{bai2023transformers} showed how Transformers can implement and select statistical learning algorithms in context and established statistical guarantees for pretraining.

\paragraph{Looped Transformers for language modelling.}
LTs can match deeper untied models on several reasoning tasks \citep{saunshi2025reasoning}.
Mixture-of-Recursions adapts the loop count to each token \citep{bae2025mor}.
Loop-$\mu$P scales residual updates \citep{wang2026loopmup}, while DeltaLoop adjusts attention outputs based on their alignment across loops \citep{chai2026deltaloop}.
LC uses each layer's previous residual update to adjust its next input (Appendix~\ref{app:extended-related-work}).

\section{Preliminaries}\label{sec:prelim}
\subsection{In-Context Learning (ICL)}\label{sec:icl}

In-context learning (ICL) allows a language model to infer a task from examples in its prompt without updating its parameters.
Following \citet{garg2022what}, we draw a task $f:\mathcal X\to\R$ from a distribution $\mathcal D_f$ over a function class $\mathcal F$.
Independently of $f$, we sample $x_1,\ldots,x_n,x_q$ i.i.d.\ from the input distribution $\mathcal D_X$.
The prompt $\mathcal I=\bigl((x_i,y_i)_{i=1}^n,x_q\bigr)$ contains $n$ examples with labels $y_i=f(x_i)+\xi_i$ and a query $x_q$.
The context noise $\xi=(\xi_1,\ldots,\xi_n)^\top$ is drawn independently from $\mathcal D_\xi$.
Given this prompt, the model predicts the noiseless target $y_q=f(x_q)$ as $\widehat y_q=M_\theta(\mathcal I)$.
For fixed model parameters $\theta$, the population mean squared error is
\begin{equation}\label{eq:icl-mse}
  \operatorname{MSE}(\theta)
  =\E_{\mathcal D_X,\mathcal D_f,\mathcal D_\xi}
  \!\left[\bigl(M_\theta(\mathcal I)-f(x_q)\bigr)^2\right].
\end{equation}

\subsection{In-context linear regression}\label{sec:regression}

We specialise to $f_{w^\ast}(x)=x^\top w^\ast$ with $x,w^\ast\in\R^d$ and $\mathcal D_X=\N(0,I_d)$ \citep{garg2022what,ahn2023transformers,vonoswald2023transformers,akyurek2023what}.
Across prompts, $w^\ast$ has mean zero and covariance $\omega^2 I_d$, where $\omega>0$ is the standard deviation of each coordinate.
Let $X\in\R^{n\times d}$ be the design matrix with rows $x_i^\top$ and write $y=(y_1,\ldots,y_n)^\top$.
For both noiseless ($\xi=0$) and noisy context labels (Appendix~\ref{app:task-distributions}), we have
\begin{equation}\label{eq:data}
 y=Xw^\ast+\xi,\qquad y_q=x_q^\top w^\ast .
\end{equation}
We encode the prompt $\mathcal I$ as
\[
 Z_0=\begin{bmatrix}
 x_1 & \cdots & x_n & x_q\\
 y_1 & \cdots & y_n & 0
 \end{bmatrix}\in\R^{(d+1)\times(n+1)},
\]
where the zero stands in for the unobserved query label.

\subsection{Linear Self-Attention and Looped Transformers}\label{sec:lsa}

Following \citet{ahn2023transformers}, we write $P=W_v$ for the value matrix and $Q=W_k^\top W_q$ for the product of the key and query projections.
Both matrices lie in $\R^{(d+1)\times(d+1)}$.
Starting from $Z_0$, each layer $\ell=0,\ldots,L-1$ updates the token matrix by
\begin{equation}\label{eq:attn}
  \begin{aligned}
    f_\ell(Z)&:=\tfrac1n\operatorname{Attn}_{P_\ell,Q_\ell}(Z)
              =\tfrac1n P_\ell ZM(Z^\top Q_\ell Z),\\
    Z_{\ell+1}&=Z_\ell+f_\ell(Z_\ell).
  \end{aligned}
\end{equation}
The mask $M=\operatorname{diag}(I_n,0)$ lets the query attend to all $n$ examples while preventing it from influencing their updates.

Linear self-attention can fit a regression model in a single forward pass \citep{vonoswald2023transformers}.
To see how, consider the block structure in \citet[Eq.~(8)]{ahn2023transformers} parameterised as
\begin{equation}\label{eq:lsa-weights}
  P_\ell=\begin{bmatrix}0_{d\times d}&0\\0&1\end{bmatrix},
  \qquad
  Q_\ell=-\begin{bmatrix}A_\ell^\top&0\\0&0\end{bmatrix}.
\end{equation}
Here $A_\ell\in\R^{d\times d}$ is the only trainable matrix in layer $\ell$.
The transpose in $Q_\ell$ lets $A_\ell$ act directly on column gradients.

\begin{samepage}
\noindent\textbf{Context statistics $\boldsymbol{G}$ and $\boldsymbol{z}$.}
We define the empirical Gram matrix $G$ and the feature--label cross-moment $z$ by
\begin{equation}\label{eq:context-moments}
  G=\frac{X^\top X}{n}\in\R^{d\times d},
  \qquad z=\frac{X^\top y}{n}\in\R^d.
\end{equation}
\end{samepage}
Both statistics remain fixed across layers and loops.
The context loss $R_{X,y}(w)=\|Xw-y\|_2^2/(2n)$ has gradient $\nabla R_{X,y}(w)=X^\top(Xw-y)/n=Gw-z$, so $G$ is its Hessian and $z$ is the negative gradient at zero.

With the weights in \eqref{eq:lsa-weights}, the token updates $f_\ell(Z_\ell)$ in \eqref{eq:attn} implement preconditioned gradient descent from $w_0^{\mathrm{gd}}=0$ with coefficient increments $\delta_\ell(w)\in\R^d$,
\begin{equation}\label{eq:block}
  \begin{aligned}
    \delta_\ell(w)
    &:=A_\ell(z-Gw)=-A_\ell\nabla R_{X,y}(w),\\
    w_{\ell+1}^{\mathrm{gd}}
    &=w_\ell^{\mathrm{gd}}+\delta_\ell(w_\ell^{\mathrm{gd}}).
  \end{aligned}
\end{equation}
The last row of $Z_\ell$ stores the context residuals and the negative query prediction,
\begin{equation}\label{eq:lsa-state}
  Z_\ell=\begin{bmatrix}
    X^\top & x_q\\
    (y-Xw_\ell^{\mathrm{gd}})^\top & -x_q^\top w_\ell^{\mathrm{gd}}
  \end{bmatrix}.
\end{equation}
Thus $\widehat y_q=-[Z_L]_{d+1,n+1}=x_q^\top w_L^{\mathrm{gd}}$.
Appendix~\ref{app:attention-update} derives \eqref{eq:block} and \eqref{eq:lsa-state} from \eqref{eq:attn} by induction on $\ell$.

\noindent\textbf{Looped Transformer.}
A looped Transformer (LT) repeats a stack of $D$ shared layers for $T$ loops, performing $L=DT$ steps of \eqref{eq:block} with only $D$ trainable matrices.
For $0\le t<T$ and $0\le j<D$, layer $j$ in loop $t$ acts at step $\ell=tD+j$. Its input and shared matrix are
\begin{equation}\label{eq:lt}
  Z_j^{(t)}:=Z_{tD+j},\qquad A_{tD+j}=A_j.
\end{equation}

\section{Loop connections and error dynamics}\label{sec:loop-connections}

\subsection{Loop connections in Transformers}\label{sec:lc-blocks}

A \emph{loop connection} adds a weighted copy of the previous update from layer $j$ to the incoming state $Z_j^{(t)}$, giving the layer input $\widetilde Z_j^{(t)}$.
In the linear model, each layer learns one coefficient $\alpha_j\in\R$ shared across loops.
Layer $j$ computes the update $f_j(\widetilde Z_j^{(t)})$. The two connections in Figure~\ref{fig:residual-comparison}a,b give
\begin{equation}\label{eq:lc-tokens}
  \begin{aligned}
    Z_{j+1}^{(t)} &= \widetilde Z_j^{(t)}+\LTcurrent{f_j(\widetilde Z_j^{(t)})},\\
    \widetilde Z_j^{(t+1)} &= Z_j^{(t+1)}+\LTprior{\alpha_j f_j(\widetilde Z_j^{(t)})}.
  \end{aligned}
\end{equation}
The first loop starts at $Z_0^{(0)}=Z_0$ with no stored updates, so $\widetilde Z_j^{(0)}=Z_j^{(0)}$. Each subsequent loop starts at $Z_0^{(t+1)}=Z_D^{(t)}$.

\noindent\textbf{Coefficient updates.}
For a state $Z$ encoding $w$ as in \eqref{eq:lsa-state}, Appendix~\ref{app:attention-update} relates the token update to the increment in \eqref{eq:block} by
\begin{equation}\label{eq:lc-affine}
  f_j(Z)=\begin{bmatrix}
    0_{d\times n} & 0_d\\
    -(X \delta_j(w))^\top & -x_q^\top \delta_j(w)
  \end{bmatrix}.
\end{equation}
Since the last row in \eqref{eq:lsa-state} is affine in $w$, adding $\alpha_j f_j(Z)$ to a later state adds $\alpha_j\delta_j(w)$ to its estimate.
Writing $w_j^{(t)}$ and $\widetilde w_j^{(t)}$ for the estimates encoded by $Z_j^{(t)}$ and $\widetilde Z_j^{(t)}$, respectively, we obtain from \eqref{eq:lc-tokens}
\begin{equation}\label{eq:lc-coefficients}
  \begin{aligned}
    w_{j+1}^{(t)} &= \widetilde w_j^{(t)}+\LTcurrent{\delta_j(\widetilde w_j^{(t)})},\\
    \widetilde w_j^{(t+1)} &= w_j^{(t+1)}+\LTprior{\alpha_j \delta_j(\widetilde w_j^{(t)})}.
  \end{aligned}
\end{equation}
The \LTresidualtext{residual connection} adds the current increment, and the \LTlooptext{loop connection} reuses it one loop later (Figure~\ref{fig:residual-comparison}c).

For numerical ICL and language modelling, we apply \eqref{eq:lc-tokens} to the hidden states $H$ of a causal Transformer. Each shared pre-norm layer $B_j$ combines causal multi-head softmax attention with a feed-forward network. We cache its full residual update
$
  f_j(H)=B_j(H)-H.
$

\subsection{Error dynamics and error operators}\label{sec:lc-error}

Let $e_j^{(t)}=w^\ast-w_j^{(t)}$ and $\widetilde e_j^{(t)}=w^\ast-\widetilde w_j^{(t)}$ be the errors before and after the loop connection.
By \eqref{eq:data} and \eqref{eq:context-moments}, $z=Gw^\ast+X^\top\xi/n$, so \eqref{eq:block} yields
$\delta_j(\widetilde w_j^{(t)})=A_j(G\widetilde e_j^{(t)}+X^\top\xi/n)$.
Substituting into \eqref{eq:lc-coefficients} gives
\begin{equation}\label{eq:lc-error}
  \begin{aligned}
    e_{j+1}^{(t)} &= (I_d-A_jG)\widetilde e_j^{(t)}-A_j\frac{X^\top\xi}{n},\\
    \widetilde e_j^{(t+1)} &= e_j^{(t+1)}-\alpha_j A_j\left(G\widetilde e_j^{(t)}+\frac{X^\top\xi}{n}\right).
  \end{aligned}
\end{equation}
As in \eqref{eq:lc-coefficients}, the two lines correspond to the residual and loop connections, respectively.

After $T$ loops, we hold $X,w^\ast,\xi$ fixed and average over the independent isotropic query $x_q$ to obtain
\begin{equation}\label{eq:lc-query-error}
  \begin{aligned}
    y_q-\widehat y_q &= x_q^\top e_D^{(T-1)},\\
    \E_{x_q}\!\left[(y_q-\widehat y_q)^2\mid X,w^\ast,\xi\right]
    &=\bigl\|e_D^{(T-1)}\bigr\|_2^2.
  \end{aligned}
\end{equation}

When $\xi=0$, \eqref{eq:lc-error} is linear in the errors for fixed $G$ and model parameters.
Since $w_0^{(0)}=0$, the initial error is $e_0^{(0)}=w^\ast$.
Iterating \eqref{eq:lc-error} for $T$ loops defines the \emph{error operator} $R_T(G)\in\R^{d\times d}$ (Appendix~\ref{app:matrix-operators}),
\begin{equation}\label{eq:operator-error}
  e_D^{(T-1)}=R_T(G)e_0^{(0)}=R_T(G)w^\ast.
\end{equation}
The conditional query risk is therefore $\|R_T(G)w^\ast\|_2^2$. With noisy labels, \eqref{eq:lc-error} adds a noise term to $R_T(G)w^\ast$.

We extend the single-layer setting of \citet{gatmiry2024can} to $D=2$ separately parameterised layers per loop. This is the smallest stack in which a loop connection can introduce a gradient from a distinct earlier evaluation into the internal recurrence. Following \citet{bordelon2026theory}, we compare LT and LT-LC with scalar step sizes.

\Needspace{10\baselineskip}
\begin{samepage}
\LTproofref[proposition]{app:scalar-operators}
\begin{proposition}[Scalar steps]\label{prop:scalar-steps}
\LTstart{scalar-steps}%
Let $A_j=a_jI_d$ and let $(\lambda,v)$ be an eigenpair of $G$. In either model, $R_T(G)$ scales the initial error along $v$ by a polynomial $r_T(\lambda)$ satisfying
\begin{gather}
  R_T(G)v=r_T(\lambda)v,\quad r_T(0)=1,\quad \deg r_T\le 2T.\label{eq:error-multiplier}\\
\shortintertext{Each LT layer $j$ multiplies this component by $1-a_j\lambda$. Repeating the two layers for $T$ loops gives}
  p(\lambda)=(1-a_0\lambda)(1-a_1\lambda),\quad
  r_{\mathrm{LT},T}(\lambda)=p(\lambda)^T.\label{eq:lt-polynomial}\\
\shortintertext{LT-LC reuses each layer's previous increment, yielding a second-order recurrence. Set $\beta_j=a_j\alpha_j$ and $b=\beta_0+\beta_1$.}
  r_{\mathrm{LT\text{-}LC},1}=p,\qquad r_{\mathrm{LT\text{-}LC},2}=p(p-b\lambda),\label{eq:two-block-polynomial}\\
  r_{\mathrm{LT\text{-}LC},T}=(p-b\lambda)r_{\mathrm{LT\text{-}LC},T-1}
    -\beta_0\beta_1\lambda^2 r_{\mathrm{LT\text{-}LC},T-2}.\notag
\end{gather}
In \eqref{eq:two-block-polynomial}, we suppress $\lambda$. The last line holds for $T\ge3$.\LTend{scalar-steps}
\end{proposition}
\end{samepage}

\flushbottom
\subsection{Population loss}\label{sec:population-loss}

Averaging \eqref{eq:lc-query-error} over $w^\ast$, $X$ and $\xi$ gives the population MSE in \eqref{eq:icl-mse}. To compare tasks across target scales, we divide by the MSE of the zero predictor and take half the ratio,
\begin{equation}\label{eq:normalized-loss}
  \mathcal L(\theta)=\frac{\operatorname{MSE}(\theta)}{2\E_{w^\ast,x_q}[y_q^2]}.
\end{equation}

For noiseless regression, the task covariance $\omega^2 I_d$ in Section~\ref{sec:regression} gives $\E_{w^\ast}[\|R_T(G)w^\ast\|_2^2\mid G]=\omega^2\|R_T(G)\|_F^2$. Since $\E[y_q^2]=d\omega^2$, the task variance cancels. For arbitrary matrices $A_j$ in either model,
\begin{equation}\label{eq:population-loss}
  \mathcal L(\theta)=\frac{1}{2d}\E_G\!\left[\|R_T(G)\|_F^2\right].
\end{equation}
For scalar steps, Proposition~\ref{prop:scalar-steps} lets us write \eqref{eq:population-loss} in terms of the eigenvalues $\lambda_1,\ldots,\lambda_d$ of $G$,
\begin{equation}\label{eq:population-spectral}
  \mathcal L(\theta)=\frac{1}{2d}\E_G\!\left[\sum_{i=1}^d r_T(\lambda_i)^2\right].
\end{equation}
Appendix~\ref{app:population-average} derives both formulas and the noisy loss studied in Appendix~\ref{app:noisy}.

\noindent\textbf{Population gradient flow.}
The index $t$ counts loops within a prompt. Parameters evolve in training time $\tau$ according to
\begin{equation}\label{eq:training-flow}
  \frac{dA_j}{d\tau}=-\nabla_{A_j}\mathcal L,\qquad
  \frac{d\alpha_j}{d\tau}=-\kappa\,\partial_{\alpha_j}\mathcal L.
\end{equation}

In LT-LC, $\kappa>0$ sets the relative learning rate for $\alpha_j$. Although \eqref{eq:training-flow} updates every matrix entry, scalar initial matrices remain scalar throughout training. We extend the scalar invariance result of \citet{bordelon2026theory} to LT-LC with jointly trained $A_j$ and $\alpha_j$ (Appendix~\ref{app:population-flow}).

\section{Main Results}\label{sec:main-results}

With two layers, loop connections turn the preconditioned gradient update in \eqref{eq:block} into a two-step method. Steps $k-1$ and $k+1$ use the same layer, so the input at step $k+1$ combines the update at step $k$ with a weighted copy of the update at step $k-1$.

\LTproofref{app:two-step}
\begin{theorem}[Algorithms implemented by LT-LC]\label{thm:two-step}
\LTstart{two-step}%
Let $A_0=A_1=aI_d$ with $a>0$. At step $k=2t+j$, let $\widetilde w_k=\widetilde w_j^{(t)}$ be the input estimate in \eqref{eq:lc-coefficients}. Write $\alpha_k=\alpha_j$ and $g_k=\nabla R_{X,y}(\widetilde w_k)$. Then
\[
  \widetilde w_{k+1}=\widetilde w_k-a(\LTcurrent{g_k}+\LTprior{\alpha_{k-1}g_{k-1}}),
  \qquad 1\le k\le 2T-2.
\]
Varying only the loop connection coefficients yields the following update rules.
\par\smallskip
{\normalfont\small
\noindent\begin{tabular*}{\linewidth}{@{\extracolsep{\fill}}ll@{}}
\toprule
$(\alpha_0,\alpha_1)$ & Update within a prompt \\
\midrule
$(0,0)$ & Gradient descent with step $a$ \\
$(\alpha,\alpha),\ \alpha>0$ & Heavy-ball form in each eigendirection \\
$(-1/3,-1/3)$ & Two-step Adams--Bashforth with step $2a/3$ \\
$(-1/2,-1/2)$ & Optimistic gradient descent with step $a/2$ \\
$(-1,0)$ & Extragradient with step $a$ per loop transition \\
$(-1,-1)$ & Block Gauss--Seidel on stored updates \\
\bottomrule
\end{tabular*}\par}
\smallskip
These rules describe the internal iterations. The last layer takes a gradient step with no subsequent loop connection.\LTend{two-step}
\end{theorem}

For $A_j=a_jI_d$ with $a_0\ne a_1$, the step size applied to the current gradient alternates between $a_0$ and $a_1$ (Appendix~\ref{app:two-step}).

We next establish conditions under which LT-LC, initialised with $\alpha_0=\alpha_1=0$, achieves a lower population loss than LT with optimal scalar steps. We consider noiseless linear regression with $n,d\ge1$ and $T\ge2$. Table~\ref{tab:main-results} and the \hyperref[app:proof-ideas]{proof ideas} appear in Appendix~\ref{app:main-results}.

\subsection{Descent directions at LT optima}\label{sec:descent-directions}

When both layers use the same step $u$, \eqref{eq:lt-polynomial} and \eqref{eq:population-spectral} give
\begin{equation}\label{eq:common-loss}
  \mathcal L_{\mathrm{LT}}(u,u)
  =\frac{1}{2d}\E_G\!\left[\sum_{i=1}^d(1-u\lambda_i)^{4T}\right].
\end{equation}

\LTproofref[proposition]{app:first-descent}
\begin{proposition}[Descent at equal steps]\label{prop:equal-descent}
\LTstart{equal-descent}%
The loss in \eqref{eq:common-loss} has a unique minimiser $a>0$. Define
\[
  C:=\frac{1}{d}\E_G\!\left[\sum_{i=1}^d
  \lambda_i^2(1-a\lambda_i)^{4T-2}\right]>0.
\]
At $A_0=A_1=aI_d$, the matrix gradients vanish for LT and for LT-LC with $\alpha_0=\alpha_1=0$. The loss derivatives with respect to the loop connection coefficients satisfy
\begin{equation}\label{eq:equal-alpha-gradient}
  \partial_{\alpha_j}\mathcal L_{\mathrm{LT\text{-}LC}}
  =-(T-1)a^2C<0,\qquad j=0,1.
\end{equation}
Splitting the LT steps in opposite directions gives
\begin{equation}\label{eq:equal-split}
  \mathcal L_{\mathrm{LT}}(a-\Delta,a+\Delta)
  =\mathcal L_{\mathrm{LT}}(a,a)-TC\Delta^2+O(\Delta^4).\LTend{equal-descent}
\end{equation}
\end{proposition}

Splitting the steps lowers the LT loss, but gradient flow started at $(a,a)$ cannot split them. In LT-LC, $\alpha_0$ and $\alpha_1$ increase together from zero by \eqref{eq:training-flow} and \eqref{eq:equal-alpha-gradient}. This introduces the momentum in Theorem~\ref{thm:two-step} and lowers the loss to first order while the steps remain equal.

To isolate the benefit of loop connections, we now let LT optimise the two scalar steps independently while keeping each step fixed across loops. Let $(a_0^\ast,a_1^\ast)$ minimise $\mathcal L_{\mathrm{LT}}(a_0,a_1)$ and write $p_\ast(\lambda)=(1-a_0^\ast\lambda)(1-a_1^\ast\lambda)$. At this optimum, the first-order decrease in \eqref{eq:equal-alpha-gradient} disappears. We show that varying both steps together with a single loop connection coefficient still lowers the loss to second order.

\LTproofref[proposition]{app:second-descent}
\begin{proposition}[Descent at distinct steps]\label{prop:distinct-descent}
\LTstart{distinct-descent}%
The optimal scalar LT steps $a_0^\ast,a_1^\ast$ are positive, distinct and unique up to order. For either ordering, the LT-LC loss is stationary with respect to both matrices and both loop connection coefficients at $A_j=a_j^\ast I_d$ and $\alpha_j=0$ for $j=0,1$. For sufficiently small $|v|$, we can choose steps $a_j(v)$ starting at $a_j(0)=a_j^\ast$ and set $\alpha_0=v/a_0(v)$ and $\alpha_1=0$ to obtain
\[
  p(\lambda)=p_\ast(\lambda)+\frac{T-1}{T}v\lambda,\qquad
  (\beta_0,\beta_1)=(v,0).
\]
Along this path, for $K>0$ given in Appendix~\ref{app:second-descent},
\begin{equation}\label{eq:distinct-descent}
  \mathcal L_{\mathrm{LT\text{-}LC}}-\min_{a_0,a_1}\mathcal L_{\mathrm{LT}}
  =-\frac{T-1}{2T}K v^2+O(v^3).
\end{equation}
Consequently, for $a_j,\alpha_j\in\R$,
\[
  \inf\mathcal L_{\mathrm{LT\text{-}LC}}
  <\min\mathcal L_{\mathrm{LT}}<\mathcal L_{\mathrm{LT}}(a,a).\LTend{distinct-descent}
\]
\end{proposition}

With $\beta_1=0$, \eqref{eq:two-block-polynomial} gives $r_{\mathrm{LT\text{-}LC},T}=p(p-v\lambda)^{T-1}$. The linear changes in the factors cancel, leaving the quadratic decrease in \eqref{eq:distinct-descent}. We next show that, from almost every scalar initialisation with $\alpha_j(0)=0$ and sufficiently small $\kappa>0$, gradient flow can learn a predictor whose loss falls below the scalar LT minimum in finite time.

\begin{figure*}[!t]
  \centering
  \begin{minipage}[t]{\columnwidth}
    \vspace{0pt}
    \centering
    \includegraphics[width=\linewidth]{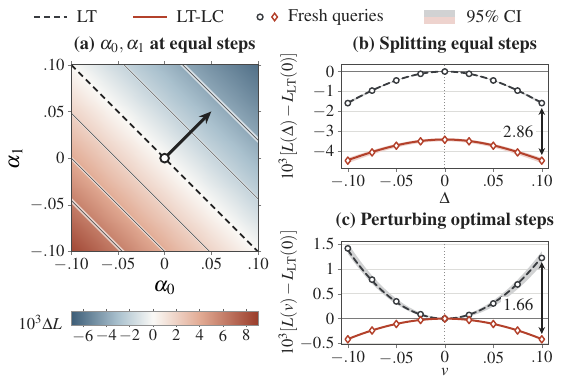}
    \caption{\textbf{Loop connections at matched step sizes ($T=2$).}
    We express changes in the normalised loss $L$ from \eqref{eq:normalized-loss} in units of $10^{-3}$.
    \textbf{(a)}~At the best common step $a$, colours show the estimated \mbox{$\Delta L=L_{\mathrm{LT\text{-}LC}}-L_{\mathrm{LT}}$}. The dashed line marks zero change. The arrow points along the negative gradient at the origin.
    \textbf{(b)}~$L(\Delta)$ uses steps \mbox{$(a-\Delta,a+\Delta)$} with $\alpha_0=\alpha_1=0.05$ for LT-LC.
    \textbf{(c)}~$L(v)$ uses the step pair in Proposition~\ref{prop:distinct-descent}.
    The baseline $L_{\mathrm{LT}}(0)$ uses $(a,a)$ in~(b) and $(a_0^\ast,a_1^\ast)$ in~(c). Double arrows show \mbox{$L_{\mathrm{LT}}-L_{\mathrm{LT\text{-}LC}}$} at $\Delta=0.1$ and $v=0.1$, respectively.}
    \label{fig:descent-queries}
  \end{minipage}\hfill%
  \begin{minipage}[t]{\columnwidth}
    \vspace{0pt}
    \nextfloat
    \centering
    \includegraphics[width=\linewidth]{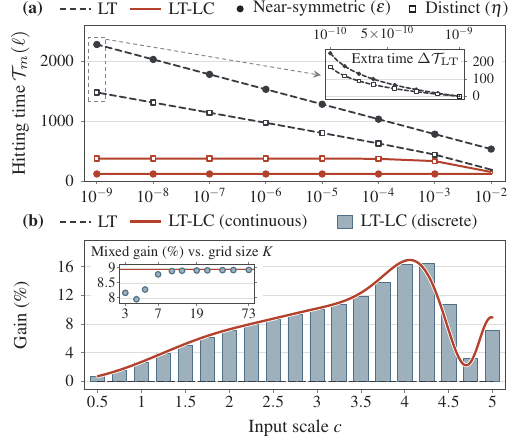}
    \caption{\textbf{Hitting times and prediction across scales.}
    (a) Hitting times (Definition~\ref{def:hitting-time}). The linear inset shows $\Delta\mathcal T_{\mathrm{LT}}$ relative to each curve's value at $10^{-9}$.
    (b) Gains at $\tau=3000$ for $19$ discrete scales (bars) and continuous training (curve). The inset shows mixed gain by grid size $K$ (dots) and for the continuous law (line).}
    \label{fig:experiment-results}
  \end{minipage}
\end{figure*}

\subsection{Learnability}\label{sec:learnability}

We compare the training time needed to reach a loss that both models can attain.

\Needspace{8\baselineskip}
\begin{definition}[Targets and hitting times]\label{def:hitting-time}
A target $\ell$ is \emph{feasible} for model $m$ if some parameters give loss at most $\ell$. For a fixed initialisation, let $\mathcal L_m(\tau)$ be the loss along \eqref{eq:training-flow}. The \emph{hitting time} is
\[
  \mathcal T_m(\ell):=\inf\{\tau\ge0:\mathcal L_m(\tau)\le\ell\},
\]
where $\inf\varnothing=\infty$.
\end{definition}

To match initial predictions, both models start from $A_j(0)=a_j^0 I_d+E_j$ for $j=0,1$, with $\alpha_j(0)=0$ in LT-LC. The scalar centres $a_j^0$ and matrix perturbations $E_j$ may differ across layers. Set $\varepsilon=(\|E_0\|_F^2+\|E_1\|_F^2)^{1/2}$. All bounds are uniform over perturbation directions.

We first consider a common scalar centre. By \eqref{eq:equal-split}, both models can attain targets just below the best equal-step loss $\mathcal L_{\mathrm{LT}}(a,a)$.

\LTproofref{app:common-start}
\begin{theorem}[Near-symmetric initialisation]\label{thm:common-start}
\LTstart{symmetric}%
Let $u_0\in\R$ and set $a_0^0=a_1^0=u_0$. There exist $\kappa_0>0$ and
\[
  0<\gamma<\mathcal L_{\mathrm{LT}}(a,a)-\min_{a_0,a_1}\mathcal L_{\mathrm{LT}}
\]
such that for each fixed $0<\kappa<\kappa_0$ and each fixed $\ell$ satisfying $0<\mathcal L_{\mathrm{LT}}(a,a)-\ell<\gamma$, as $\varepsilon\to 0$,
\begin{equation}\label{eq:common-hitting}
  \mathcal T_{\mathrm{LT\text{-}LC}}(\ell)=O(1),\quad \mathcal T_{\mathrm{LT}}(\ell)=\Omega\bigl(\log(1/\varepsilon)\bigr).
\end{equation}
At $\varepsilon=0$, LT-LC reaches $\ell$ in finite time and LT never reaches it.\LTend{symmetric}
\end{theorem}

From a common start, both models retain equal steps. LT cannot beat $\mathcal L_{\mathrm{LT}}(a,a)$, whereas LT-LC can increase $\alpha_0$ and $\alpha_1$ together as in Proposition~\ref{prop:equal-descent}. With a small perturbation, LT must first move away from the equal-step trajectory to reach $\ell$.

With distinct initial steps, scalar LT converges to its minimum. We therefore compare hitting times as the target approaches this minimum from above.

\LTproofref{app:general-start}
\begin{theorem}[General scalar centres]\label{thm:general-start}
\LTstart{distinct}%
For almost every pair of scalar centres $(a_0^0,a_1^0)\in\R^2$, there exists $\kappa_0>0$ such that the following holds for each fixed $0<\kappa<\kappa_0$. Let $\ell=\min_{a_0,a_1}\mathcal L_{\mathrm{LT}}+\eta$ with $\eta\ge0$. As $\varepsilon+\eta\to 0$,
\begin{equation}\label{eq:general-hitting}
  \mathcal T_{\mathrm{LT\text{-}LC}}(\ell)=O(1),\quad
  \mathcal T_{\mathrm{LT}}(\ell)=\Omega\!\left(\log\frac{1}{\varepsilon+\eta}\right).
\end{equation}
At $\varepsilon=0$, LT-LC falls strictly below the scalar LT minimum in finite time. LT approaches this minimum from above with $\mathcal T_{\mathrm{LT}}(\ell)=\Theta(\log(1/\eta))$ as $\eta\to 0$.\LTend{distinct}
\end{theorem}

Both models are stationary at either optimal pair with zero coefficients. From almost every other scalar start, the coefficients evolve as the steps approach the LT optimum, allowing LT-LC to exploit the negative curvature in Proposition~\ref{prop:distinct-descent}. Both theorems allow all matrix entries to change.

\subsection{Training across input scales}\label{sec:scales}

At a fixed input scale $c$, replacing $A_j$ by $A_j/c^2$ cancels the factor $c^2$ in $G$ and $z$ in \eqref{eq:lc-coefficients}. We now train one set of parameters across scales.

Each prompt has a latent scale $c\sim\nu$ independent of $w^\ast$. Given $c$, the $n+1$ inputs are i.i.d.\ $\N(0,c^2 I_d)$. Let $\mathcal L_c$ be the normalised loss at scale $c$. Since $\E[y_q^2\mid c]=c^2d\omega^2$, \eqref{eq:normalized-loss} gives the mixed loss
\[
  \mathcal L_\nu(\theta)
  =\frac{\E_{c\sim\nu}[c^2\mathcal L_c(\theta)]}
         {\E_{c\sim\nu}[c^2]}.
\]

\Needspace{10\baselineskip}
\begin{samepage}
\LTproofref{app:scales}
\begin{theorem}[Learning across input scales]\label{thm:scales}
\LTstart{scales}%
Let $\nu$ be any distribution on a bounded interval of positive scales. Theorems~\ref{thm:common-start} and~\ref{thm:general-start} hold for $\mathcal L_\nu$ with both LT optima computed on the mixture. Let $\theta^\ast_\nu$ denote the best shared scalar LT steps. From almost every scalar initialisation with $\alpha_j(0)=0$ and sufficiently small fixed $\kappa>0$, LT-LC gradient flow achieves
\[
  \mathcal L_\nu(\theta(\tau))<\mathcal L_\nu(\theta^\ast_\nu)
  \quad\text{at some finite }\tau.\LTend{scales}
\]
\end{theorem}
\end{samepage}

\begin{figure*}[!t]
  \centering
  \begin{minipage}[t]{\columnwidth}
    \vspace{0pt}
    \centering
    \includegraphics[width=\linewidth]{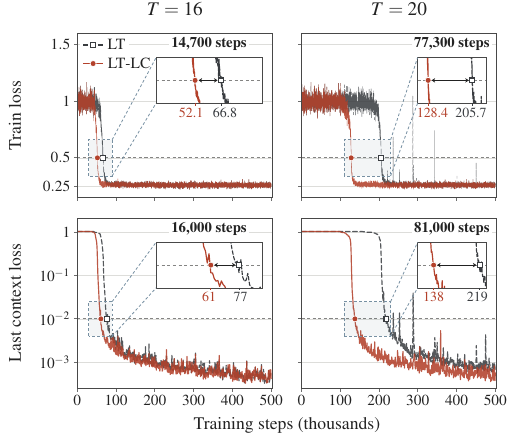}
    \caption{\textbf{In-context linear regression with causal Transformers.}
    Both rows show unsmoothed MSE divided by $20$. Insets mark the first recorded step (in thousands) below $0.5$ for train loss and $0.01$ for last context loss (log scale). Arrows show how many steps earlier LT-LC reaches each threshold.}
    \label{fig:numerical-icl}
  \end{minipage}\hfill%
  \begin{minipage}[t]{\columnwidth}
    \vspace{0pt}
    \nextfloat
    \centering
    \includegraphics[width=\linewidth]{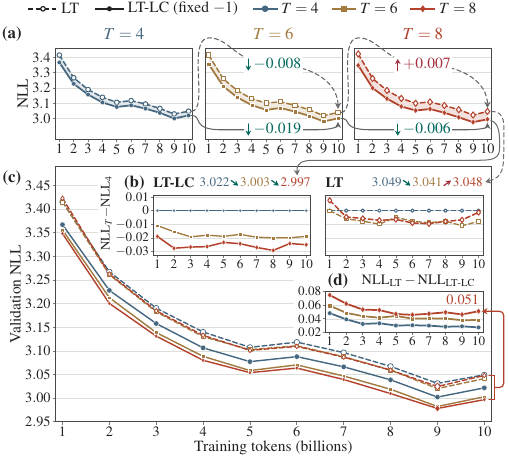}
    \caption{\textbf{FineWeb-Edu validation NLL.} (a) Changes with $T$ at 10B tokens. (b) $\mathrm{NLL}_T-\mathrm{NLL}_4$ for each model at the same token budget. Negative values indicate lower NLL than at $T=4$. (c) LT and fixed LT-LC at $T=4,6,8$. (d) NLL reduction from loop connections at fixed $T$. The red bracket links (c) to (d) at $T=8$ and 10B tokens ($3.048-2.997=0.051$).}
    \label{fig:language-training}
  \end{minipage}
\end{figure*}

On nearby scales, one LT-LC iterate also beats the separate scalar LT optima (Corollary~\ref{cor:nearby-scales}). Proposition~\ref{prop:all-scales} constructs a predictor that beats $\theta^\ast_\nu$ at every positive scale.

\subsection{Hidden-state norms in language modelling}\label{sec:state-norms}

In \eqref{eq:lc-tokens}, layer $j$ adds its update in loop $t$ and reuses it with coefficient $\alpha_j^{(t)}$ in loop $t+1$. Each update before the final loop thus has total weight $1+\alpha_j^{(t)}$.

\LTproofref{app:state-bounds}
\begin{theorem}[Effect of loop coefficients]\label{thm:state-norms}
\LTstart[9pt]{norms}%
Fix an input $H_{\rm in}$ and $D$ pre-norm layers with $\|f_j(H)\|\le M_j$ for all $H$ in the root mean square (RMS) norm (Appendix~\ref{app:state-bounds}). Set $h=\|H_{\rm in}\|$ and $M=\sum_j M_j$. For any real coefficients, the LT-LC state $Y_T$ after $T\ge1$ loops and before final normalisation satisfies
\[
 \|Y_T\|\le h+M+\sum_{t=0}^{T-2}\sum_{j=0}^{D-1}|1+\alpha_j^{(t)}|M_j.
\]
Zero coefficients give the LT bound $h+TM$. If all coefficients equal $-1$, only the latest update per layer remains, so $\|Y_T\|\le h+M$ for every $T$.\LTend{norms}
\end{theorem}

\raggedbottom
\section{Experiments}\label{sec:experiments}

This section covers (i)~numerical validation of our theoretical results for linear regression, (ii)~empirical ICL experiments with causal Transformers, and (iii)~evaluation of loop connections on language tasks.

\subsection{Testing the theory on linear regression}\label{sec:experiment-theory}

We use $n=40$ labelled examples per prompt and input dimension $d=20$, a common setting in prior work on in-context linear regression \citep{garg2022what,li2023algorithms,bai2023transformers,yang2024looped,park2024can,fu2024secondorder,fang2025rethinking,gao2025algoformer,hill2025transformers}. 

\subsubsection{Local changes in loss}\label{sec:experiment-descent}

To separate the effect of loop connections from that of changing the steps, we perturb two LT optima without retraining. At the best common step, we vary $\alpha_0$ and $\alpha_1$ independently to test the slopes in \eqref{eq:equal-alpha-gradient} (Figure~\ref{fig:descent-queries}a), then split the steps by $\pm\Delta$ to test the LT loss change in \eqref{eq:equal-split} (panel~b). At the best distinct steps with $\alpha_0=\alpha_1=0$, all first derivatives vanish. We test the quadratic decrease in \eqref{eq:distinct-descent} by varying $a_j$ and $\alpha_j$ jointly for both~signs~of~$v$~(panel~c).

At the best common step, increasing either $\alpha_0$ or $\alpha_1$ lowers the loss to first order. With equal steps and \mbox{$T=2$}, the loss depends only on $\alpha_0+\alpha_1$, so the two contributions cancel when $\alpha_0=-\alpha_1$ (Figure~\ref{fig:descent-queries}a). Splitting the steps lowers the LT loss to second order, and adding loop connections lowers it further (Figure~\ref{fig:descent-queries}b). At the distinct optimum, the same step perturbation raises the LT loss for either sign of $v$, while the joint change lowers the LT-LC loss quadratically (Figure~\ref{fig:descent-queries}c). Appendices~\ref{app:experiment-flow} and~\ref{app:experiment-sizes} report the coefficient and sampling~checks.

\subsubsection{Time to a common target}\label{sec:experiment-times}

To test whether training finds the improvements in Figure~\ref{fig:descent-queries}, we measure the time each model takes to reach the same feasible loss under population gradient flow (Definition~\ref{def:hitting-time}). We match the initial layer weights and set $\alpha_j(0)=0$ in LT-LC so that both models start with identical predictions. We study two sources of delay (Figure~\ref{fig:experiment-results}a). To isolate the effect of near-symmetric initialisation, we shrink the initial perturbation $\varepsilon$ while holding the target just below the best equal-step LT loss. LT must separate its steps to reach this target (Theorem~\ref{thm:common-start}). To measure the slowdown near the scalar LT optimum, we fix two distinct initial steps and shrink the gap $\eta$ between the target and the minimum scalar LT loss (Theorem~\ref{thm:general-start}).

Near symmetry, LT hitting times grow roughly as $\log(1/\varepsilon)$ while LT-LC times stay nearly constant. Near the scalar minimum, LT hitting times grow roughly as $\log(1/\eta)$ while LT-LC times level off. LT-LC also reaches the targets earlier across the loop counts and values of $\kappa$ tested and under unrestricted matrix training (Appendix~\ref{app:experiment-times}).

\newcommand{\lmLoops}[1]{#1}
\newcommand{\lmLT}{LT}
\newcommand{\lmLearned}{LT-LC (learned)}
\newcommand{\lmFixed}{LT-LC (fixed)}
\newcommand{\lmRowsFour}{%
    \lmLoops{4} & \lmLT & 3.049 & 27.89 & 35.57 & \textbf{64.96} & \textbf{52.41} & 40.80 & 44.33 \\
     & \lmLearned & 3.029 & 29.54 & 36.49 & 63.55 & 52.09 & 40.14 & 44.36 \\
     & \lmFixed & \textbf{3.022} & \textbf{29.59} & \textbf{36.56} & 63.82 & 51.46 & \textbf{40.98} & \textbf{44.48} \\%
}
\newcommand{\lmRowsSix}{%
    \lmLoops{6} & \lmLT & 3.041 & 26.18 & 35.65 & 63.55 & 49.96 & 39.98 & 43.06 \\
     & \lmLearned & 3.014 & \textbf{30.82} & \textbf{37.64} & \textbf{65.07} & 50.67 & \textbf{41.93} & \textbf{45.23} \\
     & \lmFixed & \textbf{3.003} & 30.70 & 37.37 & 65.02 & \textbf{52.25} & 40.59 & 45.19 \\%
}
\newcommand{\lmRowsEight}{%
    \lmLoops{8} & \lmLT & 3.048 & 28.18 & 35.85 & 63.28 & 51.38 & 36.85 & 43.11 \\
     & \lmLearned & 3.011 & \textbf{31.34} & 37.38 & 63.22 & 52.09 & 39.45 & 44.70 \\
     & \lmFixed & \textbf{2.997} & 29.81 & \textbf{38.26} & \textbf{64.20} & \textbf{53.20} & \textbf{41.09} & \textbf{45.31} \\%
}

\begingroup
\clearcaptionsetup{figure}
\begin{figure*}[!t]
  \centering
  \begin{minipage}[c]{\columnwidth}
    \centering
    \captionsetup{type=table}
    \caption{\textbf{Validation NLL and zero-shot accuracy (\%) after 10B tokens.} The mean is the unweighted average over five benchmarks. Bold marks the best score in each column for each $T$.}
    \label{tab:language-results}
    \definecolor{lmHead}{HTML}{E9EFF3}
    \newcommand{\lmRowHeight}{15.1pt}
    \renewcommand{\lmLoops}[1]{\multirow{3}{*}{\textbf{#1}}}
    \definecolor{lmBlue}{HTML}{2F536E}
    \definecolor{lmRed}{HTML}{993620}
    \renewcommand{\lmLearned}{\textcolor{lmBlue}{\textbf{LT-LC} (learned)}}
    \renewcommand{\lmFixed}{\textcolor{lmRed}{\textbf{LT-LC} (fixed)}}
    \fontsize{8}{\lmRowHeight}\selectfont
    \setlength{\tabcolsep}{0pt}
    \begin{tabular*}{\linewidth}{@{\extracolsep{\fill}\hspace{2pt}}clccccccc@{\hspace{2pt}}}
      \specialrule{\heavyrulewidth}{0pt}{0pt}
      \noalign{\begingroup\color{lmHead}\hrule height\lmRowHeight\endgroup\vskip-\lmRowHeight}
      $T$ & Model & NLL\,$\downarrow$ & LAMB. & Hella. & PIQA & Wino. & ARC & Mean\,$\uparrow$ \\
      \specialrule{\lightrulewidth}{0pt}{2pt}
      \lmRowsFour
      \midrule
      \lmRowsSix
      \midrule
      \lmRowsEight
      \bottomrule
    \end{tabular*}
  \end{minipage}\hfill%
  \begin{minipage}[c]{\columnwidth}
    \centering
    \includegraphics[width=\linewidth]{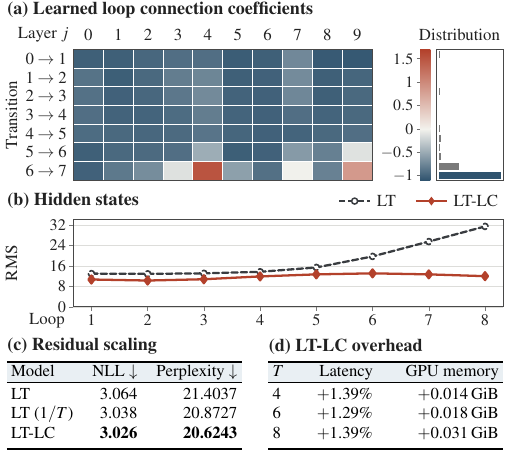}
  \end{minipage}
  \caption{\textbf{Loop connections in language modelling.} (a) After $19{,}000$ steps at $T=8$, $47$ of $70$ coefficients lie in $[-1.1,-0.9]$ (blue bar). (b) Mean hidden-state RMS after each loop. (c) Residual scaling at $T=3$ after 6B tokens, with LT-LC coefficients fixed at $-1$ (Appendix~\ref{app:language-scaling}). (d) LT-LC overhead relative to LT (Table~\ref{tab:language-costs}).}
  \label{fig:language-diagnostics}
\end{figure*}
\endgroup

\subsubsection{One model across input scales}\label{sec:experiment-scales}

We draw the input scale $c$ uniformly from either a \emph{discrete} grid $\{0.5,0.75,\ldots,5\}$ or the \emph{continuous} interval $[0.5,5]$. Each draw scales both the context and the query. To test how well one set of parameters handles multiple scales, we train LT and LT-LC separately on each mixture and share each model's parameters across all $c$.

The mixed loss in Theorem~\ref{thm:scales} weights conditional losses by $c^2$, so a lower average could hide worse predictions at small scales. Figure~\ref{fig:experiment-results}b reports the percentage reduction $100(1-\mathcal L_c(\theta)/\mathcal L_c(\theta^\ast_\nu))$ relative to the best shared scalar LT for each mixture $\nu$. Trained LT matches this reference, while LT-LC improves on it at every scale evaluated under both distributions. The gain peaks near $c=4$, drops around $c=4.7$ and rises again at $c=5$. To test whether the overall improvement depends on the choice of scales, we retrain both models and refit the reference on grids of $K$ equally spaced scales. For all tested $K\ge10$, the mixed gain is within $0.06$ percentage points of the continuous result. Appendix~\ref{app:experiment-scales} checks gains on fresh prompts. Figure~\ref{fig:scale-comparison} also compares LT-LC with per-scale LT optima.

\subsection{Numerical ICL with causal Transformers}\label{sec:experiment-numerical}

We evaluate LT and LT-LC on the noiseless linear regression task of \citet{garg2022what} using looped causal Transformers \citep{yang2024looped}. The minimum expected training loss, averaged over positions, tends to $0.25$ as $n=2d$ grows. At $d=20$ and $n=40$, it is $21/82\approx 0.2561$, while the minimum expected last context loss is $0$ (Appendix~\ref{app:experiment-numerical}).

Both models approach these minima (Figure~\ref{fig:numerical-icl}). After $500{,}000$ steps, LT-LC has lower last context loss than LT at both $T=16$ ($4.19$ vs.\ $5.49$) and $T=20$ ($5.70$ vs.\ $6.27$), in units of $10^{-4}$. LT-LC also reaches both loss thresholds earlier in each setting.

\subsection{Language modelling}\label{sec:experiment-language}

We compare LT and LT-LC on next-token prediction and zero-shot transfer at $T=4,6,8$ (Figure~\ref{fig:language-training} and Table~\ref{tab:language-results}). Both use a Llama backbone~\citep{touvron2023llama} with $D=10$ shared layers and about 212M unique trainable parameters. Our largest model ($T=8$) has 80 unrolled layers and about 1.04B effective parameters. We match the training schedule and the order of the 10B FineWeb-Edu tokens \citep{penedo2024fineweb,benallal2024smollmcorpus}. We learn the coefficients from zero or fix them at $-1$.

Both LT-LC variants outperform LT at all three loop counts on validation negative log-likelihood (NLL) and mean zero-shot accuracy across five benchmarks. At $T=8$, mean accuracy rises from $43.11\%$ to $44.70\%$ with learned coefficients (Table~\ref{tab:language-results}).

We initialise the coefficients at zero to test whether layers learn to add or subtract their previous updates. At $T=8$, $68$ of $70$ are negative, many close to $-1$ (Figure~\ref{fig:language-diagnostics}a). Fixing them at $-1$ replaces each previous update without adding parameters and yields lower NLL than learning them at all three loop counts. At $T=8$, NLL is $3.048$ (LT), $3.011$ (learned) and $2.997$ (fixed). Exact replacement might improve data efficiency because learning coefficients near $-1$ from zero takes part of the token budget.

Theorem~\ref{thm:state-norms} bounds the hidden-state RMS across loops. In Figure~\ref{fig:language-diagnostics}b, the mean RMS rises from $13.0$ to $31.4$ over eight loops in LT. In LT-LC, it stays between $10.3$ and $13.1$ and ends at $12.0$.

In a separate experiment at $T=3$ with 6B tokens, we test whether uniform residual scaling yields similar gains. Scaling each LT update by $1/T$ \citep{wang2026loopmup} lowers NLL. LT-LC achieves $1.19\%$ lower perplexity than this baseline (Figure~\ref{fig:language-diagnostics}c). For $n$ tokens of width $d$, LT costs $O(TD(n^2d+nd^2))$ per forward pass. LT-LC adds $O((T-1)Dnd)$ operations to extract and subtract residuals. At inference, storing one residual per layer adds $O(Dnd)$ space for any $T$. For \mbox{$T=4,6,8$}, latency rises by $1.29\%$--$1.39\%$ and GPU memory by $0.014$--$0.031$\,GiB (Figure~\ref{fig:language-diagnostics}d). Table~\ref{tab:language-costs} in Appendix~\ref{app:language-overhead} gives the full measurements.

\section{Conclusion}\label{sec:conclusion}

Loop Connection lets each layer reuse its previous residual update.
In linear regression, this enables momentum by combining successive gradients.
We prove that under population gradient flow, LT-LC can reach target losses faster than LT and achieve lower loss than LT with optimal alternating scalar steps.
In numerical ICL, LT-LC reaches both targets in fewer training steps.
In language modelling, replacing earlier residuals stabilises hidden-state norms, lowers validation loss and improves mean zero-shot accuracy.

\bibliographystyle{icml2027}
\begingroup
\raggedright
\bibliography{references}
\endgroup

\clearpage
\appendix
\onecolumn
\flushbottom

\setcounter{tocdepth}{3}
\hypersetup{bookmarksdepth=3,bookmarksnumbered=true,bookmarksopen=true,bookmarksopenlevel=3}
\let\addcontentsline\AppendixContentsLine
\begingroup
  \renewcommand{\contentsname}{Appendix Contents}
  \hypersetup{linktoc=all,linkcolor=black}
  \setlength{\parskip}{0pt}
  \pdfbookmark[0]{\contentsname}{appendix-contents}
  \tableofcontents
\endgroup
\clearpage

\section{Preliminaries}\label{app:regression}
\subsection{Task distributions}\label{app:task-distributions}

For each prompt, we draw $w^\ast\sim\N(0,I_d)$ independently of the inputs, so $\omega^2=1$ in Section~\ref{sec:regression}. The two settings differ only in the context noise $\xi$ in \eqref{eq:data}. In \emph{noiseless linear regression}, we set $\xi=0$. In \emph{noisy linear regression}, we draw $\xi\sim\N(0,\sigma^2I_n)$ independently of $w^\ast$ and all inputs, with $\sigma>0$. In both settings the query label is $y_q=x_q^\top w^\ast$.

\subsection{From linear self-attention to the regression update}\label{app:attention-update}

We prove by mathematical induction on the layer index $\ell$ that the attention update \eqref{eq:attn} with weights \eqref{eq:lsa-weights} produces the token matrix in \eqref{eq:lsa-state} with coefficients given by \eqref{eq:block}. The proof holds for arbitrary labels $y$.

\paragraph{Base case ($\ell=0$).}
Substituting $w_0^{\mathrm{gd}}=0$ into \eqref{eq:lsa-state} gives the last row $[y^\top\;\;0]$. The top $d$ rows are $[X^\top\;\;x_q]$, so the matrix is exactly the prompt $Z_0$ in Section~\ref{sec:regression}.

\paragraph{Inductive step.}
Suppose \eqref{eq:lsa-state} holds at layer $\ell$ for some $0\le\ell<L$. Write $w=w_\ell^{\mathrm{gd}}$ for brevity. We evaluate the two factors in \eqref{eq:attn} directly using \eqref{eq:lsa-weights} and \eqref{eq:lsa-state}. The projection $P_\ell$ keeps only the last row, and the mask $M$ zeros out the query column. Since $Q_\ell$ acts only on the features, we obtain
\[
  P_\ell Z_\ell M
  =\begin{bmatrix}
      0_{d\times n} & 0_d\\
      (y-Xw)^\top & 0
    \end{bmatrix},
  \qquad
  Z_\ell^\top Q_\ell Z_\ell
  =-\begin{bmatrix}X\\ x_q^\top\end{bmatrix}
    A_\ell^\top\begin{bmatrix}X^\top & x_q\end{bmatrix}.
\]
Only the last row can change. The zero in the query column ensures that only the context examples contribute to the sum. Using \eqref{eq:context-moments}, we obtain
\[
  \frac1n\begin{bmatrix}(y-Xw)^\top & 0\end{bmatrix}
  \begin{bmatrix}X\\ x_q^\top\end{bmatrix}
  =\frac{(y-Xw)^\top X}{n}
  =\left(\frac{X^\top y}{n}-\frac{X^\top X}{n}w\right)^\top
  =(z-Gw)^\top .
\]
Right multiplication by $-A_\ell^\top$ yields the negative transpose of the coefficient increment in \eqref{eq:block},
\[
  -(z-Gw)^\top A_\ell^\top=-\bigl(A_\ell(z-Gw)\bigr)^\top=-\delta_\ell(w)^\top .
\]
The final factor $[X^\top\;\;x_q]$ includes the query, so the same coefficient increment updates all $n+1$ predictions,
\[
  f_\ell(Z_\ell)=\frac1n\operatorname{Attn}_{P_\ell,Q_\ell}(Z_\ell)
  =\begin{bmatrix}
      0_{d\times n} & 0_d\\
      -(X \delta_\ell(w))^\top & -x_q^\top \delta_\ell(w)
    \end{bmatrix}.
\]
Adding this update to $Z_\ell$ leaves the features unchanged and replaces $w$ by $w+\delta_\ell(w)$ throughout the last row,
\[
  Z_{\ell+1}
  =\begin{bmatrix}
      X^\top & x_q\\
      \bigl(y-X(w+\delta_\ell(w))\bigr)^\top & -x_q^\top(w+\delta_\ell(w))
    \end{bmatrix}
  =\begin{bmatrix}
      X^\top & x_q\\
      (y-Xw_{\ell+1}^{\mathrm{gd}})^\top & -x_q^\top w_{\ell+1}^{\mathrm{gd}}
    \end{bmatrix}.
\]
The update $w_{\ell+1}^{\mathrm{gd}}=w+\delta_\ell(w)$ in \eqref{eq:block} therefore preserves \eqref{eq:lsa-state} at layer $\ell+1$, completing the induction.
Negating the final query entry yields $\mathrm{TF}_L(Z_0)=x_q^\top w_L^{\mathrm{gd}}$.

\paragraph{Reusing an increment across loops.}
We now show that adding the stored update with weight $\alpha_j$ preserves the form of \eqref{eq:lsa-state}. The first loop has no stored updates, so the result follows from the induction above. Suppose the input to layer $j$ in loop $t$ encodes $\widetilde w_j^{(t)}$. Separating the fixed prompt from the part that depends on the estimate gives
\[
  \widetilde Z_j^{(t)}
  = Z_0+\begin{bmatrix}
      0_{d\times n} & 0_d\\
      -(X\widetilde w_j^{(t)})^\top & -x_q^\top\widetilde w_j^{(t)}
    \end{bmatrix}.
\]
The second term is linear in the estimate. Subtracting the layer input from its output cancels $Z_0$ and replaces $\widetilde w_j^{(t)}$ in this term by $\delta_j(\widetilde w_j^{(t)})$, giving \eqref{eq:lc-affine}. In particular, the stored update changes the last entry of context column $i$ by $-x_i^\top \delta_j(\widetilde w_j^{(t)})$.

At the next visit, the second line of \eqref{eq:lc-tokens} gives the new last entry
\[
  y_i-x_i^\top w_j^{(t+1)}-\alpha_j x_i^\top \delta_j(\widetilde w_j^{(t)})
  =y_i-x_i^\top\!\left(w_j^{(t+1)}+\alpha_j \delta_j(\widetilde w_j^{(t)})\right).
\]
Replacing $(x_i,y_i)$ by $(x_q,0)$ gives the query entry. All columns thus encode the same estimate $\widetilde w_j^{(t+1)}$ from \eqref{eq:lc-coefficients}. The layer then applies the first line of \eqref{eq:lc-coefficients}. Since each loop passes its output to the next, this proves the claim by induction over layer visits.

\paragraph{Relation to the context loss.}
Expanding the least-squares loss gives
\[
  R_{X,y}(w)=\frac{\|Xw-y\|_2^2}{2n}
  =\frac12 w^\top Gw-w^\top z+\frac{y^\top y}{2n}.
\]
Since $G$ is symmetric, $\nabla R_{X,y}(w)=Gw-z$ and $\nabla^2 R_{X,y}(w)=G$.
In particular, $z=-\nabla R_{X,y}(0)$.
The increment computed by the attention layer is therefore
\[
  \delta_\ell(w)=A_\ell(z-Gw)=-A_\ell\nabla R_{X,y}(w).
\]

\section{Error Dynamics and Population Loss}\label{app:operators}

\subsection{Error operators for LT and LT-LC}\label{app:matrix-operators}

\begin{proposition}[Linearity and the error operator]\label{prop:linearity}
\LTstart{app-linearity}%
Fix $G$ and the parameters in \eqref{eq:lc-coefficients}. In LT and LT-LC, every estimate and stored increment is linear in $z$. Thus $w_D^{(T-1)}=L_T(G)z$ for some $L_T(G)\in\R^{d\times d}$, and $R_T(G)=I_d-L_T(G)G$.\LTend{app-linearity}
\end{proposition}

\begin{proof}
We use induction over layer visits. The first increment and estimate equal $A_0z$. If the estimate and stored increments are linear in $z$, so is their weighted sum $w=Lz$ entering the layer. By \eqref{eq:block}, $\delta_j(w)=A_j(I_d-GL)z$ and $w+\delta_j(w)=[L+A_j(I_d-GL)]z$. Both remain linear in $z$, giving $w_D^{(T-1)}=L_T(G)z$ after $T$ loops.

Since $w_0^{(0)}=0$, we have $e_0^{(0)}=w^\ast$. For $\xi=0$, $y=Xw^\ast$ gives $z=X^\top y/n=Gw^\ast=Ge_0^{(0)}$. Thus
\[
  e_D^{(T-1)}=w^\ast-w_D^{(T-1)}=w^\ast-L_T(G)z
   =e_0^{(0)}-L_T(G)G e_0^{(0)}
   =\bigl(I_d-L_T(G)G\bigr)e_0^{(0)}.
\]
As $e_0^{(0)}$ varies, $G$ and $L_T(G)$ remain fixed. This proves \eqref{eq:operator-error} with $R_T(G)=I_d-L_T(G)G$.
\end{proof}

\subsubsection{Updates within and across loops}\label{app:loop-order}

We follow the estimate, the error and the error operator through the two layers of each loop. For fixed $X$ and model parameters, substituting $z=Gw^\ast+X^\top\xi/n$ into Proposition~\ref{prop:linearity} gives
\[
  e_2^{(T-1)}=w^\ast-L_T(G)z
  =\big[I_d-L_T(G)G\big]w^\ast-L_T(G)\frac{X^\top\xi}{n}.
\]
The coefficient of $w^\ast$ is $R_T(G)=I_d-L_T(G)G$, independent of $\xi$. We therefore set $\xi=0$ to track this coefficient in \eqref{eq:lc-error}. At each stage, write
\[
  e_j^{(t)}=w^\ast-w_j^{(t)}=R_j^{(t)}w^\ast,\qquad
  \widetilde e_j^{(t)}=w^\ast-\widetilde w_j^{(t)}=\widetilde R_j^{(t)}w^\ast.
\]

\begin{figure}[!t]
  \centering
  \includegraphics[width=.96\linewidth]{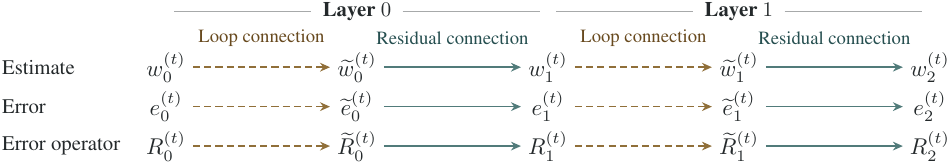}
  \caption{\textbf{Update order within loop $t$.} At layer $j$, the loop connection (dashed) adds $\alpha_j$ times the previous increment to the estimate, leaving it unchanged when $t=0$. The layer evaluates its new increment at the input marked by a tilde, and the residual connection (solid) adds it to that input. The middle column is both the output of layer $0$ and the incoming state of layer $1$.}
  \label{fig:within-loop}
\end{figure}

\noindent\textbf{Within loop $t$.}
Figure~\ref{fig:within-loop} shows the order of the updates in \eqref{eq:operator-propagation}. We start with $w_0^{(0)}=0$, $e_0^{(0)}=w^\ast$ and $R_0^{(0)}=I_d$. In loop $0$ the two layers have no stored increments, so for $j=0,1$,
\[
  \widetilde w_j^{(0)}=w_j^{(0)},\qquad
  \widetilde e_j^{(0)}=e_j^{(0)},\qquad
  \widetilde R_j^{(0)}=R_j^{(0)}.
\]
For each layer $j=0,1$ in order, apply the left column of \eqref{eq:operator-propagation} if $t\ge1$, then the right column in every loop. The first two rows follow from \eqref{eq:lc-coefficients} and \eqref{eq:lc-error}. Equating the coefficients of $w^\ast$ gives the last row.
\begin{equation}\label{eq:operator-propagation}
  \begin{array}{@{}r@{\;}l@{\qquad\qquad}r@{\;}l@{}}
    \multicolumn{2}{c}{\text{Loop connection at layer }j}
      &\multicolumn{2}{c}{\text{Residual connection at layer }j}\\[4pt]
    \widetilde w_j^{(t)} &= w_j^{(t)}+\alpha_j\delta_j(\widetilde w_j^{(t-1)})
      &w_{j+1}^{(t)} &= \widetilde w_j^{(t)}+\delta_j(\widetilde w_j^{(t)})\\[4pt]
    \widetilde e_j^{(t)} &= e_j^{(t)}-\alpha_j A_jG\widetilde e_j^{(t-1)}
      &e_{j+1}^{(t)} &= (I_d-A_jG)\widetilde e_j^{(t)}\\[4pt]
    \widetilde R_j^{(t)} &= R_j^{(t)}-\alpha_j A_jG\widetilde R_j^{(t-1)}
      &R_{j+1}^{(t)} &= (I_d-A_jG)\widetilde R_j^{(t)}.
  \end{array}
\end{equation}

\noindent\textbf{From loop $t$ to loop $t+1$.}
When $t+1<T$, the output of layer $1$ becomes the incoming state of layer $0$ in the next loop,
\[
  w_0^{(t+1)}=w_2^{(t)},\qquad
  e_0^{(t+1)}=e_2^{(t)},\qquad
  R_0^{(t+1)}=R_2^{(t)}.
\]

\subsubsection{Error operators after \texorpdfstring{$T$}{T} loops}\label{app:loop-propagation}

\begin{proposition}[Error propagation across loops]\label{prop:loop-operators}
\LTstart[10.5pt][13pt]{app-loop-operators}%
For two layers and $T\ge1$, the error operators defined by \eqref{eq:operator-error} are independent of the context noise $\xi$ and satisfy
\begin{equation}\label{eq:operator-lt}
  \begin{aligned}
    R_{\mathrm{LT},T}(G)&=\big[(I_d-A_1G)(I_d-A_0G)\big]^T,\\
    R_{\mathrm{LT\text{-}LC},T}(G)&=\begin{bmatrix}0&I_d\end{bmatrix}
    \begin{bmatrix}
      R_{\mathrm{LT},1}(G)-\alpha_0 A_0G & -\alpha_1 A_1G\\
      R_{\mathrm{LT},1}(G) & -\alpha_1 A_1G
    \end{bmatrix}^{T}
    \begin{bmatrix}I_d\\0\end{bmatrix}.\LTend{app-loop-operators}
  \end{aligned}
\end{equation}
\end{proposition}

\begin{proof}[Proof of Proposition~\ref{prop:loop-operators}]
By Proposition~\ref{prop:linearity}, $R_T(G)=I_d-L_T(G)G$ is independent of $\xi$. We use the last row of \eqref{eq:operator-propagation} to derive the two matrix powers. For LT, it suffices to track the output of each loop. For LT-LC, we also track $\widetilde R_0^{(t)}$, the operator at the input to layer $0$ after the loop connection.

In LT, $\alpha_0=\alpha_1=0$, so $\widetilde R_j^{(t)}=R_j^{(t)}$. Applying layer $0$ first and layer $1$ second gives
\[
  R_2^{(t)}=(I_d-A_1G)R_1^{(t)}
  =(I_d-A_1G)(I_d-A_0G)R_0^{(t)}
  =R_{\mathrm{LT},1}(G)R_0^{(t)}.
\]
The first loop starts from $R_0^{(0)}=I_d$, so $R_2^{(0)}=R_{\mathrm{LT},1}(G)$. For $1\le t<T$, the output of loop $t-1$ is the input to loop $t$. Substituting $R_0^{(t)}=R_2^{(t-1)}$ gives the recurrence
\[
  R_2^{(t)}=R_{\mathrm{LT},1}(G)R_2^{(t-1)}.
\]
Thus $R_2^{(t)}=[R_{\mathrm{LT},1}(G)]^{t+1}$ by induction. The last loop has index $T-1$, so
\[
  R_{\mathrm{LT},T}(G)=R_2^{(T-1)}
  =[R_{\mathrm{LT},1}(G)]^T
  =\big[(I_d-A_1G)(I_d-A_0G)\big]^T.
\]

For LT-LC, consider loop $t\ge1$ starting from $\widetilde R_0^{(t)}$, which already includes the loop connection at layer $0$. In execution order, the three remaining updates in this loop are
\[
  \begin{aligned}
    R_1^{(t)}&=(I_d-A_0G)\widetilde R_0^{(t)}
      &&\text{(residual connection at layer $0$)},\\
    \widetilde R_1^{(t)}&=R_1^{(t)}-\alpha_1 A_1G\widetilde R_1^{(t-1)}
      &&\text{(loop connection at layer $1$)},\\
    R_2^{(t)}&=(I_d-A_1G)\widetilde R_1^{(t)}
      &&\text{(residual connection at layer $1$)}.
  \end{aligned}
\]
Substituting the first two lines into the third separates the ordinary two-layer update from the contribution of the previous visit to layer $1$,
\[
  R_2^{(t)}
  =(I_d-A_1G)(I_d-A_0G)\widetilde R_0^{(t)}
   -\alpha_1(I_d-A_1G)A_1G\widetilde R_1^{(t-1)}.
\]
We can express the last term using the previous loop's output. Indeed, $(I_d-A_1G)A_1G=A_1G(I_d-A_1G)$ because both products equal $A_1G-(A_1G)^2$. Applying the last of the three updates to loop $t-1$ now gives
\[
  (I_d-A_1G)A_1G\widetilde R_1^{(t-1)}
  =A_1G\big[(I_d-A_1G)\widetilde R_1^{(t-1)}\big]
  =A_1G R_2^{(t-1)}.
\]
This step preserves the order of $A_0G$ and $A_1G$. Thus the output of loop $t$ is
\[
  R_2^{(t)}=R_{\mathrm{LT},1}(G)\widetilde R_0^{(t)}-\alpha_1 A_1G R_2^{(t-1)}.
\]

For $t+1<T$, the loop boundary in Appendix~\ref{app:loop-order} gives $R_0^{(t+1)}=R_2^{(t)}$. Applying the loop connection at layer $0$ and substituting the expression for $R_2^{(t)}$ yields
\[
  \begin{aligned}
    \widetilde R_0^{(t+1)}
      &=R_2^{(t)}-\alpha_0 A_0G\widetilde R_0^{(t)}\\
      &=R_{\mathrm{LT},1}(G)\widetilde R_0^{(t)}
        -\alpha_1 A_1G R_2^{(t-1)}
        -\alpha_0 A_0G\widetilde R_0^{(t)}\\
      &=\big[R_{\mathrm{LT},1}(G)-\alpha_0 A_0G\big]\widetilde R_0^{(t)}
        -\alpha_1 A_1G R_2^{(t-1)}.
  \end{aligned}
\]
Both $R_2^{(t)}$ and $\widetilde R_0^{(t+1)}$ depend on the same pair, $\widetilde R_0^{(t)}$ and $R_2^{(t-1)}$. Stacking the input to layer $0$ above the preceding loop's output keeps these two quantities in the same order at every loop. The upper row prepares the next input and the lower row gives the current output,
\begin{equation}\label{eq:operator-transfer}
  \begin{bmatrix}\widetilde R_0^{(t+1)}\\R_2^{(t)}\end{bmatrix}
  =
  \begin{bmatrix}
    R_{\mathrm{LT},1}(G)-\alpha_0 A_0G & -\alpha_1 A_1G\\
    R_{\mathrm{LT},1}(G) & -\alpha_1 A_1G
  \end{bmatrix}
  \begin{bmatrix}\widetilde R_0^{(t)}\\R_2^{(t-1)}\end{bmatrix}.
\end{equation}

Let $C_G$ denote the $2d\times 2d$ matrix in \eqref{eq:operator-transfer}. We claim that for $1\le k<T$,
\[
  C_G^k\begin{bmatrix}I_d\\0\end{bmatrix}
  =\begin{bmatrix}\widetilde R_0^{(k)}\\R_2^{(k-1)}\end{bmatrix}.
\]
We prove this identity by induction on the number $k$ of completed loops. Since loop indices start at $0$, the lower block records the output of loop $k-1$. The upper block gives the input to layer $0$ in loop $k$ after the loop connection.

For the base case $k=1$, consider loop $0$. The initial error is $w^\ast$, and layer $0$ has no stored increment, so the upper input is $\widetilde R_0^{(0)}=I_d$. In later loops the lower input $R_2^{(t-1)}$ contributes $-\alpha_1 A_1G R_2^{(t-1)}$ to both rows. Layer $1$ has no increment to reuse in loop $0$, so we put the zero matrix in the lower input to make this term vanish. The first multiplication gives
\[
  C_G\begin{bmatrix}I_d\\0\end{bmatrix}
  =
  \begin{bmatrix}
    [R_{\mathrm{LT},1}(G)-\alpha_0 A_0G]I_d-\alpha_1 A_1G\,0\\
    R_{\mathrm{LT},1}(G)I_d-\alpha_1 A_1G\,0
  \end{bmatrix}
  =
  \begin{bmatrix}
    R_{\mathrm{LT},1}(G)-\alpha_0 A_0G\\
    R_{\mathrm{LT},1}(G)
  \end{bmatrix}.
\]
The lower block is $R_2^{(0)}$ because both layers perform only their residual updates in loop $0$. If $T=1$, this is already the final output. If $T\ge2$, the upper block is the input to layer $0$ in loop $1$. Indeed, the loop connection in \eqref{eq:operator-propagation} gives
\[
  \widetilde R_0^{(1)}
  =R_0^{(1)}-\alpha_0 A_0G\widetilde R_0^{(0)}
  =R_2^{(0)}-\alpha_0 A_0G I_d
  =R_{\mathrm{LT},1}(G)-\alpha_0 A_0G.
\]

For the induction step, assume the claim holds for some $k$ with $1\le k<T-1$. Multiplying once more by $C_G$ gives
\[
  C_G^{k+1}\begin{bmatrix}I_d\\0\end{bmatrix}
  =C_G\left(C_G^k\begin{bmatrix}I_d\\0\end{bmatrix}\right)
  =C_G\begin{bmatrix}\widetilde R_0^{(k)}\\R_2^{(k-1)}\end{bmatrix}
  =\begin{bmatrix}\widetilde R_0^{(k+1)}\\R_2^{(k)}\end{bmatrix}.
\]
The second equality uses the induction hypothesis. The third applies \eqref{eq:operator-transfer} with $t=k$, which gives the claimed identity for $k+1$ and completes the induction.

For $T\ge2$, take $k=T-1$. The last multiplication processes loop $T-1$. There is no next loop to prepare, so we select only the lower row of $C_G$ by multiplying on the left by $\begin{bmatrix}0&I_d\end{bmatrix}$. This gives
\[
  \begin{aligned}
    \begin{bmatrix}0&I_d\end{bmatrix}C_G^T\begin{bmatrix}I_d\\0\end{bmatrix}
    &=\begin{bmatrix}0&I_d\end{bmatrix}C_G
      \begin{bmatrix}\widetilde R_0^{(T-1)}\\R_2^{(T-2)}\end{bmatrix}\\
    &=R_{\mathrm{LT},1}(G)\widetilde R_0^{(T-1)}
      -\alpha_1 A_1G R_2^{(T-2)}\\
    &=R_2^{(T-1)}=R_{\mathrm{LT\text{-}LC},T}(G).
  \end{aligned}
\]
Together with the case $T=1$, this proves the second line of \eqref{eq:operator-lt}.
\end{proof}

\noindent\textbf{Example with two loops.}
Take $A_0G=A_1G=I_d/2$ and $\alpha_0=\alpha_1=1/4$. Both models finish the first loop with $R_2^{(0)}=I_d/4$. In LT-LC the loop connection at layer $0$ changes the next input to $\widetilde R_0^{(1)}=I_d/4-I_d/8=I_d/8$. The second loop then gives
\[
  R_{\mathrm{LT\text{-}LC},2}(G)
  =\frac{I_d}{4}\,\widetilde R_0^{(1)}-\frac{I_d}{8}\,R_2^{(0)}
  =\frac{I_d}{4}\frac{I_d}{8}-\frac{I_d}{8}\frac{I_d}{4}=0.
\]
With clean labels, the loop connection at layer $1$ exactly cancels the remaining error in this example. LT applies $I_d/4$ twice and leaves $R_{\mathrm{LT},2}(G)=I_d/16$.

\subsection{Scalar recurrence and its derivatives}\label{app:scalar-operators}

\begin{proof}[Proof of Proposition~\ref{prop:scalar-steps}]
Fix $G$ and the model parameters. By Proposition~\ref{prop:linearity}, the same linear operator $R_T(G)=I_d-L_T(G)G$ acts on every task vector $w^\ast$. It is independent of the context noise by Proposition~\ref{prop:loop-operators}, so we set $\xi=0$ to study its action. Since $G$ is symmetric, it has an orthonormal eigenbasis $v_1,\ldots,v_d$ with $Gv_i=\lambda_i v_i$. For any $w^\ast$, let $c_i=v_i^\top w^\ast$. By \eqref{eq:operator-error} and linearity,
\[
  e_0^{(0)}=w^\ast=\sum_{i=1}^d c_i v_i,\qquad
  e_2^{(T-1)}=R_T(G)w^\ast
  =R_T(G)\Bigl(\sum_{i=1}^d c_i v_i\Bigr)
  =\sum_{i=1}^d c_i R_T(G)v_i.
\]
Thus it suffices to compute $R_T(G)v_i$ for each basis vector. Fix $i$ and write $v=v_i$ and $\lambda=\lambda_i$. We run the error recurrence from $e_0^{(0)}=v$ to isolate this direction, keeping the original task vector $w^\ast$ arbitrary.

For this initial error, $e_j^{(t)}=R_j^{(t)}v$ and $\widetilde e_j^{(t)}=\widetilde R_j^{(t)}v$. We claim that every error before and after each connection lies in $\operatorname{span}\{v\}$. We prove this by induction over layer visits in execution order.

For the base case, consider both layers in loop $0$. Neither has a stored increment, so $\widetilde e_j^{(0)}=e_j^{(0)}$ for $j=0,1$. Applying \eqref{eq:operator-propagation} with $A_j=a_jI_d$ and $Gv=\lambda v$ gives
\[
  \begin{aligned}
    \widetilde e_0^{(0)}&=e_0^{(0)}=v,\\
    \widetilde e_1^{(0)}&=e_1^{(0)}=(I_d-A_0G)v=(1-a_0\lambda)v,\\
    e_2^{(0)}&=(I_d-A_1G)\widetilde e_1^{(0)}
      =(1-a_1\lambda)(1-a_0\lambda)v=p(\lambda)v.
  \end{aligned}
\]
To see how the first loop connection uses these errors when $T\ge2$, recall that $e_0^{(1)}=e_2^{(0)}$. Layer $0$ combines this incoming error with its own earlier input $\widetilde e_0^{(0)}=v$, giving
\[
  \widetilde e_0^{(1)}
  =e_2^{(0)}-\alpha_0 A_0G\widetilde e_0^{(0)}
  =p(\lambda)v-\alpha_0 a_0\lambda v
  =[p(\lambda)-\beta_0\lambda]v.
\]

For the induction step, consider layer $j$ in loop $1\le t<T$ and assume that all errors computed before this visit lie in $\operatorname{span}\{v\}$. The incoming error $e_j^{(t)}$ is the previous loop's output $e_2^{(t-1)}$ if $j=0$, or the output of layer $0$ in the current loop if $j=1$. The error $\widetilde e_j^{(t-1)}$ comes from the previous visit to the same layer. The induction hypothesis therefore gives scalars $c_{\mathrm{in}}$ and $c_{\mathrm{prev}}$ such that
\[
  e_j^{(t)}=c_{\mathrm{in}}v,\qquad
  \widetilde e_j^{(t-1)}=c_{\mathrm{prev}}v.
\]
Applying the loop connection first, we obtain
\[
  \widetilde e_j^{(t)}
  =e_j^{(t)}-\alpha_j A_jG\widetilde e_j^{(t-1)}
  =c_{\mathrm{in}}v-\alpha_j a_j c_{\mathrm{prev}}Gv
  =(c_{\mathrm{in}}-\beta_j\lambda c_{\mathrm{prev}})v.
\]
Thus $\widetilde e_j^{(t)}=cv$ with $c=c_{\mathrm{in}}-\beta_j\lambda c_{\mathrm{prev}}$. The residual connection then gives
\[
  e_{j+1}^{(t)}
  =(I_d-A_jG)\widetilde e_j^{(t)}
  =c(v-a_jGv)
  =c(1-a_j\lambda)v.
\]
Both new errors lie in $\operatorname{span}\{v\}$, completing the induction.

We now express the final error in two ways. The last layer has index $j=1$ in loop $t=T-1$, so its output error is $e_2^{(T-1)}$. Substituting $D=2$ and $e_0^{(0)}=v$ into the definition of the error operator in \eqref{eq:operator-error} gives
\[
  e_2^{(T-1)}=R_T(G)e_0^{(0)}=R_T(G)v.
\]
By the induction above, $e_2^{(T-1)}\in\operatorname{span}\{v\}$, so $e_2^{(T-1)}=c_{\mathrm{final}}v$ for a unique scalar $c_{\mathrm{final}}$. The initial coefficient is $1$ because $e_0^{(0)}=v$. The two updates depend on the chosen direction only through $\beta_j\lambda$ and $1-a_j\lambda$. Thus eigenvectors with the same eigenvalue yield the same sequence of coefficients. For fixed parameters and $T$, we write $r_T(\lambda)=c_{\mathrm{final}}$. Combining the two expressions gives
\[
  R_T(G)v=e_2^{(T-1)}=c_{\mathrm{final}}v=r_T(\lambda)v.
\]
Applying this identity to each $v_i$ and restoring the original coefficients $c_i$ gives the final error for the task vector $w^\ast$,
\[
  e_2^{(T-1)}=R_T(G)w^\ast
  =\sum_{i=1}^d c_i r_T(\lambda_i)v_i.
\]

We next compute $r_T(\lambda)$ for each model. Write $p=p(\lambda)=(1-a_0\lambda)(1-a_1\lambda)$. In LT, the calculation for loop $0$ applies to every loop. Since $R_{\mathrm{LT},1}(G)v=pv$, the first line of \eqref{eq:operator-lt} gives
\[
  r_{\mathrm{LT},T}(\lambda)v
  =R_{\mathrm{LT},T}(G)v
  =[R_{\mathrm{LT},1}(G)]^T v
  =p^T v.
\]
As $v\ne0$, this proves \eqref{eq:lt-polynomial}.

In LT-LC, we track two errors along $v$. For $1\le t<T-1$, multiplying \eqref{eq:operator-transfer} on the right by $v$ gives
\[
  \begin{bmatrix}\widetilde e_0^{(t+1)}\\e_2^{(t)}\end{bmatrix}
  =\begin{bmatrix}\widetilde R_0^{(t+1)}v\\R_2^{(t)}v\end{bmatrix}
  =C_G\begin{bmatrix}\widetilde R_0^{(t)}v\\R_2^{(t-1)}v\end{bmatrix}
  =C_G\begin{bmatrix}\widetilde e_0^{(t)}\\e_2^{(t-1)}\end{bmatrix}.
\]
By the induction above, we can write the input to layer $0$ as $\widetilde e_0^{(t)}=s_1v$ and the previous loop's output as $e_2^{(t-1)}=s_2v$. For any such coefficients, we expand the two rows of $C_G$ using $R_{\mathrm{LT},1}(G)v=pv$ and $\alpha_j A_jGv=\alpha_j a_j\lambda v=\beta_j\lambda v$. This gives
\[
  \begin{aligned}
    C_G\begin{bmatrix}s_1v\\s_2v\end{bmatrix}
    &=
    \begin{bmatrix}
      [R_{\mathrm{LT},1}(G)-\alpha_0 A_0G]s_1v-\alpha_1 A_1G s_2v\\
      R_{\mathrm{LT},1}(G)s_1v-\alpha_1 A_1G s_2v
    \end{bmatrix}\\
    &=
    \begin{bmatrix}
      [(p-\beta_0\lambda)s_1-\beta_1\lambda s_2]v\\
      [ps_1-\beta_1\lambda s_2]v
    \end{bmatrix}.
  \end{aligned}
\]
Reading off the coefficients of $v$ in these two rows yields the $2\times2$ matrix $C_\lambda$,
\[
  \begin{bmatrix}
    (p-\beta_0\lambda)s_1-\beta_1\lambda s_2\\
    ps_1-\beta_1\lambda s_2
  \end{bmatrix}
  =C_\lambda\begin{bmatrix}s_1\\s_2\end{bmatrix},
  \qquad
  C_\lambda=
  \begin{bmatrix}
    p-\beta_0\lambda & -\beta_1\lambda\\
    p & -\beta_1\lambda
  \end{bmatrix}.
\]

We now apply this calculation to the initialisation in \eqref{eq:operator-lt}. The upper block carries the initial error $v$, and the zero in the lower block accounts for the absence of a stored increment at layer $1$. Thus
\[
  \begin{bmatrix}I_d\\0\end{bmatrix}v
  =\begin{bmatrix}v\\0\end{bmatrix}
  =\begin{bmatrix}1\cdot v\\0\cdot v\end{bmatrix}.
\]
The first multiplication by $C_G$ gives
\[
  \begin{aligned}
    C_G\begin{bmatrix}v\\0\end{bmatrix}
    &=
    \begin{bmatrix}
      R_{\mathrm{LT},1}(G)-\alpha_0 A_0G & -\alpha_1 A_1G\\
      R_{\mathrm{LT},1}(G) & -\alpha_1 A_1G
    \end{bmatrix}
    \begin{bmatrix}v\\0\end{bmatrix}\\
    &=
    \begin{bmatrix}
      R_{\mathrm{LT},1}(G)v-\alpha_0 A_0Gv\\
      R_{\mathrm{LT},1}(G)v
    \end{bmatrix}
    =
    \begin{bmatrix}(p-\beta_0\lambda)v\\pv\end{bmatrix}.
  \end{aligned}
\]
The lower vector is the output error of loop $0$. Since both layers use only their residual updates in this loop, $e_2^{(0)}=R_{\mathrm{LT},1}(G)v=pv$. The lower entry of the coefficient column is therefore $p$. For $T\ge2$, the upper vector is the input error $\widetilde e_0^{(1)}$ for the next loop. The vector and coefficient updates agree term by term,
\[
  \begin{bmatrix}\widetilde e_0^{(1)}\\e_2^{(0)}\end{bmatrix}
  =\begin{bmatrix}(p-\beta_0\lambda)v\\pv\end{bmatrix},
  \qquad
  C_\lambda\begin{bmatrix}1\\0\end{bmatrix}
  =\begin{bmatrix}p-\beta_0\lambda\\p\end{bmatrix}.
\]
Each subsequent multiplication by $C_G$ updates the two coefficients by $C_\lambda$. Hence after $T$ multiplications,
\[
  C_G^T\begin{bmatrix}v\\0\end{bmatrix}
  =\begin{bmatrix}(C_\lambda^T)_{11}v\\(C_\lambda^T)_{21}v\end{bmatrix}.
\]
The two entries come from the first column of $C_\lambda^T$ because the initial coefficients are $1$ and $0$. The readout in \eqref{eq:operator-lt} selects the lower vector, giving
\[
  R_{\mathrm{LT\text{-}LC},T}(G)v
  =\begin{bmatrix}0&I_d\end{bmatrix}C_G^T\begin{bmatrix}v\\0\end{bmatrix}
  =(C_\lambda^T)_{21}v.
\]
Comparing the coefficients of $v$ yields
\[
  r_{\mathrm{LT\text{-}LC},T}(\lambda)
  =\begin{bmatrix}0&1\end{bmatrix}C_\lambda^T\begin{bmatrix}1\\0\end{bmatrix}
  =(C_\lambda^T)_{21}.
\]

For one loop, $(C_\lambda)_{21}=p$. For two loops, multiply the second row of $C_\lambda$ by its first column. With $b=\beta_0+\beta_1$, this gives
\[
  r_{\mathrm{LT\text{-}LC},2}(\lambda)
  =(C_\lambda^2)_{21}
  =\begin{bmatrix}p&-\beta_1\lambda\end{bmatrix}
   \begin{bmatrix}p-\beta_0\lambda\\p\end{bmatrix}
  =p(p-\beta_0\lambda)-\beta_1\lambda p
  =p(p-b\lambda).
\]
To relate higher powers to these two initial values, we use the Cayley--Hamilton identity for a $2\times2$ matrix,
\[
  C_\lambda^2=\operatorname{tr}(C_\lambda)C_\lambda-\det(C_\lambda)I_2.
\]
The trace and determinant are
\[
  \begin{aligned}
    \operatorname{tr}(C_\lambda)&=(p-\beta_0\lambda)-\beta_1\lambda=p-b\lambda,\\
    \det(C_\lambda)&=(p-\beta_0\lambda)(-\beta_1\lambda)-(-\beta_1\lambda)p
      =\beta_0\beta_1\lambda^2.
  \end{aligned}
\]
Substituting these expressions and multiplying by $C_\lambda^{T-2}$ gives, for $T\ge3$,
\[
  C_\lambda^T=(p-b\lambda)C_\lambda^{T-1}-\beta_0\beta_1\lambda^2 C_\lambda^{T-2}.
\]
Taking the lower-left entry on both sides and using $(C_\lambda^k)_{21}=r_{\mathrm{LT\text{-}LC},k}(\lambda)$ for each positive $k$ gives
\[
  r_{\mathrm{LT\text{-}LC},T}(\lambda)
  =(p-b\lambda)r_{\mathrm{LT\text{-}LC},T-1}(\lambda)
   -\beta_0\beta_1\lambda^2 r_{\mathrm{LT\text{-}LC},T-2}(\lambda).
\]
This explains why the recurrence in \eqref{eq:two-block-polynomial} starts at $T=3$. At $T=2$, the last matrix power would be $C_\lambda^0=I_2$, whose lower-left entry is $0$, whereas the initial error coefficient is $1$.

Finally, $p(0)=1$ and $\deg p\le2$, so $p^T$ has constant term $1$ and degree at most $2T$ for LT. For LT-LC, the two initial polynomials $p$ and $p(p-b\lambda)$ have constant term $1$ and degrees at most $2$ and $4$, respectively. Suppose the bounds in \eqref{eq:error-multiplier} hold for $T-1$ and $T-2$. At $\lambda=0$, \eqref{eq:two-block-polynomial} gives $r_T(0)=r_{T-1}(0)=1$. The first term of the recurrence has degree at most $2+2(T-1)=2T$, and the second has degree at most $2+2(T-2)=2T-2$. Their difference therefore has degree at most $2T$, completing the induction.
\end{proof}

\paragraph{Generating function.}
The recurrence in \eqref{eq:two-block-polynomial} computes the LT-LC error multiplier one loop at a time. To study how the loop connection coefficients affect the loss for arbitrary $T$, we need first derivatives in Proposition~\ref{prop:equal-descent} and a second-order expansion in Proposition~\ref{prop:distinct-descent}. A generating function lets us differentiate or expand a single expression and then read off the result for any loop count.

Fix $\lambda$ and write $r_T=r_{\mathrm{LT\text{-}LC},T}(\lambda)$ and $p=p(\lambda)$. Since $T$ loops have $T-1$ loop boundaries, we record $r_T$ as the coefficient of $q^{T-1}$ in the formal power series
\[
  E(q)=\sum_{T\ge1}r_T q^{T-1}
        =r_1+r_2q+r_3q^2+r_4q^3+\cdots.
\]
We use $q$ only to index the coefficients. The notation $[q^{T-1}]E(q)$ means the coefficient of $q^{T-1}$ in $E(q)$. For example, $[q^2]E(q)=r_3$ is the error multiplier after three loops.

To derive an equation for $E(q)$, first move all terms of \eqref{eq:two-block-polynomial} to one side,
\[
  r_T-(p-b\lambda)r_{T-1}+\beta_0\beta_1\lambda^2 r_{T-2}=0,\qquad T\ge3.
\]
We want the three terms on the left to contribute to the same power of $q$. In $E(q)$, $r_T$ already multiplies $q^{T-1}$, whereas $r_{T-1}$ multiplies $q^{T-2}$ and $r_{T-2}$ multiplies $q^{T-3}$. Multiplying $E(q)$ by $q$ or $q^2$ raises each exponent by one or two, respectively,
\[
  \begin{aligned}
    E(q)    &= r_1+r_2q+r_3q^2+r_4q^3+\cdots,\\
    qE(q)   &= r_1q+r_2q^2+r_3q^3+\cdots,\\
    q^2E(q) &= r_1q^2+r_2q^3+\cdots.
  \end{aligned}
\]
For example, the coefficients of $q^2$ in these three series are $r_3$, $r_2$ and $r_1$. To reproduce the recurrence at $T=3$, we subtract $(p-b\lambda)qE(q)$ from $E(q)$ and add $\beta_0\beta_1\lambda^2q^2E(q)$. Substituting for $r_3$ from \eqref{eq:two-block-polynomial} shows why the coefficient of $q^2$ vanishes,
\[
  r_3-(p-b\lambda)r_2+\beta_0\beta_1\lambda^2r_1
  =\big[(p-b\lambda)r_2-\beta_0\beta_1\lambda^2r_1\big]
    -(p-b\lambda)r_2+\beta_0\beta_1\lambda^2r_1=0.
\]
For every $T\ge3$, the coefficients of $q^{T-1}$ in the three series are $r_T$, $r_{T-1}$ and $r_{T-2}$, so the same combination vanishes by \eqref{eq:two-block-polynomial}. The recurrence starts at $T=3$, leaving the linear and constant terms to check separately. Since $q^2E(q)$ starts at $q^2$, only the first two series contribute to the coefficient of $q$. The initial values give
\[
  r_2-(p-b\lambda)r_1=p(p-b\lambda)-(p-b\lambda)p=0.
\]
Only $E(q)$ contributes to the constant term, which is $r_1=p$. Collecting all powers of $q$ gives
\[
  \begin{aligned}
    E(q)-(p-b\lambda)qE(q)+\beta_0\beta_1\lambda^2q^2E(q)
       &=p+0q+0q^2+\cdots=p,\\
    \big[1-q(p-b\lambda)+q^2\beta_0\beta_1\lambda^2\big]E(q)&=p.
  \end{aligned}
\]
Dividing by the factor in brackets and using $b=\beta_0+\beta_1$ gives
\begin{equation}\label{eq:gen-filter}
  E(q)=\frac{p}{1-q(p-b\lambda)+q^2\beta_0\beta_1\lambda^2}
    =\frac{p}{(1+q\beta_0\lambda)(1+q\beta_1\lambda)-qp}.
\end{equation}
To recover an explicit expression for $r_T$, expand the first fraction in \eqref{eq:gen-filter} as a geometric series,
\[
  E(q)=p\sum_{m\ge0}\big[q(p-b\lambda)-q^2\beta_0\beta_1\lambda^2\big]^m.
\]
In the $m$th power, choosing the quadratic term from $k$ factors and the linear term from the other $m-k$ factors gives $\binom{m}{k}$ identical contributions of degree $2k+(m-k)=m+k$ in $q$. To obtain $q^{T-1}$ we need $m=T-1-k$. The constraint $0\le k\le m$ then gives $0\le k\le\lfloor(T-1)/2\rfloor$. Substituting for $m$ yields
\[
  r_{\mathrm{LT\text{-}LC},T}(\lambda)=[q^{T-1}]E(q)
    =p\sum_{k=0}^{\lfloor (T-1)/2\rfloor}
      \binom{T-1-k}{k}(-\beta_0\beta_1\lambda^2)^k(p-b\lambda)^{T-1-2k}.
\]

\phantomsection
\paragraph{Derivatives with respect to loop connection coefficients and step sizes.}\label{app:lc-derivatives}
At $\alpha_0=\alpha_1=0$, the derivatives of $r_T$ for $j=0,1$ and $p=p(\lambda)$ are
\begin{equation}\label{eq:lc-derivatives}
  \begin{aligned}
    \partial_{a_j}r_T(\lambda)&=-T\lambda(1-a_{1-j}\lambda)p^{T-1},\\
    \partial_{\alpha_j}r_T(\lambda)&=-(T-1)a_j\lambda p^{T-1}.
  \end{aligned}
\end{equation}
The first line applies to both models and the second to LT-LC. Since $r_T=p^T$ at zero coefficients, differentiating \eqref{eq:lt-polynomial} gives the first line. For the second, differentiation acts on each coefficient of the series, so $\partial_{\alpha_j}r_T=[q^{T-1}]\partial_{\alpha_j}E(q)$. Differentiate the denominator in the last fraction of \eqref{eq:gen-filter} using $\beta_j=a_j\alpha_j$. At $\alpha_0=\alpha_1=0$, the denominator is $1-qp$ and its derivative is $qa_j\lambda$. The quotient rule and the expansion of $(1-qp)^{-2}$ give
\[
  \left.\frac{\partial E(q)}{\partial\alpha_j}\right|_{\alpha_0=\alpha_1=0}
  =-\frac{qa_j\lambda p}{(1-qp)^2}
  =-a_j\lambda\sum_{m\ge0}(m+1)p^{m+1}q^{m+1}.
\]
The constant term is zero, as expected for $T=1$. For $T\ge2$, the power $q^{T-1}$ occurs at $m=T-2$, giving $-(T-1)a_j\lambda p^{T-1}$ in \eqref{eq:lc-derivatives}.
The factor $T-1$ counts the loop boundaries at which layer $j$ can reuse an increment. For one such reuse, the factors before layer $j$ in the source loop and those from layer $j$ onward in the next loop form one complete product $p(\lambda)$. The other $T-2$ loops contribute $p(\lambda)^{T-2}$. The step size $a_j$ enters all $T$ loops through its factor in $p(\lambda)$.

\subsection{From prediction error to population loss}\label{app:population-average}\label{app:operator-mse}\label{app:population}

\begin{proof}[Derivation of \eqref{eq:population-loss} and \eqref{eq:population-spectral}]
Fix $\theta$ and set $\xi=0$. The mask in \eqref{eq:attn} makes the final coefficient error independent of $x_q$. Substituting \eqref{eq:operator-error} into \eqref{eq:lc-query-error} and averaging over $X$ and $w^\ast$ gives
\[
  \operatorname{MSE}(\theta)
  =\E_{X,w^\ast}\!\left[\E_{x_q}\!\left[(y_q-\widehat y_q)^2\mid X,w^\ast\right]\right]
  =\E_{X,w^\ast}\!\left[\|R_T(G)w^\ast\|_2^2\right]
  =\E_G\!\left[\E_{w^\ast}\!\left[\|R_T(G)w^\ast\|_2^2\mid G\right]\right].
\]
The last equality holds because $X$ enters only through $G=X^\top X/n$. Fix $G$ and write $R=R_T(G)$. Since $w^\ast$ is independent of $G$, Section~\ref{sec:regression} gives $\E_{w^\ast}[w^\ast(w^\ast)^\top\mid G]=\omega^2 I_d$. Using the cyclic property and linearity of the trace, we obtain
\[
  \begin{aligned}
    \E_{w^\ast}\!\left[\|Rw^\ast\|_2^2\mid G\right]
    &=\E_{w^\ast}\!\left[(w^\ast)^\top R^\top Rw^\ast\mid G\right]
     =\E_{w^\ast}\!\left[\operatorname{tr}\!\left(R^\top Rw^\ast(w^\ast)^\top\right)\mid G\right]\\
    &=\operatorname{tr}\!\left(R^\top R\,\E_{w^\ast}[w^\ast(w^\ast)^\top\mid G]\right)
     =\omega^2\operatorname{tr}(R^\top R)=\omega^2\|R\|_F^2.
  \end{aligned}
\]
Averaging over $G$ gives $\operatorname{MSE}(\theta)=\omega^2\E_G[\|R_T(G)\|_F^2]$. For the zero predictor, $y_q=x_q^\top w^\ast$ and $\E_{x_q}[x_qx_q^\top]=I_d$ give
\[
  \E_{w^\ast,x_q}[y_q^2]
  =\E_{w^\ast}\!\left[(w^\ast)^\top\E_{x_q}[x_qx_q^\top]w^\ast\right]
  =\E_{w^\ast}\|w^\ast\|_2^2=\operatorname{tr}(\omega^2 I_d)=d\omega^2.
\]
Substituting both expectations into \eqref{eq:normalized-loss} cancels the task variance $\omega^2$ and gives
\[
  \mathcal L(\theta)=\frac{\omega^2\E_G[\|R_T(G)\|_F^2]}{2d\omega^2}
  =\frac{1}{2d}\E_G\!\left[\|R_T(G)\|_F^2\right].
\]
For $A_j=a_jI_d$, let $v_1,\ldots,v_d$ be an orthonormal eigenbasis of $G$ with eigenvalues $\lambda_1,\ldots,\lambda_d$. Proposition~\ref{prop:scalar-steps} gives $Rv_i=r_T(\lambda_i)v_i$. Computing the trace in this basis yields
\[
  \|R\|_F^2=\operatorname{tr}(R^\top R)
  =\sum_{i=1}^d v_i^\top R^\top Rv_i
  =\sum_{i=1}^d\|Rv_i\|_2^2
  =\sum_{i=1}^d r_T(\lambda_i)^2.
\]
Substituting this identity into \eqref{eq:population-loss} proves \eqref{eq:population-spectral}.
\end{proof}

Since $r_T(0)=1$, each zero eigenvalue contributes one to the sum of squared multipliers. For $n<d$, at least $d-n$ eigenvalues vanish, so \eqref{eq:population-spectral} gives $\mathcal L\ge(d-n)/(2d)$.

\paragraph{Noisy context labels.}
Write $L=L_T(G)$ and $R=I_d-LG$ as in Proposition~\ref{prop:linearity}. For noisy labels, $z=Ge_0^{(0)}+X^\top\xi/n$, so $e_D^{(T-1)}=Re_0^{(0)}-LX^\top\xi/n$. At fixed $X$ and $\xi$, the final error is affine in the initial error. The noise term can increase or decrease the squared error on a single prompt. At fixed $X,w^\ast$, \eqref{eq:lc-query-error} gives
\[
  \begin{aligned}
    \E_{\xi,x_q}\!\left[(y_q-\widehat y_q)^2\mid X,w^\ast\right]
    &=\E_\xi\!\left[\left\|Rw^\ast-L\frac{X^\top\xi}{n}\right\|_2^2\middle| X,w^\ast\right]\\
    &=\|Rw^\ast\|_2^2+
      \E_\xi\!\left[\left\|L\frac{X^\top\xi}{n}\right\|_2^2\middle| X,w^\ast\right].
  \end{aligned}
\]
The cross term vanishes because $\E[\xi\mid X,w^\ast]=0$. Using $\E[\xi\xi^\top\mid X,w^\ast]=\sigma^2I_n$ gives
\[
  \E_\xi\!\left[\left\|L\frac{X^\top\xi}{n}\right\|_2^2\middle|X,w^\ast\right]
  =\frac{\sigma^2}{n^2}\operatorname{tr}(LX^\top XL^\top)
  =\frac{\sigma^2}{n}\operatorname{tr}(LGL^\top).
\]
Since $\E[w^\ast(w^\ast)^\top\mid X]=\omega^2 I_d$, averaging $\|Rw^\ast\|_2^2$ over tasks gives $\omega^2\|R\|_F^2$. Thus
\begin{equation}\label{eq:operator-risk}
  \E_{w^\ast,\xi,x_q}\!\left[(y_q-\widehat y_q)^2\mid X\right]
  =\omega^2\|R\|_F^2+\frac{\sigma^2}{n}\operatorname{tr}(LGL^\top).
\end{equation}
Setting $\sigma^2=0$ recovers the noiseless case. Averaging over $X$ gives the population MSE in \eqref{eq:icl-mse}.
Applying the same normalisation to \eqref{eq:operator-risk} gives
\begin{equation}\label{eq:population-noisy}
  \mathcal L=\frac{1}{2d}\E_G\!\left[
    \|R_T(G)\|_F^2+\frac{\sigma^2}{n\omega^2}
    \operatorname{tr}\!\big(L_T(G)G L_T(G)^\top\big)\right].
\end{equation}

\subsection{Population gradient flow and scalar invariance}\label{app:population-flow}

\begin{proposition}[Scalar invariance under population gradient flow]\label{prop:scalar-invariance}
\LTstart{app-scalar-invariance}%
Consider LT or LT-LC with noiseless or noisy context labels as in Section~\ref{sec:regression}. Suppose $A_j(0)=a_j(0)I_d$ for $j=0,1$. Then under \eqref{eq:training-flow}, $A_j(\tau)=a_j(\tau)I_d$ for all $\tau\ge0$. The scalar parameters satisfy
\[
  \frac{da_j}{d\tau}=-\frac{1}{d}\partial_{a_j}\mathcal L,\qquad
  \frac{d\alpha_j}{d\tau}=-\kappa\,\partial_{\alpha_j}\mathcal L,
\]
where the second equation applies only to LT-LC.\LTend{app-scalar-invariance}
\end{proposition}

\begin{proof}[Proof of Proposition~\ref{prop:scalar-invariance}]
We adapt the symmetry argument of \citet[Appendix~C.2]{bordelon2026theory} to include the stored increments and trainable loop connection coefficients. Take arbitrary $z\in\R^d$ in \eqref{eq:lc-coefficients}. For orthogonal $Q$, set $G'=QGQ^\top$, $z'=Qz$ and $A_j'=QA_jQ^\top$, leaving $\alpha_0,\alpha_1$ unchanged. At the transformed estimate $Qw$, the increment in \eqref{eq:block} is
\[
  A_j'(z'-G'Qw)=QA_jQ^\top(Qz-QGw)=Q A_j(z-Gw).
\]
Both additions in \eqref{eq:lc-coefficients} commute with $Q$ since $Q(w+\alpha_j f)=Qw+\alpha_j Qf$. Starting from zero, every estimate and stored increment therefore transforms by $Q$. Write $L=L_T(G)$ and $R=R_T(G)$, with primes for the transformed system. Since $L'Qz=QLz$ for every $z$, we obtain
\[
  L'=QLQ^\top,\qquad R'=I_d-L'G'=Q(I_d-LG)Q^\top=QRQ^\top.
\]
Using $Q^\top Q=I_d$ and cyclicity of the trace, the two terms in \eqref{eq:population-noisy} satisfy
\[
  \|R'\|_F^2=\operatorname{tr}(QR^\top RQ^\top)=\|R\|_F^2,\qquad
  \operatorname{tr}(L'G'L'^\top)=\operatorname{tr}(QLGL^\top Q^\top)=\operatorname{tr}(LGL^\top).
\]
The Gaussian design gives $XQ^\top\stackrel{d}{=}X$, hence $G'\stackrel{d}{=}G$. Averaging over $G$ in \eqref{eq:population-loss} and \eqref{eq:population-noisy} gives the same invariance in both settings,
\[
  \mathcal L(QA_0Q^\top,QA_1Q^\top,\alpha)=\mathcal L(A_0,A_1,\alpha),
\]
where $\alpha=(\alpha_0,\alpha_1)$ is arbitrary for LT-LC and omitted for LT.

\noindent\textit{Why the gradients remain scalar.}
At $A_0=a_0I_d$ and $A_1=a_1I_d$, conjugation fixes both matrices. Let $H_j=\nabla_{A_j}\mathcal L$. Replacing $A_j$ by $A_j+uB$ for arbitrary $B\in\R^{d\times d}$ and differentiating at $u=0$ gives
\[
  \langle H_j,B\rangle_F=\langle H_j,QBQ^\top\rangle_F
    =\operatorname{tr}(H_j^\top QBQ^\top)
    =\langle Q^\top H_jQ,B\rangle_F.
\]
Since $B$ is arbitrary, $H_j=Q^\top H_jQ$ for all orthogonal $Q$. For $Q=\operatorname{diag}(\epsilon_1,\ldots,\epsilon_d)$ with $\epsilon_i=\pm1$, this forces $(H_j)_{ik}=\epsilon_i\epsilon_k(H_j)_{ik}$. For $i\ne k$, taking $\epsilon_i=-1$ and $\epsilon_k=1$ gives $(H_j)_{ik}=0$. Taking $Q$ to swap $i$ and $k$ gives $(H_j)_{ii}=(H_j)_{kk}$. Hence $H_j=c_jI_d$ for each $j$, even when $a_0\ne a_1$.

\noindent\textit{Origin of the factor $1/d$.}
Changing $a_j$ moves all $d$ diagonal entries together. By the chain rule,
\[
  \partial_{a_j}\mathcal L
   =\left\langle H_j,\frac{\partial A_j}{\partial a_j}\right\rangle_F
   =\langle c_jI_d,I_d\rangle_F=c_j\operatorname{tr}(I_d)=dc_j.
\]
At every scalar pair, \eqref{eq:training-flow} gives $dA_j/d\tau=-c_jI_d$. Thus the vector field is tangent to the subspace of scalar matrices for all $\alpha_0,\alpha_1$. Existence and uniqueness, proved below, keep the trajectory in this subspace for all $\tau\ge0$. Since $A_j=a_j I_d$, each diagonal entry satisfies
\[
  \frac{da_j}{d\tau}
  =\left(\frac{dA_j}{d\tau}\right)_{ii}
  =-c_j=-\frac{1}{d}\partial_{a_j}\mathcal L
  \qquad (i=1,\ldots,d).
\]
Direct scalar training at unit rate gives $da_j/d\tau=-\partial_{a_j}\mathcal L$. In both cases the loop connection coefficients satisfy $d\alpha_j/d\tau=-\kappa\,\partial_{\alpha_j}\mathcal L$.
\end{proof}

\paragraph{Existence for all training times.}
We first show that \eqref{eq:training-flow} has a unique local solution from any initial matrices. In Proposition~\ref{prop:linearity}, the first increment $A_0z$ has no factor of $G$ in its coefficient. Each subsequent layer maps an input $Lz$ to $[L+A_j(I_d-GL)]z$, increasing the degree in $G$ by at most one. Adding a stored increment in \eqref{eq:lc-coefficients} cannot raise the maximum degree reached so far. After $2T$ layer visits, $L_T$ therefore has degree at most $2T-1$ and $R_T=I_d-L_TG$ has degree at most $2T$. The two terms in \eqref{eq:population-noisy} satisfy
\[
  \deg_G\|R_T\|_F^2\le 2(2T)=4T,\qquad
  \deg_G\operatorname{tr}(L_TGL_T^\top)\le 2(2T-1)+1=4T-1.
\]
Their coefficients are polynomials in the trainable parameters. Since $G=X^\top X/n$ has finite moments of every order under the Gaussian design, averaging over $G$ leaves a polynomial loss. Its gradient is locally Lipschitz, so the Picard--Lindel\"of theorem gives local existence and uniqueness.

To extend the solution, we bound how far the parameters can move as the loss decreases. Let $\vartheta$ collect the entries of $A_0,A_1$ and, for LT-LC, the two coefficients $\alpha_j/\sqrt{\kappa}$. This scaling accounts for the relative learning rate in \eqref{eq:training-flow}, since $d(\alpha_j/\sqrt{\kappa})/d\tau=-\sqrt{\kappa}\,\partial_{\alpha_j}\mathcal L$. The chain rule gives
\[
  \begin{aligned}
    \frac{d\mathcal L}{d\tau}
    &=\sum_{j=0}^1\left\langle\nabla_{A_j}\mathcal L,\frac{dA_j}{d\tau}\right\rangle_F
      +\sum_{j=0}^1\partial_{\alpha_j}\mathcal L\,\frac{d\alpha_j}{d\tau}\\
    &=-\sum_{j=0}^1\|\nabla_{A_j}\mathcal L\|_F^2-\kappa\|\nabla_\alpha\mathcal L\|_2^2
      =-\left\|\frac{d\vartheta}{d\tau}\right\|_2^2,
  \end{aligned}
\]
where LT omits the terms involving $\alpha$. Integrating between any two times $0\le s<\tau$ in the interval of existence gives
\[
  \int_s^\tau\left\|\frac{d\vartheta(u)}{du}\right\|_2^2\,du
  =\mathcal L(s)-\mathcal L(\tau)\le\mathcal L(0),
\]
since the loss is nonnegative and nonincreasing. By the fundamental theorem of calculus and Cauchy--Schwarz,
\[
  \|\vartheta(\tau)-\vartheta(s)\|_2^2
  =\left\|\int_s^\tau\frac{d\vartheta(u)}{du}\,du\right\|_2^2
  \le(\tau-s)\int_s^\tau\left\|\frac{d\vartheta(u)}{du}\right\|_2^2\,du
  \le(\tau-s)\mathcal L(0).
\]
Suppose the maximal interval were $[0,\tau_{\max})$ with $\tau_{\max}<\infty$. As $s,\tau\uparrow\tau_{\max}$, the bound tends to zero. Hence $\vartheta(\tau)$ satisfies the Cauchy criterion and has a finite limit. Local existence at this limit extends the solution beyond $\tau_{\max}$, a contradiction. Thus the solution exists uniquely for all $\tau\ge0$. For direct scalar training, the same proof uses $a_0,a_1$ in place of the matrix entries in $\vartheta$. On any fixed finite interval, continuous dependence on the initial parameters keeps trajectories from nearby matrix initialisations close to the scalar trajectory.

\subsection{Strict positivity of spectral averages}\label{app:spectral-representation}

The descent proofs require strict inequalities after averaging over the eigenvalues of $G$, even when $n<d$. For any nonzero polynomial $q$ that is nonnegative on $[0,\infty)$, we have
\[
  \frac1d\E_G\!\left[\sum_{i=1}^d q(\lambda_i)\right]>0.
\]
Since $q$ has only finitely many roots, choose $\lambda>0$ with $q(\lambda)>0$. For any unit vector $v$, taking the first row of $X$ to be $\sqrt{n\lambda}\,v^\top$ and the other rows zero gives $G=\lambda vv^\top$. Every neighbourhood of this design has positive Gaussian probability, so $\lambda vv^\top$ belongs to the support of $G$. Its largest eigenvalue is $\lambda$. By continuity, $q(\lambda_{\max}(G))$ stays positive for all sufficiently close designs. Thus the sum is always nonnegative and is positive with positive probability. Taking $q(\lambda)=\lambda^2(1-a\lambda)^{4T-2}$ gives $C>0$ in Proposition~\ref{prop:equal-descent}.

All moments are finite since $0\le\lambda_i\le\operatorname{tr}G=\|X\|_F^2/n$ and $X$ is Gaussian. Since $\E[x_i x_i^\top]=I_d$, we also have
\[
  \frac1d\E_G\!\left[\sum_{i=1}^d\lambda_i\right]
  =\frac1d\operatorname{tr}\!\left(\E_G[G]\right)=\frac1d\operatorname{tr}(I_d)=1.
\]

\section{Proofs of the Main Results}\label{app:main-results}\label{app:learnability}

\noindent\begin{minipage}{\linewidth}
  \small
  \captionsetup{hypcap=false}
  \captionof{table}{\textbf{Summary of main theoretical results and key assumptions.}
  The linear regression results use $D=2$ and $T\ge2$. In Theorems~\ref{thm:common-start}--\ref{thm:scales}, both models start from $A_j(0)=a_j^0 I_d+E_j$ with $\alpha_j(0)=0$ in LT-LC. Here $\varepsilon$ measures the size of $(E_0,E_1)$, and the relative learning rate $\kappa>0$ is fixed and sufficiently small.}
  \label{tab:main-results}
  \par
  \newcommand{\proofpage}[1]{\newline{\footnotesize\hyperref[#1]{Proof on p.~\pageref*{#1}}}}
  \centering
  \setlength{\tabcolsep}{5pt}
  \setlength{\doublerulesep}{1.5pt}
  \setlength{\extrarowheight}{1pt}
  \renewcommand{\arraystretch}{1.06}
  \begin{tabular}{>{\raggedright\arraybackslash}m{0.133\textwidth}|
    >{\raggedright\arraybackslash}m{0.195\textwidth}|
    >{\raggedright\arraybackslash}m{\dimexpr0.672\textwidth-6\tabcolsep-2\arrayrulewidth\relax}}
    Results & Setting & Basic Description \\
    \hline\hline
    Theorem~\ref{thm:two-step}\proofpage{app:two-step}
      & Zero estimate and empty caches
      & At equal steps, loop connections can implement optimistic gradient descent or extragradient. A shared positive coefficient induces momentum. \\
    \hline
    Proposition~\ref{prop:equal-descent}\proofpage{app:first-descent}
      & $A_0(0)=A_1(0)=aI_d$
      & At the best common LT step $a$, splitting the steps lowers the loss quadratically. Increasing either $\alpha_j$ lowers it to first order. \\
    \hline
    Proposition~\ref{prop:distinct-descent}\proofpage{app:second-descent}
      & $A_j(0)=a_j^\ast I_d$\newline in either order
      & At the best scalar LT pair $(a_0^\ast,a_1^\ast)$, all gradients vanish. Varying $a_j$ and $\alpha_j$ jointly lowers the loss quadratically. \\
    \hline
    Theorem~\ref{thm:common-start}\proofpage{app:common-start}
      & $a_0^0=a_1^0=u_0\in\R$
      & For a fixed target just below $\mathcal L_{\mathrm{LT}}(a,a)$, LT-LC needs $O(1)$ time and LT needs $\Omega(\log(1/\varepsilon))$ as $\varepsilon\to 0$. At $\varepsilon=0$, only LT-LC reaches the target. \\
    \hline
    Theorem~\ref{thm:general-start}\proofpage{app:general-start}
      & Almost every pair of scalar centres $(a_0^0,a_1^0)$
      & For $\ell=\min_{a_0,a_1}\mathcal L_{\mathrm{LT}}+\eta$ with $\eta\ge0$, LT-LC reaches $\ell$ in $O(1)$ time while LT needs $\Omega(\log(1/(\varepsilon+\eta)))$ as $\varepsilon+\eta\to 0$. At $\varepsilon=0$, the LT-LC loss falls below the scalar LT minimum in finite time. \\
    \hline
    Theorem~\ref{thm:scales}\proofpage{app:scales}
      & Same centres as in Theorems~\ref{thm:common-start} and~\ref{thm:general-start}
      & Both hitting-time comparisons hold for the mixed loss when parameters are shared across bounded positive scales. From almost every scalar start, LT-LC achieves a lower mixed loss than the best shared scalar LT in finite time. \\
    \hline
    Theorem~\ref{thm:state-norms}\proofpage{app:state-bounds}
      & Pre-norm layers, $D,T\ge1$
      & Each earlier update has weight $1+\alpha_j^{(t)}$. Exact replacement bounds the hidden-state RMS independently of the loop count. \\
  \end{tabular}
\end{minipage}\par

\begingroup
\subsubsection*{\normalfont\bfseries Proof Ideas}\label{app:proof-ideas}
\addcontentsline{toc}{subsection}{\protect\numberline{}Proof Ideas}

For Theorem~\ref{thm:two-step}, we combine the two lines of \eqref{eq:lc-coefficients} and match the resulting gradient coefficients to each algorithm. For the training results, substituting the multipliers from Proposition~\ref{prop:scalar-steps} into \eqref{eq:population-spectral} gives
\[
  \mathcal L_{\mathrm{LT}}=\frac1{2d}\E_G\!\left[\sum_{i=1}^d p(\lambda_i)^{2T}\right],\qquad
  \mathcal L_{\mathrm{LT\text{-}LC}}=\frac1{2d}\E_G\!\left[\sum_{i=1}^d r_{\mathrm{LT\text{-}LC},T}(\lambda_i)^2\right].
\]

\begin{itemize}
  \setlength{\itemsep}{2pt}
  \setlength{\parsep}{0pt}
  \item In Proposition~\ref{prop:equal-descent}, we minimise the LT loss along the line $a_0=a_1$. At the optimal common step $a$, splitting the steps to $a\pm\Delta$ changes $p$ by $-\Delta^2\lambda^2$, so the loss decreases to second order. To differentiate the loss with respect to $\alpha_j$, we use \eqref{eq:lc-derivatives} and write $1=(1-a\lambda)+a\lambda$. The optimality condition cancels the first term. The second gives a strictly negative derivative involving the same positive moment $C$ that governs the step split.

  \item For Proposition~\ref{prop:distinct-descent}, we optimise over the two free coefficients of $p$. The moment conditions in \eqref{eq:optimal-quadratic} force $p_\ast$ to change sign twice on the positive axis. The reciprocals of its roots give the optimal LT steps. Both derivatives with respect to the loop connection coefficients now vanish. Setting $(\beta_0,\beta_1)=(v,0)$ gives the multiplier $p(p-v\lambda)^{T-1}$. We choose $p=p_\ast+\frac{T-1}{T}v\lambda$ so that the linear terms cancel in this product, leaving a negative quadratic term in the loss.

  \item In Theorem~\ref{thm:common-start}, LT keeps the two steps equal from a common scalar start and converges to $(a,a)$. For sufficiently small $\kappa>0$, LT-LC follows this trajectory into a neighbourhood of $(a,a,0,0)$ where both derivatives $\partial_{\alpha_j}\mathcal L$ remain negative by Proposition~\ref{prop:equal-descent}. The two coefficients increase together and the loss drops below the best equal-step loss in finite time. This strict crossing persists under small matrix perturbations. LT must leave a fixed neighbourhood of its symmetric trajectory to reach the same target, so Gr\"onwall's bound \eqref{eq:flow-tube} gives the logarithmic delay.

  \item In Theorem~\ref{thm:general-start}, we ask how training exploits the negative curvature in Proposition~\ref{prop:distinct-descent} when the gradient at the LT optimum vanishes. We minimise the quadratic form in \eqref{eq:joint-variation} over step perturbations to identify the unstable direction in the loop connection coefficients. We then integrate $-\nabla_{\boldsymbol\alpha}\mathcal L$ along the LT trajectory and project the result onto this direction. The derivative of this projection along the flow is a nonzero polynomial. Outside its zero set, the implicit function theorem confines the zeros of the projection to curves. Thus almost every start produces a nonzero component in the unstable direction. On the slower time scale of the coefficients, this component grows and drives the loss below the scalar LT minimum. For LT, exponential bounds on the loss gap and \eqref{eq:flow-tube} give the lower bound in \eqref{eq:general-hitting}.

  \item For Theorem~\ref{thm:scales}, we condition on the prompt scale $c$. This replaces $\lambda$ by $c^2\lambda$, and the normalisation in \eqref{eq:normalized-loss} weights each conditional loss by $c^2/\E_\nu[c^2]$. This weighted average preserves strict positivity and has finite moments through order $4T$. The mixture also preserves the orthogonal symmetry used in Proposition~\ref{prop:scalar-invariance}. The proofs of Theorems~\ref{thm:common-start} and~\ref{thm:general-start} therefore apply to a single set of parameters shared across scales.

  \item For Theorem~\ref{thm:state-norms}, pre-normalisation bounds each residual update. We pair each update with its weighted copy in the next loop. At coefficient $-1$ these pairs cancel, leaving one update per layer from the last loop.
\end{itemize}
\endgroup

\subsection{Algorithms implemented by LT-LC}\label{app:two-step}

\begin{proof}[Proof of Theorem~\ref{thm:two-step}]
We first allow arbitrary $A_0,A_1$. Starting from $\widetilde w_0=0$, layer $0$ produces $\widetilde w_1=A_0z$. By \eqref{eq:lt}, steps $k-1$ and $k+1$ use the same layer. Combining the two lines of \eqref{eq:lc-coefficients} with \eqref{eq:block} gives
\[
  \widetilde w_{k+1}
  =\widetilde w_k+\delta_k(\widetilde w_k)+\alpha_{k-1}\delta_{k-1}(\widetilde w_{k-1})
  =\widetilde w_k-A_kg_k-\alpha_{k-1}A_{k-1}g_{k-1}.
\]
This proves the recurrence when $A_0=A_1=aI_d$. The output is $w_2^{(T-1)}=\widetilde w_{2T-1}-A_1g_{2T-1}$ because no loop connection follows the final layer.

\textit{Momentum.} Substituting $g_{k-1}=g_k-G(\widetilde w_k-\widetilde w_{k-1})$ into the matrix recurrence gives
\[
  \widetilde w_{k+1}=\widetilde w_k-(A_k+\alpha_{k-1}A_{k-1})g_k
       +\alpha_{k-1}A_{k-1}G(\widetilde w_k-\widetilde w_{k-1}).
\]
For $A_0=A_1=aI_d$ and $\alpha_0=\alpha_1=\alpha$, the step matrix is $a(1+\alpha)I_d$ and the momentum matrix is $a\alpha G$. Projecting onto any eigenvector of $G$ with eigenvalue $\lambda$ yields the heavy-ball recurrence \citep{polyak1964some} with momentum $a\alpha\lambda$.

\textit{Gradient descent and two-step methods.} For $\alpha_0=\alpha_1=0$, the increment is $-ag_k$. Setting both coefficients to $-1/3$ or $-1/2$ gives, respectively,
\[
 -a(g_k-\tfrac13g_{k-1})=-\tfrac{2a}{3}(\tfrac32g_k-\tfrac12g_{k-1}),\qquad
 -a(g_k-\tfrac12g_{k-1})=-\tfrac a2(2g_k-g_{k-1}).
\]
The first is the two-step Adams--Bashforth update for gradient flow on $R_{X,y}$ \citep{driscoll2017fundamentals}. The second is the optimistic gradient update \citep{mokhtari2020unified}. Both use the initial pair $(0,az)$ supplied by LT-LC.

\textit{Extragradient.} Set $(\alpha_0,\alpha_1)=(-1,0)$ and follow the input to layer $0$ from loop $t$ to loop $t+1$, where $0\le t<T-1$. Starting at $\widetilde w_0^{(t)}=\widetilde w_{2t}$, layer $0$ takes a trial step and stores the increment $\delta_0(\widetilde w_{2t})=-ag_{2t}$. Since $\alpha_1=0$, layer $1$ receives the trial point unchanged. The first line of \eqref{eq:lc-coefficients} gives
\[
  \widetilde w_{2t+1}=\widetilde w_1^{(t)}=w_1^{(t)}
  =\widetilde w_{2t}+\delta_0(\widetilde w_{2t})
  =\widetilde w_{2t}-ag_{2t}.
\]
Layer $1$ evaluates $g_{2t+1}=\nabla R_{X,y}(\widetilde w_{2t+1})$ at this trial point. Its residual connection produces the output of loop $t$,
\[
  w_2^{(t)}=\widetilde w_{2t+1}-ag_{2t+1}
  =\widetilde w_{2t}-ag_{2t}-ag_{2t+1}.
\]
The next loop starts at $w_0^{(t+1)}=w_2^{(t)}$. Before layer $0$ evaluates another gradient, the second line of \eqref{eq:lc-coefficients} applies $\alpha_0=-1$ to its stored increment,
\[
  \begin{aligned}
    \widetilde w_{2t+2}=\widetilde w_0^{(t+1)}
    &=w_0^{(t+1)}+\alpha_0\delta_0(\widetilde w_{2t})\\
    &=(\widetilde w_{2t}-ag_{2t}-ag_{2t+1})+(-1)(-ag_{2t})\\
    &=\widetilde w_{2t}-ag_{2t+1}.
  \end{aligned}
\]
The loop connection cancels the trial step. The update therefore starts at $\widetilde w_{2t}$ and uses the gradient evaluated at $\widetilde w_{2t+1}$. Substituting the trial point into $g_{2t+1}$ gives the extragradient update \citep{mokhtari2020unified},
\[
  \widetilde w_{2t+2}
  =\widetilde w_{2t}-a\nabla R_{X,y}\!\left(\widetilde w_{2t}-a\nabla R_{X,y}(\widetilde w_{2t})\right).
\]
There are $T-1$ such transitions between visits to layer $0$. The final loop ends at $w_2^{(T-1)}$ with no further visit to layer $0$, so the final trial step remains in the estimate used for prediction.

\textit{Block Gauss--Seidel.} Let $v_0,v_1$ be the stored increments, initially zero. With $\alpha_0=\alpha_1=-1$, the estimate remains $v_0+v_1$ because each layer subtracts its old increment before adding its replacement. Thus \eqref{eq:lc-coefficients} gives $v_0\leftarrow\delta_0(v_1)$ followed by $v_1\leftarrow\delta_1(v_0)$. Layer $1$ uses the new $v_0$, so each loop is one block Gauss--Seidel sweep.
\end{proof}

\paragraph{Loop outputs in Figure~\ref{fig:residual-comparison}.}
Panel (c) uses $\omega$ for $w$. Each segment joins consecutive loop outputs of the same model.
We use noiseless labels, $w^\ast=(3,1)^\top$, $G=\operatorname{diag}(0.2,1.95)$, $a=1$ and $(\alpha_0,\alpha_1)=(0,0)$ for LT or $(0.15,0.05)$ for LT-LC.
Starting with $g_j^{(-1)}=0$, each model applies \eqref{eq:lc-coefficients} to its own estimate for $j=0$ then $j=1$,
\[
  \widetilde w_j^{(t)}=w_j^{(t)}-a\alpha_j g_j^{(t-1)},\qquad
  g_j^{(t)}=\nabla R_{X,y}(\widetilde w_j^{(t)}),\qquad
  w_{j+1}^{(t)}-w_j^{(t)}=-ag_j^{(t)}-a\alpha_j g_j^{(t-1)} .
\]

\paragraph{Alternating step sizes.}
Let $A_j=a_jI_d$ with $a_0\ne a_1$ and recall $\beta_j=a_j\alpha_j$ from Proposition~\ref{prop:scalar-steps}. Each layer scales the current gradient by its own step size. The stored update retains the step size of the layer that computed it. Thus, for $1\le k\le 2T-2$,
\[
  \widetilde w_{k+1}-\widetilde w_k
  =\begin{cases}
    -a_0g_k-\beta_1g_{k-1}, & k\ \text{even},\\
    -a_1g_k-\beta_0g_{k-1}, & k\ \text{odd}.
  \end{cases}
\]
Setting $\alpha_0=\alpha_1=0$ recovers gradient descent with alternating step sizes. For arbitrary $\alpha_0,\alpha_1$, projecting the momentum identity above onto a $\lambda$-eigenvector of $G$ gives
\[
  (\text{effective step size},\,\text{momentum coefficient})
  =\begin{cases}
     (a_0+\beta_1,\,\beta_1\lambda), & k\ \text{even},\\
     (a_1+\beta_0,\,\beta_0\lambda), & k\ \text{odd}.
   \end{cases}
\]
For $a_0,a_1>0$, setting $\beta_1=-a_0/2$ and $\beta_0=-a_1/2$ gives the optimistic gradient update $-(a_j/2)(2g_k-g_{k-1})$ at layer $j$. The shared values $\alpha=-1/2$ and $\alpha=-1/3$ in Theorem~\ref{thm:two-step} yield the stated optimistic gradient and Adams--Bashforth coefficients only when the two step sizes coincide.

With $(\alpha_0,\alpha_1)=(-1,0)$, layer $0$ stores $-a_0g_{2t}$, so the loop connection adds back $a_0g_{2t}$ regardless of $a_1$. For $0\le t<T-1$,
\[
  \begin{aligned}
    \widetilde w_{2t+1}&=\widetilde w_{2t}-a_0g_{2t},\\
    \widetilde w_{2t+2}&=\widetilde w_{2t+1}-a_1g_{2t+1}+a_0g_{2t}
    =\widetilde w_{2t}-a_1g_{2t+1}.
  \end{aligned}
\]
Thus $a_0$ determines the trial point and $a_1$ scales the correction. With $(-1,-1)$, the block Gauss--Seidel interpretation holds for any step sizes.

\subsection{Descent at equal steps}\label{app:first-descent}

\begin{proof}[Proof of Proposition~\ref{prop:equal-descent}]
We first minimise the LT loss along $a_0=a_1=u$. At this optimum we show that increasing a loop connection coefficient lowers the loss to first order, while splitting the steps lowers it to second order.

\noindent\textit{Existence and uniqueness of the best common step.}
Expanding \eqref{eq:common-loss} in powers of $u$ gives
\[
  \mathcal L_{\mathrm{LT}}(u,u)
  =\left(\frac{1}{2d}\E_G\!\left[\sum_{i=1}^d\lambda_i^{4T}\right]\right)u^{4T}
    +O(|u|^{4T-1}) \qquad (|u|\to\infty).
\]
All coefficients are finite by Appendix~\ref{app:spectral-representation}. Taking $q(\lambda)=\lambda^{4T}$ there shows that the leading coefficient is strictly positive. Since $4T$ is even, the loss tends to $+\infty$ in both directions. We can thus choose $M>0$ such that the loss exceeds $\mathcal L_{\mathrm{LT}}(0,0)=1/2$ whenever $|u|>M$. By continuity the loss attains a minimum on $[-M,M]$, which is also a minimum over all $u\in\R$.

Differentiating the polynomial in \eqref{eq:common-loss} term by term gives
\[
  \begin{aligned}
    \frac{d}{du}\mathcal L_{\mathrm{LT}}(u,u)
    &=-\frac{2T}{d}\E_G\!\left[\sum_{i=1}^d\lambda_i(1-u\lambda_i)^{4T-1}\right],\\
    \frac{d^2}{du^2}\mathcal L_{\mathrm{LT}}(u,u)
    &=\frac{2T(4T-1)}d\E_G\!\left[\sum_{i=1}^d\lambda_i^2(1-u\lambda_i)^{4T-2}\right]>0.
  \end{aligned}
\]
For every $u$, the polynomial $\lambda^2(1-u\lambda)^{4T-2}$ is nonnegative and not identically zero, so Appendix~\ref{app:spectral-representation} gives the strict inequality. Hence the loss is strictly convex and its minimiser $a$ is unique. The first derivative at zero is $-(2T/d)\E_G[\sum_i\lambda_i]=-2T$ by the first moment in Appendix~\ref{app:spectral-representation}. This derivative increases strictly and vanishes at $a$, so $a>0$. Evaluating the two derivatives at $a$ gives
\[
  \frac1d\E_G\!\left[\sum_{i=1}^d\lambda_i(1-a\lambda_i)^{4T-1}\right]=0,
  \qquad
  \left.\frac{d^2}{du^2}\mathcal L_{\mathrm{LT}}(u,u)\right|_{u=a}=2T(4T-1)C>0.
\]

\noindent\textit{Why both matrix gradients vanish.}
The factor $p(\lambda)=(1-a_0\lambda)(1-a_1\lambda)$ in \eqref{eq:lt-polynomial} is unchanged when we exchange the steps. Thus the two partial derivatives of the LT loss agree at $(a,a)$. Varying $u$ changes both steps at unit rate, so the chain rule gives
\[
  0=\left.\frac{d}{du}\mathcal L_{\mathrm{LT}}(u,u)\right|_{u=a}
   =\partial_{a_0}\mathcal L_{\mathrm{LT}}(a,a)+\partial_{a_1}\mathcal L_{\mathrm{LT}}(a,a)
   =2\partial_{a_j}\mathcal L_{\mathrm{LT}}(a,a),\qquad j=0,1.
\]
At scalar matrices, the proof of Proposition~\ref{prop:scalar-invariance} gives
$\nabla_{A_j}\mathcal L_{\mathrm{LT}}=(\partial_{a_j}\mathcal L_{\mathrm{LT}}/d)I_d=0$.
When $\alpha_0=\alpha_1=0$, \eqref{eq:lc-coefficients} recovers LT for every matrix pair. Differentiating this identity in $A_j$ shows that both LT-LC matrix gradients also vanish at $A_0=A_1=aI_d$.

\noindent\textit{Varying a loop connection coefficient.}
Keep $a_0=a_1=a$ and evaluate all derivatives at $\alpha_0=\alpha_1=0$. Since $p(\lambda_i)=(1-a\lambda_i)^2$, \eqref{eq:lt-polynomial} and \eqref{eq:lc-derivatives} give
\[
  r_T(\lambda_i)=(1-a\lambda_i)^{2T},\qquad
  \partial_{\alpha_j}r_T(\lambda_i)=-(T-1)a\lambda_i(1-a\lambda_i)^{2T-2}.
\]
Differentiating the square in \eqref{eq:population-spectral} and multiplying these two factors yields
\[
  \begin{aligned}
    \partial_{\alpha_j}\mathcal L_{\mathrm{LT\text{-}LC}}
    &=\frac1d\E_G\!\left[\sum_{i=1}^d r_T(\lambda_i)\,\partial_{\alpha_j}r_T(\lambda_i)\right]\\
    &=-\frac{(T-1)a}{d}\E_G\!\left[\sum_{i=1}^d\lambda_i(1-a\lambda_i)^{4T-2}\right].
  \end{aligned}
\]
The stationarity condition for $a$ contains one more factor of $1-a\lambda_i$. We recover it by writing $1=(1-a\lambda_i)+a\lambda_i$ in each summand,
\[
  \lambda_i(1-a\lambda_i)^{4T-2}
  =\lambda_i(1-a\lambda_i)^{4T-1}+a\lambda_i^2(1-a\lambda_i)^{4T-2}.
\]
After summing over $i$, taking the expectation and dividing by $d$, the first term vanishes by stationarity and the second equals $aC$ by the definition of $C$ in Proposition~\ref{prop:equal-descent}. This gives
\[
  \partial_{\alpha_j}\mathcal L_{\mathrm{LT\text{-}LC}}
  =-(T-1)a(0+aC)=-(T-1)a^2C<0,
\]
which proves \eqref{eq:equal-alpha-gradient} since $T\ge2$, $a>0$ and $C>0$.

\noindent\textit{Splitting the LT steps.}
For $(a_0,a_1)=(a-\Delta,a+\Delta)$, the terms linear in $\Delta$ cancel within each loop,
\[
  p(\lambda_i)=(1-a\lambda_i+\Delta\lambda_i)(1-a\lambda_i-\Delta\lambda_i)
  =(1-a\lambda_i)^2-\Delta^2\lambda_i^2.
\]
Expanding $p(\lambda_i)^{2T}$ by the binomial theorem gives
\[
  p(\lambda_i)^{2T}
  =(1-a\lambda_i)^{4T}
   -2T\Delta^2\lambda_i^2(1-a\lambda_i)^{4T-2}+O(\Delta^4).
\]
All coefficients have finite expectations by Appendix~\ref{app:spectral-representation}, so averaging the expansion gives
\[
  \begin{aligned}
    \mathcal L_{\mathrm{LT}}(a-\Delta,a+\Delta)
    &=\mathcal L_{\mathrm{LT}}(a,a)
      -\frac{T\Delta^2}{d}\E_G\!\left[\sum_{i=1}^d\lambda_i^2(1-a\lambda_i)^{4T-2}\right]+O(\Delta^4)\\
    &=\mathcal L_{\mathrm{LT}}(a,a)-TC\Delta^2+O(\Delta^4).
  \end{aligned}
\]
This proves \eqref{eq:equal-split}. Since $C>0$, the loss decreases for all sufficiently small $\Delta\ne0$.
\end{proof}

\Needspace{9\baselineskip}
\subsection{Descent at distinct steps}\label{app:second-descent}

\begin{proof}[Proof of Proposition~\ref{prop:distinct-descent}]
We first find the best pair of scalar LT steps. We then show why the LT-LC gradient vanishes at this pair when both loop connection coefficients are zero. To exhibit a decrease in the loss, we vary the two steps together with just one coefficient.

\noindent\textit{Optimising the coefficients of the LT polynomial.}
By \eqref{eq:lt-polynomial} and \eqref{eq:population-spectral}, the LT loss depends on the steps only through their sum and product,
\[
  \begin{aligned}
    p(\lambda)&=(1-a_0\lambda)(1-a_1\lambda)
      =1-c_1\lambda+c_2\lambda^2,\qquad c_1=a_0+a_1,\quad c_2=a_0a_1,\\
    \mathcal L_{\mathrm{LT}}(a_0,a_1)
      &=\frac1{2d}\E_G\!\left[\sum_{i=1}^d p(\lambda_i)^{2T}\right].
  \end{aligned}
\]
For each fixed $\lambda$, $p(\lambda)$ is affine in $(c_1,c_2)$. The steps $a_0,a_1$ are the roots of $x^2-c_1x+c_2=0$, so real steps exist exactly when $c_1^2-4c_2\ge0$. We first minimise over all $(c_1,c_2)\in\R^2$ and then show that the minimiser satisfies this constraint.

\noindent\textit{Why a minimum exists.}
We show that the loss tends to infinity as $\|(c_1,c_2)\|_2\to\infty$, even if the direction of the coefficient vector changes. To separate its length from its direction, divide the coefficient vector $(1,-c_1,c_2)$ of $p$ by its Euclidean norm. The resulting polynomial is
\[
  q(\lambda)=\frac{p(\lambda)}{\sqrt{1+c_1^2+c_2^2}}
    =q_0+q_1\lambda+q_2\lambda^2,\qquad
  (q_0,q_1,q_2)=\frac{(1,-c_1,c_2)}{\sqrt{1+c_1^2+c_2^2}}.
\]
Since $q_0^2+q_1^2+q_2^2=1$, a lower bound on the unit sphere applies to every choice of $c_1,c_2$. At every point on the sphere, $q^{2T}$ is nonnegative and not identically zero. Its spectral average is strictly positive by Appendix~\ref{app:spectral-representation}. Expanding $q^{2T}$ shows that the average is a polynomial in the coefficients involving only finite spectral moments through order $4T$. It is therefore continuous and attains its minimum on the compact sphere. Positivity at the minimising point gives
\[
  \delta_{n,d,T}:=\min_{q_0^2+q_1^2+q_2^2=1}
    \frac1d\E_G\!\left[\sum_{i=1}^d(q_0+q_1\lambda_i+q_2\lambda_i^2)^{2T}\right]>0.
\]
This bound is independent of $c_1,c_2$. Substituting $p(\lambda)=\sqrt{1+c_1^2+c_2^2}\,q(\lambda)$ into the loss gives
\[
  \frac1{2d}\E_G\!\left[\sum_i p(\lambda_i)^{2T}\right]
  =\frac{(1+c_1^2+c_2^2)^T}{2d}\E_G\!\left[\sum_i q(\lambda_i)^{2T}\right]
  \ge\frac{\delta_{n,d,T}}2(1+c_1^2+c_2^2)^T.
\]
The lower bound tends to infinity. At $(c_1,c_2)=(0,0)$, $p\equiv1$ and the loss is $1/2$. We can therefore choose a closed ball centred at the origin outside which the loss exceeds $1/2$. The continuous loss attains a minimum on this compact ball, and no point outside it can improve on that minimum.

\noindent\textit{Why the minimiser is unique.}
Fix any $(c_1,c_2)$ and any nonzero direction $(\Delta c_1,\Delta c_2)$. Vary the coefficients along the line $(c_1+t\Delta c_1,c_2+t\Delta c_2)$, where $t=0$ gives the original pair. Substituting into $p$ gives
\[
  \begin{aligned}
    1-(c_1+t\Delta c_1)\lambda+(c_2+t\Delta c_2)\lambda^2
      &=p(\lambda)+t\big(-\Delta c_1\lambda+\Delta c_2\lambda^2\big)\\
      &=p(\lambda)+t h(\lambda),\qquad
        h(\lambda):=-\Delta c_1\lambda+\Delta c_2\lambda^2.
  \end{aligned}
\]
At least one of $\Delta c_1,\Delta c_2$ is nonzero, so $h$ is a nonzero polynomial of degree at most two. The constant term of $p$ stays fixed at $1$, hence $h(0)=0$. Differentiating the loss twice along this line gives
\[
  \left.\frac{d^2}{dt^2}\frac1{2d}\E_G\!\left[\sum_{i=1}^d(p(\lambda_i)+t h(\lambda_i))^{2T}\right]\right|_{t=0}
  =\frac{T(2T-1)}d\E_G\!\left[\sum_{i=1}^d p(\lambda_i)^{2T-2}h(\lambda_i)^2\right]>0.
\]
Indeed, $p(0)=1$, so $p^{2T-2}h^2$ is a nonzero nonnegative polynomial. Appendix~\ref{app:spectral-representation} gives strict positivity even when some eigenvalues vanish. The loss is thus strictly convex in $(c_1,c_2)$ and has a unique minimising polynomial $p_\ast$.

\noindent\textit{Why the two optimal steps are positive and distinct.}
Since $\partial_{c_1}p=-\lambda$ and $\partial_{c_2}p=\lambda^2$, the two loss derivatives at $p_\ast$ are
\[
  -\frac{T}{d}\E_G\!\left[\sum_i\lambda_i p_\ast(\lambda_i)^{2T-1}\right]
  \quad\text{and}\quad
   \frac{T}{d}\E_G\!\left[\sum_i\lambda_i^2 p_\ast(\lambda_i)^{2T-1}\right].
\]
Both vanish at the minimum, giving
\begin{equation}\label{eq:optimal-quadratic}
  \E_G\!\left[\sum_{i=1}^d\lambda_i p_\ast(\lambda_i)^{2T-1}\right]
  =\E_G\!\left[\sum_{i=1}^d\lambda_i^2p_\ast(\lambda_i)^{2T-1}\right]=0.
\end{equation}
The odd power $2T-1$ preserves the sign of $p_\ast$. If $p_\ast$ never changed sign on $(0,\infty)$, then $p_\ast(0)=1$ would imply $p_\ast(\lambda)\ge0$ there. The first average in \eqref{eq:optimal-quadratic} would be strictly positive by Appendix~\ref{app:spectral-representation}.

Now suppose $p_\ast$ changes sign only once, at $s>0$. Since $p_\ast(0)=1$, both $s-\lambda$ and $p_\ast(\lambda)$ are positive for $0<\lambda<s$ and negative for $\lambda>s$. Thus $\lambda(s-\lambda)p_\ast(\lambda)^{2T-1}$ is nonnegative on $[0,\infty)$ and strictly positive on $(0,s)$. By Appendix~\ref{app:spectral-representation}, its spectral average is strictly positive.

The identity $\lambda(s-\lambda)=s\lambda-\lambda^2$ lets us compute this same average from the two vanishing expectations in \eqref{eq:optimal-quadratic}. Multiplying the first by $s$ and subtracting the second gives
\[
  \begin{aligned}
    0
    &=s\,\E_G\!\left[\sum_i\lambda_i p_\ast(\lambda_i)^{2T-1}\right]
      -\E_G\!\left[\sum_i\lambda_i^2 p_\ast(\lambda_i)^{2T-1}\right]\\
    &=\E_G\!\left[\sum_i(s\lambda_i-\lambda_i^2)p_\ast(\lambda_i)^{2T-1}\right]\\
    &=\E_G\!\left[\sum_i\lambda_i(s-\lambda_i)p_\ast(\lambda_i)^{2T-1}\right].
  \end{aligned}
\]
The second line uses linearity of expectation since $s$ is fixed, and the last line factors out $\lambda_i$. The resulting zero average contradicts strict positivity. Thus $p_\ast$ must change sign at least twice on $(0,\infty)$. Since its degree is at most two, it has exactly two distinct positive roots $s_0,s_1$. Its constant term fixes the factorisation
\[
  p_\ast(\lambda)=\left(1-\frac{\lambda}{s_0}\right)\left(1-\frac{\lambda}{s_1}\right),
  \qquad a_0^\ast=\frac1{s_0},\quad a_1^\ast=\frac1{s_1}.
\]
These steps attain the minimum over all coefficient pairs. Uniqueness of $p_\ast$ leaves only the choice of their order. The best common step has strictly higher loss, as also follows by splitting the steps in \eqref{eq:equal-split}.

\noindent\textit{Why all LT-LC gradients vanish.}
At $\alpha_0=\alpha_1=0$, LT-LC agrees with LT for every pair of steps. Thus both step derivatives vanish at $(a_0^\ast,a_1^\ast)$. By Proposition~\ref{prop:scalar-invariance}, at scalar matrices each matrix gradient satisfies
\[
  \nabla_{A_j}\mathcal L_{\mathrm{LT\text{-}LC}}
  =\frac1d\big(\partial_{a_j}\mathcal L_{\mathrm{LT\text{-}LC}}\big)I_d=0.
\]
For the loop connection coefficients, substitute $r_T=p_\ast^T$ and the second line of \eqref{eq:lc-derivatives} into the derivative of \eqref{eq:population-spectral}. For $j=0,1$ this gives
\[
  \begin{aligned}
    \partial_{\alpha_j}\mathcal L_{\mathrm{LT\text{-}LC}}
       &=\frac1d\E_G\!\left[\sum_i r_T(\lambda_i)\,\partial_{\alpha_j}r_T(\lambda_i)\right]\\
       &=-\frac{(T-1)a_j^\ast}{d}\E_G\!\left[\sum_i\lambda_i\,p_\ast(\lambda_i)^T p_\ast(\lambda_i)^{T-1}\right]
       =0,
  \end{aligned}
\]
where the last equality follows from the first condition in \eqref{eq:optimal-quadratic} since $T+(T-1)=2T-1$.

\noindent\textit{A joint perturbation that lowers the loss.}
Set $(\beta_0,\beta_1)=(v,0)$, where $\beta_j=a_j\alpha_j$. Since $\beta_0\beta_1=0$, \eqref{eq:two-block-polynomial} gives $r_T=p(p-v\lambda)^{T-1}$. At the LT optimum all $T$ factors equal $p_\ast$. By the product rule, the first-order change in $r_T$ is $p_\ast^{T-1}$ times the sum of the changes in the factors. To cancel it, we keep their mean equal to $p_\ast$,
\[
  \frac{p+(T-1)(p-v\lambda)}{T}=p_\ast
  \quad\Longrightarrow\quad
  p=p_\ast+\frac{T-1}{T}v\lambda.
\]
Matching the coefficients of $\lambda$ and $\lambda^2$ gives the required steps,
\[
  a_0(v)+a_1(v)=a_0^\ast+a_1^\ast-\frac{T-1}{T}v,\qquad
  a_0(v)a_1(v)=a_0^\ast a_1^\ast.
\]
The quadratic with this sum and product has discriminant $(a_0^\ast-a_1^\ast)^2>0$ at $v=0$. Thus for small $|v|$ its two roots remain real, distinct and positive. Choose their order so that $a_j(0)=a_j^\ast$, then set $\alpha_0=v/a_0(v)$ and $\alpha_1=0$.

The first factor shifts by $(T-1)v\lambda/T$ and each of the other $T-1$ factors shifts by $-v\lambda/T$. By the binomial theorem,
\[
  \begin{aligned}
    r_T(\lambda)
      &=\left(p_\ast+\frac{T-1}{T}v\lambda\right)
        \left(p_\ast-\frac{v\lambda}{T}\right)^{T-1}\\
      &=p_\ast^T+\frac{\binom{T-1}{2}-(T-1)^2}{T^2}\,v^2\lambda^2p_\ast^{T-2}+O(v^3)\\
      &=p_\ast^T-\frac{T-1}{2T}v^2\lambda^2p_\ast^{T-2}+O(v^3).
  \end{aligned}
\]
Squaring and subtracting the squared LT multiplier gives
\[
  r_T(\lambda)^2-p_\ast(\lambda)^{2T}
  =-\frac{T-1}{T}v^2\lambda^2p_\ast(\lambda)^{2T-2}+O(v^3).
\]
Since $2T-2$ is even, $\lambda^2p_\ast(\lambda)^{2T-2}$ is a nonzero nonnegative polynomial. Appendix~\ref{app:spectral-representation} gives
\[
  K=\frac1d\E_G\!\left[\sum_{i=1}^d\lambda_i^2p_\ast(\lambda_i)^{2T-2}\right]>0.
\]
All spectral moments are finite, so averaging term by term in \eqref{eq:population-spectral} yields
\[
  \mathcal L_{\mathrm{LT\text{-}LC}}-\min_{a_0,a_1}\mathcal L_{\mathrm{LT}}
  =-\frac{T-1}{2T}Kv^2+O(v^3).
\]
This proves \eqref{eq:distinct-descent}. The negative quadratic term gives a strict decrease for all sufficiently small nonzero $v$ of either sign.
\end{proof}

\Needspace{9\baselineskip}
\subsection{Near-symmetric initialisation}\label{app:common-start}

\begin{proof}[Proof of Theorem~\ref{thm:common-start}]
First set $E_0=E_1=0$. Proposition~\ref{prop:scalar-invariance} keeps both matrices scalar, and \eqref{eq:two-block-polynomial} is invariant under exchanging $(a_0,\alpha_0)$ and $(a_1,\alpha_1)$. Uniqueness of the flow thus preserves $a_0=a_1=u$ and $\alpha_0=\alpha_1=v$ from the initial values $(u_0,0)$. Write $\partial_u\mathcal L$ and $\partial_v\mathcal L$ for the derivatives of $\mathcal L_{\mathrm{LT\text{-}LC}}(u,u,v,v)$ along these common coordinates. Each derivative sums two equal partial derivatives. Applying Proposition~\ref{prop:scalar-invariance} to either layer gives
\[
  \frac{du}{d\tau}=-\frac{1}{2d}\partial_u\mathcal L,\qquad
  \frac{dv}{d\tau}=-\frac{\kappa}{2}\partial_v\mathcal L,\qquad
  \frac{d\mathcal L}{d\tau}
    =-\frac{1}{2d}(\partial_u\mathcal L)^2-\frac{\kappa}{2}(\partial_v\mathcal L)^2.
\]
At $\kappa=0$ the common coefficient $v$ stays at zero and the steps follow the LT trajectory. By strict convexity of $u\mapsto\mathcal L_{\mathrm{LT}}(u,u)$ (Appendix~\ref{app:first-descent}), $u$ converges monotonically to $a$ from any $u_0$. The LT loss remains at least $\mathcal L_{\mathrm{LT}}(a,a)$.

\noindent\textit{A neighbourhood of the best common step.}
At $(u,v)=(a,0)$, \eqref{eq:equal-alpha-gradient} gives $\partial_v\mathcal L=-2(T-1)a^2C<0$. By continuity there exist $b,w,h,\delta>0$ such that
\[
  -\partial_v\mathcal L\ge b
    \quad (|u-a|\le w,\ |v|\le h),\qquad
  \mathcal L_{\mathrm{LT\text{-}LC}}(u,u,v,v)>\mathcal L_{\mathrm{LT}}(a,a)+\delta
    \quad (|u-a|=w,\ |v|\le h).
\]
Indeed, first choose $w$ small enough for the derivative bound at $v=0$. Both endpoints have strictly higher LT loss than $a$, so reducing $h$ preserves a positive margin there. By Proposition~\ref{prop:distinct-descent}, we can choose
\[
  0<\gamma<\min\left\{\delta,\frac{bh}{4},
     \mathcal L_{\mathrm{LT}}(a,a)-\min_{a_0,a_1}\mathcal L_{\mathrm{LT}}\right\}.
\]
Every target in the theorem is thus feasible for LT and, by setting $\alpha_0=\alpha_1=0$, for LT-LC.

\noindent\textit{LT-LC crosses the target.}
At some finite time $\tau_1$ the LT trajectory satisfies $|u-a|<w$ and has loss below $\mathcal L_{\mathrm{LT}}(a,a)+\gamma$. By continuous dependence on $\kappa$ over $[0,\tau_1]$, the LT-LC trajectory satisfies
\[
  |u(\tau_1)-a|<w,\qquad |v(\tau_1)|<h/2,\qquad
  \mathcal L(\tau_1)<\mathcal L_{\mathrm{LT}}(a,a)+\gamma
\]
for every sufficiently small $\kappa>0$. Since the loss is nonincreasing and $\gamma<\delta$, the trajectory cannot leave through either side $|u-a|=w$. Inside the rectangle, $dv/d\tau\ge\kappa b/2>0$, so $v$ reaches $h$ at a finite time $\tau_2>\tau_1$. Throughout $[\tau_1,\tau_2]$,
\[
  -\frac{d\mathcal L}{d\tau}
    =\frac{1}{2d}(\partial_u\mathcal L)^2-\partial_v\mathcal L\,\frac{dv}{d\tau}
    \ge b\,\frac{dv}{d\tau}.
\]
Integrating and using $v(\tau_2)=h$ and $v(\tau_1)<h/2$ gives
\[
  \begin{aligned}
    \mathcal L(\tau_1)-\mathcal L(\tau_2)
      &\ge b\int_{\tau_1}^{\tau_2}\frac{dv}{d\tau}\,d\tau
       =b\bigl(v(\tau_2)-v(\tau_1)\bigr)\\
      &\ge b(h-h/2)=\frac{bh}{2}.
  \end{aligned}
\]
We chose $\gamma<bh/4$, so this drop exceeds $2\gamma$. Combining the loss bound at $\tau_1$ with the target condition $0<\mathcal L_{\mathrm{LT}}(a,a)-\ell<\gamma$ yields
\[
  \begin{aligned}
    \mathcal L(\tau_2)
      &<\mathcal L(\tau_1)-2\gamma\\
      &<\mathcal L_{\mathrm{LT}}(a,a)+\gamma-2\gamma\\
      &=\mathcal L_{\mathrm{LT}}(a,a)-\gamma<\ell.
  \end{aligned}
\]
Thus $\mathcal T_{\mathrm{LT\text{-}LC}}(\ell)\le\tau_2<\infty$ by Definition~\ref{def:hitting-time}.
For each fixed such $\kappa$, continuous dependence of the full matrix flow on its initialisation preserves $\mathcal L(\tau_2)<\ell$ for all sufficiently small $\varepsilon$, uniformly over perturbation directions. The same $\tau_2$ therefore bounds the hitting time independently of $\varepsilon$, giving $\mathcal T_{\mathrm{LT\text{-}LC}}(\ell)=O(1)$.

\noindent\textit{LT must leave a neighbourhood of the common trajectory.}
Compare two solutions of the LT flow \eqref{eq:training-flow}. The symmetric solution is $\bar\theta(\tau)=(u(\tau)I_d,u(\tau)I_d)$ with $u(0)=u_0$. The perturbed solution $\theta(\tau)=(A_0(\tau),A_1(\tau))$ starts at $A_j(0)=u_0I_d+E_j$. In the product Frobenius norm, their distance at the same training time is
\[
  \mathcal D(\tau)=\|\theta(\tau)-\bar\theta(\tau)\|
    =\left(\sum_{j=0}^1\|A_j(\tau)-u(\tau)I_d\|_F^2\right)^{1/2},
  \qquad
  \mathcal D(0)=\left(\|E_0\|_F^2+\|E_1\|_F^2\right)^{1/2}=\varepsilon.
\]
Along the symmetric trajectory,
\[
  \mathcal L_{\mathrm{LT}}(\bar\theta(\tau))
    =\mathcal L_{\mathrm{LT}}(u(\tau),u(\tau))
    \ge \mathcal L_{\mathrm{LT}}(a,a)>\ell.
\]
Since $u(\tau)\to a$, this trajectory together with its limit $(aI_d,aI_d)$ forms a compact set. By uniform continuity of the loss on a closed bounded neighbourhood of this set, we can choose $r>0$ so that moving at most $r$ from any point on the trajectory changes the loss by at most half the gap $\mathcal L_{\mathrm{LT}}(a,a)-\ell$. Thus, for every $\tau\ge0$,
\[
  \mathcal D(\tau)\le r \quad\Longrightarrow\quad
  \mathcal L_{\mathrm{LT}}(\theta(\tau))
    \ge \mathcal L_{\mathrm{LT}}(a,a)-\frac{\mathcal L_{\mathrm{LT}}(a,a)-\ell}{2}
    >\ell.
\]
For $0<\varepsilon<r$, continuity of $\mathcal D$ implies that the perturbed trajectory must reach distance $r$ before it can attain the target. Let $\tau_r$ be the first time $\mathcal D(\tau)=r$. If this never occurs, the hitting time is infinite.

To bound $\tau_r$ from below, let $B>0$ be a Lipschitz constant for $\nabla\mathcal L_{\mathrm{LT}}$ on the closed $r$-neighbourhood of the symmetric trajectory and its limit. Such a bound exists because the loss is polynomial (Appendix~\ref{app:population-flow}). Subtracting the two gradient flow equations and integrating up to $\tau\le\tau_r$ gives, by the triangle inequality,
\[
  \begin{aligned}
    \mathcal D(\tau)
      &\le \mathcal D(0)+\int_0^\tau
        \bigl\|\nabla\mathcal L_{\mathrm{LT}}(\theta(s))
              -\nabla\mathcal L_{\mathrm{LT}}(\bar\theta(s))\bigr\|\,ds\\
      &\le \varepsilon+B\int_0^\tau\mathcal D(s)\,ds.
  \end{aligned}
\]
Applying Gr\"onwall's inequality gives
\begin{equation}\label{eq:flow-tube}
  \mathcal D(\tau)\le\mathcal D(0)e^{B\tau}=\varepsilon e^{B\tau},
  \qquad 0\le\tau\le\tau_r.
\end{equation}
At a finite $\tau_r$, we have $r=\mathcal D(\tau_r)\le\varepsilon e^{B\tau_r}$. Dividing by $\varepsilon$ and taking logarithms gives
\[
  e^{B\tau_r}\ge\frac{r}{\varepsilon}
  \quad\Longrightarrow\quad
  B\tau_r\ge\log\frac{r}{\varepsilon}
  \quad\Longrightarrow\quad
  \mathcal T_{\mathrm{LT}}(\ell)\ge\tau_r\ge\frac{1}{B}\log\frac{r}{\varepsilon}.
\]
For fixed $\ell$, both $r$ and $B$ are independent of $\varepsilon$ and the directions of $E_0,E_1$. Since $\log(r/\varepsilon)=\log(1/\varepsilon)+\log r$, we obtain $\mathcal T_{\mathrm{LT}}(\ell)=\Omega(\log(1/\varepsilon))$. At $\varepsilon=0$ the trajectories coincide and LT never reaches $\ell$. This proves~\eqref{eq:common-hitting}.
\end{proof}

\Needspace{9\baselineskip}
\subsection{General scalar centres}\label{app:general-start}

All LT-LC gradients vanish at the scalar LT optimum with zero loop connection coefficients (Proposition~\ref{prop:distinct-descent}). The key to Theorem~\ref{thm:general-start} is that the coefficients begin to move earlier. Propositions~\ref{prop:c5-lt}--\ref{prop:c5-curvature} describe the LT trajectory and the curvature at its limit. Propositions~\ref{prop:c5-projection}--\ref{prop:c5-crossing} show how this early displacement leads to a loss below the scalar LT minimum.

First take $E_0=E_1=0$. By Proposition~\ref{prop:scalar-invariance}, both models retain scalar steps. Write $\boldsymbol a=(a_0,a_1)^\top$, $\boldsymbol\alpha=(\alpha_0,\alpha_1)^\top$ and $\mathcal L(\boldsymbol a,\boldsymbol\alpha)$ for the LT-LC loss. Then $\mathcal L_{\mathrm{LT}}(\boldsymbol a)=\mathcal L(\boldsymbol a,0)$. Let $\phi_\tau(\boldsymbol a^0)$ denote the scalar LT trajectory from $\boldsymbol a^0$. In each half-plane $a_0<a_1$ or $a_0>a_1$, let $\boldsymbol a^\ast$ be the optimal pair with that ordering.

\begin{localproposition}[Exponential convergence of scalar LT]\label{prop:c5-lt}
\LTstart[11.25pt][6pt]{app-c5-lt}%
Suppose $a_0^0\ne a_1^0$. The LT steps retain their order and converge exponentially to $\boldsymbol a^\ast$, where the step Hessian is positive definite. If $\boldsymbol a^0\ne\boldsymbol a^\ast$, some $c_0,C_0,c,C>0$ satisfy, for all $\tau\ge0$,
\[
  c_0e^{-C\tau}\le
  \mathcal L_{\mathrm{LT}}(\phi_\tau(\boldsymbol a^0))-\mathcal L_{\mathrm{LT}}(\boldsymbol a^\ast)
  \le C_0e^{-c\tau}.\LTend{app-c5-lt}
\]
\end{localproposition}

\begin{proof}
To use the convexity proved in Appendix~\ref{app:second-descent}, we have to pass from the two steps to their sum and product. There is one difficulty with this change of variables. If we replace $(u,u)$ by $(u+h,u-h)$, the sum stays fixed and the product changes from $u^2$ to $u^2-h^2$. Thus a first-order change in the steps can produce only a second-order change in the coefficients of $p$. We shall show that the LT flow keeps initially distinct steps a positive distance apart. We can then use the curvature of the loss in the coefficient variables to obtain both exponential bounds.

Write $\boldsymbol a(\tau)=\phi_\tau(\boldsymbol a^0)$ and let $\boldsymbol c=(c_1,c_2)^\top$ denote the corresponding coefficient pair. By \eqref{eq:lt-polynomial} and \eqref{eq:population-spectral},
\[
  \mathcal L_{\mathrm{LT}}(\boldsymbol a)=L(\boldsymbol c)
  :=\frac1{2d}\E_G\!\left[\sum_{i=1}^d p(\lambda_i)^{2T}\right],
  \qquad
  p(\lambda)=1-c_1\lambda+c_2\lambda^2,\qquad
  (c_1,c_2)=(a_0+a_1,a_0a_1).
\]
Recall from Appendix~\ref{app:second-descent} that $L$ has a positive definite Hessian on the whole coefficient plane. Its unique minimiser $\boldsymbol c^\ast$ corresponds to the two distinct steps in $\boldsymbol a^\ast$. The chain rule gives
\[
  \nabla_{\boldsymbol a}\mathcal L_{\mathrm{LT}}=J^\top\nabla L(\boldsymbol c),
  \qquad
  J=\frac{\partial(c_1,c_2)}{\partial(a_0,a_1)}
   =\begin{bmatrix}1&1\\ a_1&a_0\end{bmatrix},
  \qquad
  \det J=a_0-a_1.
\]
So the change of variables is singular precisely on the diagonal.

Consider the loss gap $D(\tau)=\mathcal L_{\mathrm{LT}}(\boldsymbol a(\tau))-L(\boldsymbol c^\ast)$. By Proposition~\ref{prop:scalar-invariance}, $d\boldsymbol a/d\tau=-\nabla_{\boldsymbol a}\mathcal L_{\mathrm{LT}}/d$, so
\[
  -D'(\tau)
   =-\bigl(\nabla_{\boldsymbol a}\mathcal L_{\mathrm{LT}}\bigr)^\top\frac{d\boldsymbol a}{d\tau}
   =\frac1d\|\nabla_{\boldsymbol a}\mathcal L_{\mathrm{LT}}\|_2^2
   =\frac1d\|J^\top\nabla L(\boldsymbol c)\|_2^2.
\]
Our aim is to bound $-D'$ above and below by fixed positive multiples of $D$. The lower bound fails at the best common step $(a,a)$, where the step gradient vanishes even though splitting the steps lowers the loss (Proposition~\ref{prop:equal-descent}). We must therefore understand how close the trajectory can come to equal steps.

We first confine the trajectory to a compact set. Since $D'\le0$, every pair of steps visited by the flow belongs to
\[
  K=\{\boldsymbol a\in\R^2:\mathcal L_{\mathrm{LT}}(\boldsymbol a)
     \le\mathcal L_{\mathrm{LT}}(\boldsymbol a^0)\}.
\]
Using $1+c_1^2+c_2^2=1+(a_0+a_1)^2+(a_0a_1)^2=\|\boldsymbol a\|_2^2+(1+a_0a_1)^2$ in the lower bound of Appendix~\ref{app:second-descent}, we obtain
\[
  \frac{\delta_{n,d,T}}2\|\boldsymbol a\|_2^{2T}
  \le\frac{\delta_{n,d,T}}2(1+c_1^2+c_2^2)^T
  \le\mathcal L_{\mathrm{LT}}(\boldsymbol a)
  \le\mathcal L_{\mathrm{LT}}(\boldsymbol a^0)
  \qquad(\boldsymbol a\in K).
\]
As $\delta_{n,d,T}>0$, this bounds the norm of every pair in $K$. Also, a limit of pairs in $K$ still satisfies the defining inequality by continuity of the loss. Thus $K$ is closed and bounded, hence compact.

We now exploit the fact that the two steps enter $c_1$ in exactly the same way. Writing out the two components of $-J^\top\nabla L/d$ gives
\[
  \frac{da_0}{d\tau}=-\frac1d\bigl(\partial_{c_1}L+a_1\partial_{c_2}L\bigr),
  \qquad
  \frac{da_1}{d\tau}=-\frac1d\bigl(\partial_{c_1}L+a_0\partial_{c_2}L\bigr).
\]
On subtraction the $\partial_{c_1}L$ terms cancel, leaving
\[
  \frac{d}{d\tau}(a_0-a_1)=\frac{a_0-a_1}{d}\,\partial_{c_2}L.
\]
Since $\partial_{c_2}p(\lambda)=\lambda^2$, the derivative on the right is
\[
  \partial_{c_2}L=\frac1{2d}\E_G\!\left[\sum_{i=1}^d
      2T p(\lambda_i)^{2T-1}\lambda_i^2\right].
\]
Combining the last two identities gives
\begin{equation}\label{eq:step-gap}
  \frac{d}{d\tau}(a_0-a_1)
    =\frac{T}{d^2}(a_0-a_1)\E_G\!\left[\sum_{i=1}^d\lambda_i^2p(\lambda_i)^{2T-1}\right].
\end{equation}
We only need the sign of the expectation when the two steps are close. On the diagonal $a_0=a_1=u$ the summand reduces to $\lambda_i^2(1-u\lambda_i)^{4T-2}$. This is a nonzero nonnegative polynomial in $\lambda_i$, so Appendix~\ref{app:spectral-representation} gives strict positivity. The same sign holds throughout some strip $|a_0-a_1|\le r$ in $K$. Indeed, if no such $r>0$ existed, we could find pairs in $K$ with $|a_0-a_1|\to0$ and expectation at most zero. Compactness would give a subsequence converging to a diagonal pair, at which the expectation would still be nonpositive by continuity.

Take $r$ smaller if necessary so that $r<|a_0^0-a_1^0|$. Suppose that $|a_0-a_1|$ reaches $r$ for the first time. Having approached $r$ from above, it must have a nonpositive derivative at that time. Yet \eqref{eq:step-gap} says that $a_0-a_1$ and its derivative have the same strict sign there, so the derivative of $|a_0-a_1|$ is positive. This contradiction shows that $|a_0-a_1|>r$ throughout training. In particular the difference can never change sign.

We return to the expression for $-D'$. On the compact subset of $K$ where $|a_0-a_1|\ge r$, the matrix $J$ is invertible. As the pair ranges over this subset and $v$ over the unit circle, the continuous function $\|J^\top v\|_2$ therefore has a positive minimum $\sigma_-$ and a finite maximum $\sigma_+$. Scaling $v$ gives
\[
  \sigma_-\|v\|_2\le\|J^\top v\|_2\le\sigma_+\|v\|_2
  \qquad(v\in\R^2).
\]
Applying this to $v=\nabla L(\boldsymbol c)$ reduces our task to comparing $\|\nabla L(\boldsymbol c)\|_2^2$ with $L(\boldsymbol c)-L(\boldsymbol c^\ast)$.

For a positive definite quadratic, the gradient grows linearly with distance from the minimum and the loss gap grows quadratically. The same estimates hold here along every segment joining $\boldsymbol c^\ast$ to a point $\boldsymbol c$ of the trajectory. Indeed, boundedness of the steps gives a closed ball containing $\boldsymbol c^\ast$ and every such $\boldsymbol c$, hence also the segments between them. Even if a segment passes through coefficient pairs that do not arise from real steps, Appendix~\ref{app:second-descent} still gives a positive definite Hessian there. By continuity on the ball, all eigenvalues of $\nabla^2 L$ lie between two fixed constants $0<m\le M$.

To see both estimates, fix $\tau$ and put $\boldsymbol h=\boldsymbol c-\boldsymbol c^\ast$. Since $\nabla L(\boldsymbol c^\ast)=0$ by \eqref{eq:optimal-quadratic}, integrating along the segment gives, for $0\le t\le1$,
\[
  \nabla L(\boldsymbol c^\ast+t\boldsymbol h)
    =\int_0^t\nabla^2 L(\boldsymbol c^\ast+s\boldsymbol h)\,\boldsymbol h\,ds.
\]
Take the inner product with $\boldsymbol h$. The integrand now lies between $m\|\boldsymbol h\|_2^2$ and $M\|\boldsymbol h\|_2^2$, so
\[
  mt\|\boldsymbol h\|_2^2
  \le\boldsymbol h^\top\nabla L(\boldsymbol c^\ast+t\boldsymbol h)
  =\frac{d}{dt}L(\boldsymbol c^\ast+t\boldsymbol h)
  \le Mt\|\boldsymbol h\|_2^2.
\]
Integrating once more from $0$ to $1$ gives
\[
  \frac m2\|\boldsymbol h\|_2^2
  \le L(\boldsymbol c)-L(\boldsymbol c^\ast)=D(\tau)
  \le\frac M2\|\boldsymbol h\|_2^2.
\]
For the gradient, set $t=1$ instead. The lower bound and Cauchy--Schwarz give
$m\|\boldsymbol h\|_2^2\le\boldsymbol h^\top\nabla L(\boldsymbol c)\le\|\boldsymbol h\|_2\|\nabla L(\boldsymbol c)\|_2$.
The integral formula gives the upper bound, since $\|\nabla^2 L\,\boldsymbol h\|_2\le M\|\boldsymbol h\|_2$ at every point on the segment. Hence
\[
  m\|\boldsymbol h\|_2\le\|\nabla L(\boldsymbol c)\|_2\le M\|\boldsymbol h\|_2.
\]

Thus both $D$ and $-D'$ are bounded above and below by positive multiples of $\|\boldsymbol h\|_2^2$. Eliminating this common factor gives
\[
  \frac{2\sigma_-^2m^2}{dM}D
  \le\frac{\sigma_-^2m^2}{d}\|\boldsymbol h\|_2^2
  \le -D'=\frac1d\|J^\top\nabla L(\boldsymbol c)\|_2^2
  \le\frac{\sigma_+^2M^2}{d}\|\boldsymbol h\|_2^2
  \le\frac{2\sigma_+^2M^2}{dm}D.
\]
Writing the outer inequalities as $cD\le-D'\le CD$, we have
\[
  (e^{c\tau}D)'=e^{c\tau}(D'+cD)\le0,\qquad
  (e^{C\tau}D)'=e^{C\tau}(D'+CD)\ge0.
\]
Comparing each product with its value at time zero gives
\[
  D(0)e^{-C\tau}\le D(\tau)\le D(0)e^{-c\tau}\qquad(\tau\ge0).
\]
For a nonoptimal start in the prescribed ordering, $D(0)>0$, and we may take $c_0=C_0=D(0)$.

It remains to pass back to the steps. The lower bound on $D$ in terms of $\|\boldsymbol h\|_2^2$ gives
\[
  \|\boldsymbol c-\boldsymbol c^\ast\|_2\le\sqrt{2D(0)/m}\,e^{-c\tau/2}.
\]
We know the sum of the steps and, by the ordering, the sign of their difference. Since $c_1^2-4c_2=(a_0-a_1)^2$, the steps are
\[
  \frac{c_1+\sqrt{c_1^2-4c_2}}2
  \quad\text{and}\quad
  \frac{c_1-\sqrt{c_1^2-4c_2}}2,
\]
with the plus sign always assigned to the initially larger step. At $\boldsymbol c^\ast$ the discriminant is $(a_0^\ast-a_1^\ast)^2>0$, so both expressions have bounded derivatives in a neighbourhood of $\boldsymbol c^\ast$. By the mean value theorem, each step error is therefore at most a constant times $\|\boldsymbol c-\boldsymbol c^\ast\|_2$ for all sufficiently large $\tau$. This proves exponential convergence to $\boldsymbol a^\ast$.

Finally, differentiate $\nabla_{\boldsymbol a}\mathcal L_{\mathrm{LT}}=J^\top\nabla L$ at $\boldsymbol a^\ast$. The term in which the derivative falls on $J^\top$ vanishes because $\nabla L(\boldsymbol c^\ast)=0$. Writing $J_\ast=J(\boldsymbol a^\ast)$, we obtain
\[
  v^\top\nabla_{\boldsymbol a}^2\mathcal L_{\mathrm{LT}}(\boldsymbol a^\ast)v
  =(J_\ast v)^\top\nabla^2 L(\boldsymbol c^\ast)(J_\ast v)>0
  \qquad(v\ne0),
\]
since $J_\ast$ is invertible and the coefficient Hessian is positive definite.
\end{proof}

Proposition~\ref{prop:distinct-descent} lowers the loss by varying one loop connection coefficient and adjusting both steps. We now let both coefficients vary and study how the loss changes when the steps adapt to them.

\begin{localproposition}[Negative curvature after optimising the steps]\label{prop:c5-curvature}
\LTstart{app-c5-curvature}%
For small $\boldsymbol\alpha$, the loss $\mathcal L(\cdot,\boldsymbol\alpha)$ has a unique local minimiser $h(\boldsymbol\alpha)$ near $\boldsymbol a^\ast$, smooth in $\boldsymbol\alpha$ with $h(0)=\boldsymbol a^\ast$. The Hessian $S$ of $\boldsymbol\alpha\mapsto\mathcal L(h(\boldsymbol\alpha),\boldsymbol\alpha)$ at zero has one negative eigenvalue. The other is positive for $T>2$ and zero for $T=2$.\LTend{app-c5-curvature}
\end{localproposition}

\begin{proof}
The equation $\nabla_{\boldsymbol a}\mathcal L(\boldsymbol a,\boldsymbol\alpha)=0$ holds at $(\boldsymbol a^\ast,0)$. Its derivative in $\boldsymbol a$ there is the positive definite Hessian from Proposition~\ref{prop:c5-lt}. By the implicit function theorem there is a unique smooth solution nearby,
\[
  \nabla_{\boldsymbol a}\mathcal L(h(\boldsymbol\alpha),\boldsymbol\alpha)=0,
  \qquad h(0)=\boldsymbol a^\ast.
\]
On a small ball about $\boldsymbol a^\ast$ the step Hessian remains positive definite for all sufficiently small $\boldsymbol\alpha$. Thus $h(\boldsymbol\alpha)$ minimises the loss on this ball. Write $W(\boldsymbol\alpha)=\mathcal L(h(\boldsymbol\alpha),\boldsymbol\alpha)$. Since both gradients of $\mathcal L$ vanish at $(\boldsymbol a^\ast,0)$ by Proposition~\ref{prop:distinct-descent}, we have $\nabla W(0)=0$. We seek the quadratic term in $W(\boldsymbol\alpha)-W(0)$.

The case of two loops suggests how to organise the calculation. With $\beta_j=a_j\alpha_j$ and $b=\beta_0+\beta_1$, completing the square in \eqref{eq:two-block-polynomial} gives
\[
  r_{\mathrm{LT\text{-}LC},2}(\lambda)
   =p(p-b\lambda)
   =\left(p-\frac{b\lambda}{2}\right)^2-\frac{b^2\lambda^2}{4},
  \qquad p=p(\lambda).
\]
The first term is the square of the mean of the two factors. If we can adjust the steps to keep this mean equal to $p_\ast$, only the quadratic correction remains. We use the same idea for $T$ loops.

In the expansion following \eqref{eq:gen-filter}, the term with $k=0$ is $p(p-b\lambda)^{T-1}$. Let $V$ measure the change in the mean of these $T$ factors from $p_\ast$, so that
\[
  p_\ast+V=\frac{p+(T-1)(p-b\lambda)}T=p-\frac{T-1}{T}b\lambda.
\]
The deviations from the mean are $(T-1)b\lambda/T$ once and $-b\lambda/T$ repeated $T-1$ times. Write $\delta=\|\boldsymbol a-\boldsymbol a^\ast\|_2+\|\boldsymbol\alpha\|_2$. Both $b$ and the coefficients of $V$ are $O(\delta)$. In expanding the product about its mean, the terms with one deviation cancel since the deviations sum to zero. For the terms with two deviations, squaring that zero sum shows that the sum of the pairwise products is minus half the sum of the squares. In our case this is
\[
  -\frac12\left[\left(\frac{T-1}{T}b\lambda\right)^2
        +(T-1)\left(\frac{b\lambda}{T}\right)^2\right]
     =-\frac{T-1}{2T}b^2\lambda^2.
\]
The terms with two deviations have $T-2$ remaining factors of $p_\ast+V$. Replacing these by $p_\ast$ changes only terms of degree at least three. Hence
\[
  p(p-b\lambda)^{T-1}
   =(p_\ast+V)^T-\frac{T-1}{2T}b^2\lambda^2p_\ast^{T-2}+O(\delta^3).
\]

Each remaining term in the sum contains $(\beta_0\beta_1)^k=O(\delta^{2k})$. Only $k=1$ can contribute at second order. For $T\ge3$ the binomial coefficient is $\binom{T-2}{1}=T-2$, giving
\[
  -(T-2)\beta_0\beta_1\lambda^2p(p-b\lambda)^{T-3}
  =-(T-2)\beta_0\beta_1\lambda^2p_\ast^{T-2}+O(\delta^3).
\]
For $T=2$ this term is absent. Combining the two contributions, we obtain for every $T\ge2$
\[
  r_{\mathrm{LT\text{-}LC},T}
   =(p_\ast+V)^T-\lambda^2p_\ast^{T-2}
      \left[\frac{T-1}{2T}b^2+(T-2)\beta_0\beta_1\right]+O(\delta^3).
\]
The remainder is $O(\delta^3)$ in every polynomial coefficient. Since all spectral moments are finite (Appendix~\ref{app:spectral-representation}), we may square and average term by term in \eqref{eq:population-spectral}. The leading square is
\[
  (p_\ast+V)^{2T}
   =p_\ast^{2T}+2T p_\ast^{2T-1}V
     +T(2T-1)p_\ast^{2T-2}V^2+O(\delta^3).
\]
The constant term gives $W(0)$. Since $V$ is a linear combination of $\lambda$ and $\lambda^2$, the two stationarity conditions in \eqref{eq:optimal-quadratic} give
$\E_G[\sum_i p_\ast(\lambda_i)^{2T-1}V(\lambda_i)]=0$.
This leaves a nonnegative contribution from $V^2$.

In the cross term only the product of $2p_\ast^T$ and the quadratic correction contributes at second order. Averaging with weight $1/(2d)$ gives, with $K$ from Appendix~\ref{app:second-descent},
\[
  -K\left[\frac{T-1}{2T}b^2+(T-2)\beta_0\beta_1\right],
  \qquad
  K=\frac1d\E_G\!\left[\sum_i\lambda_i^2p_\ast(\lambda_i)^{2T-2}\right]>0.
\]
Write $\beta=(\beta_0,\beta_1)^\top$. Substituting $2\beta_0\beta_1=b^2-\|\beta\|_2^2$ and adding the two contributions gives
\begin{equation}\label{eq:joint-variation}
  \begin{aligned}
    \mathcal L(\boldsymbol a,\boldsymbol\alpha)-W(0)
    ={}&\frac{T(2T-1)}{2d}\E_G\!\left[\sum_{i=1}^d p_\ast(\lambda_i)^{2T-2}V(\lambda_i)^2\right]\\
       &+\frac{K}{2}\left[(T-2)\|\beta\|_2^2
          -\left(T-2+\frac{T-1}{T}\right)b^2\right]+O(\delta^3).
  \end{aligned}
\end{equation}
Taking $V=0$ and $\beta=(v,0)$ recovers \eqref{eq:distinct-descent}.

We can now see what optimising the steps does. Fix $\boldsymbol\alpha$. For any steps within $O(\|\boldsymbol\alpha\|_2)$ of $\boldsymbol a^\ast$, including $h(\boldsymbol\alpha)$ by smoothness, we have
\[
  \beta_j=a_j^\ast\alpha_j+(a_j-a_j^\ast)\alpha_j
      =a_j^\ast\alpha_j+O(\|\boldsymbol\alpha\|_2^2).
\]
Thus the second line of \eqref{eq:joint-variation} is the same to second order for all these choices of steps. The first line is nonnegative. To find the quadratic part of the minimum it therefore suffices to exhibit one such choice for which $V=0$.

Matching the coefficients of $\lambda$ and $\lambda^2$ in $p-\frac{T-1}{T}b\lambda=p_\ast$ gives exactly two equations for the steps,
\[
  a_0+a_1+\frac{T-1}{T}(a_0\alpha_0+a_1\alpha_1)=a_0^\ast+a_1^\ast,
  \qquad a_0a_1=a_0^\ast a_1^\ast.
\]
At $(\boldsymbol a^\ast,0)$ the Jacobian in the steps has determinant $a_0^\ast-a_1^\ast\ne0$ as in Proposition~\ref{prop:c5-lt}. The implicit function theorem gives a smooth solution $\widehat{\boldsymbol a}$ equal to $\boldsymbol a^\ast$ at zero. It lies in the ball on which $h$ minimises the loss, so
\[
  W(\boldsymbol\alpha)=\mathcal L(h(\boldsymbol\alpha),\boldsymbol\alpha)
  \le \mathcal L(\widehat{\boldsymbol a},\boldsymbol\alpha).
\]
In \eqref{eq:joint-variation}, dropping the first line at $h(\boldsymbol\alpha)$ gives a lower bound for $W(\boldsymbol\alpha)-W(0)$. The comparison pair $\widehat{\boldsymbol a}$ gives an upper bound in which that line vanishes. The bounds therefore agree through second order.

Put $D_\ast=\operatorname{diag}(a_0^\ast,a_1^\ast)$ and $\mathbf 1=(1,1)^\top$. Since $\beta=D_\ast\boldsymbol\alpha+O(\|\boldsymbol\alpha\|_2^2)$ and $b=\mathbf 1^\top\beta$, the common quadratic term is
\[
  \frac12\boldsymbol\alpha^\top S\boldsymbol\alpha
  =\frac K2\left[(T-2)\|D_\ast\boldsymbol\alpha\|_2^2-
       \left(T-2+\frac{T-1}{T}\right)(\mathbf 1^\top D_\ast\boldsymbol\alpha)^2\right].
\]
Writing the two squares as quadratic forms gives
\begin{equation}\label{eq:alpha-hessian}
  S=K D_\ast\left[(T-2)I_2-
    \left(T-2+\frac{T-1}{T}\right)\mathbf 1\mathbf 1^\top\right]D_\ast.
\end{equation}
The matrix $\mathbf 1\mathbf 1^\top$ multiplies $\mathbf 1$ by $2$ and sends $(1,-1)^\top$ to zero. Thus the two eigenvalues of the bracket are
\[
  (T-2)-2\left(T-2+\frac{T-1}{T}\right)
  =-(T-2)-\frac{2(T-1)}{T}<0,\qquad T-2.
\]
The quadratic form of $S$ is $K$ times that of the bracket evaluated at $D_\ast\boldsymbol\alpha$. Both optimal steps are positive, so this change of variables is invertible. By Sylvester's law of inertia the signs, counted with multiplicity, are preserved. In particular the second eigenvalue is zero when $T=2$ and positive when $T>2$.
\end{proof}

For each ordering, fix a unit eigenvector $v$ of $S$ for its negative eigenvalue. Both gradients vanish at $(\boldsymbol a^\ast,0)$, but the coefficients can move before the steps approach $\boldsymbol a^\ast$. We estimate this early displacement by integrating the negative coefficient gradient along LT and projecting onto $v$.

\begin{localproposition}[Accumulated gradient along the LT trajectory]\label{prop:c5-projection}
\LTstart{app-c5-projection}%
For $a_0\ne a_1$, define
\[
  \Gamma(\boldsymbol a)=-\int_0^\infty
      \nabla_{\boldsymbol\alpha}\mathcal L(\phi_\tau(\boldsymbol a),0)\,d\tau,
  \qquad \psi(\boldsymbol a)=v^\top\Gamma(\boldsymbol a).
\]
The integral converges and defines a $C^1$ map on each half-plane. For almost every initial pair $\boldsymbol a^0\in\R^2$, $\psi(\boldsymbol a^0)\ne0$.\LTend{app-c5-projection}
\end{localproposition}

\begin{proof}
By Proposition~\ref{prop:distinct-descent}, $\nabla_{\boldsymbol\alpha}\mathcal L(\boldsymbol a^\ast,0)=0$. Thus, once the LT steps are close to $\boldsymbol a^\ast$,
\[
  \|\nabla_{\boldsymbol\alpha}\mathcal L(\phi_\tau(\boldsymbol a),0)\|_2
  \le C\|\phi_\tau(\boldsymbol a)-\boldsymbol a^\ast\|_2.
\]
The right side decays exponentially by Proposition~\ref{prop:c5-lt}, so the integral converges.

To differentiate the integral, we compare trajectories from nearby starts. By positive definiteness at $\boldsymbol a^\ast$, $\nabla^2\mathcal L_{\mathrm{LT}}\succeq m I_2$ on a small closed ball about $\boldsymbol a^\ast$ for some $m>0$. Integrating the Hessian between any two points $x,y$ in the ball gives
\[
  (x-y)^\top\bigl(\nabla\mathcal L_{\mathrm{LT}}(x)-\nabla\mathcal L_{\mathrm{LT}}(y)\bigr)
  \ge m\|x-y\|_2^2.
\]
If $x$ and $y$ follow the LT flow, then as long as they remain in the ball,
\[
  \frac{d}{d\tau}\|x-y\|_2^2
  =-\frac2d(x-y)^\top\bigl(\nabla\mathcal L_{\mathrm{LT}}(x)-\nabla\mathcal L_{\mathrm{LT}}(y)\bigr)
  \le-\frac{2m}{d}\|x-y\|_2^2.
\]
Taking $y=\boldsymbol a^\ast$, a stationary solution, shows that a trajectory entering the ball stays in it.

Fix an initial pair $\boldsymbol a$ in the chosen half-plane. By Proposition~\ref{prop:c5-lt}, $\phi_{\tau_1}(\boldsymbol a)$ lies in the interior of the ball for some finite $\tau_1$. By continuity the same holds at time $\tau_1$ for all starts in a small closed neighbourhood of $\boldsymbol a$. Integrating the last inequality for two such starts $x_0,y_0$ gives
\[
  \|\phi_\tau(x_0)-\phi_\tau(y_0)\|_2
  \le e^{-m(\tau-\tau_1)/d}
     \|\phi_{\tau_1}(x_0)-\phi_{\tau_1}(y_0)\|_2
  \qquad(\tau\ge\tau_1).
\]
The LT vector field is polynomial, so on the finite interval $[0,\tau_1]$ the flow depends smoothly on its initial point, with bounded derivative on this neighbourhood. Dividing by $\|x_0-y_0\|_2$ and letting $y_0$ approach $x_0$ along each unit direction gives
$\|D\phi_\tau(x_0)\|_{\mathrm{op}}\le C e^{-m(\tau-\tau_1)/d}$.
By the chain rule, the derivative of the integrand is the product of the bounded mixed derivative $\nabla^2_{\boldsymbol\alpha\boldsymbol a}\mathcal L$ and $D\phi_\tau$. This gives an integrable bound uniform in nearby starts. Differentiation under the integral and continuity of the derivative now follow by dominated convergence.

To see why exact cancellation in $\psi$ is exceptional, move the starting point along its own trajectory. Since $\phi_s(\phi_t(\boldsymbol a))=\phi_{s+t}(\boldsymbol a)$, starting at $\phi_t(\boldsymbol a)$ removes the first $t$ units of the integral. Thus
\[
  \psi(\phi_t(\boldsymbol a))-\psi(\boldsymbol a)
  =\int_0^t v^\top\nabla_{\boldsymbol\alpha}\mathcal L(\phi_s(\boldsymbol a),0)\,ds.
\]
The minus sign in $\Gamma$ cancels the one from removing the initial interval. Differentiating in $t$ at zero leaves the integrand at the initial pair. We evaluate it using $r_T=p^T$ and $\partial_{\alpha_j}r_T=-(T-1)a_j\lambda p^{T-1}$ from \eqref{eq:lc-derivatives}. By \eqref{eq:population-spectral},
\[
  \begin{aligned}
    D\psi(\boldsymbol a)\!\left[-\frac1d\nabla_{\boldsymbol a}\mathcal L_{\mathrm{LT}}(\boldsymbol a)\right]
    &=v^\top\nabla_{\boldsymbol\alpha}\mathcal L(\boldsymbol a,0)\\
    &=\frac1d\E_G\!\left[\sum_{i=1}^d r_T(\lambda_i)
            \sum_{j=0}^1 v_j\,\partial_{\alpha_j}r_T(\lambda_i)\right]\\
    &=-\frac{T-1}{d}(v^\top\boldsymbol a)
      \E_G\!\left[\sum_{i=1}^d\lambda_i p(\lambda_i)^{2T-1}\right].
  \end{aligned}
\]
For the chosen ordering, $v$ is a fixed unit vector, so $v^\top\boldsymbol a$ is a nonzero linear polynomial. The expectation is also a polynomial in $a_0,a_1$ by finiteness of the spectral moments. At $(0,0)$ we have $p\equiv1$, so the expectation there is $\E_G[\operatorname{tr}G]=d$. Thus the product is a nonzero polynomial.

The zero set of this product has area zero. Indeed, expand the product in powers of $a_1$ and choose a coefficient that is a nonzero polynomial in $a_0$. It vanishes at only finitely many $a_0$. For each other $a_0$ the polynomial in $a_1$ has only finitely many roots, so the claim follows by Fubini's theorem.

At all remaining points the directional derivative of $\psi$ along the flow is nonzero, hence $D\psi\ne0$. Near any zero of $\psi$ among these points the implicit function theorem describes the zero set as a $C^1$ graph over one coordinate. Each graph has area zero, and countably many such neighbourhoods suffice since the plane has a countable base. This accounts for all zeros in the chosen half-plane. Applying the argument in the other half-plane and discarding the diagonal proves the claim.
\end{proof}

We now follow LT-LC from $(\boldsymbol a^0,0)$. By Proposition~\ref{prop:scalar-invariance},
\[
  \frac{d\boldsymbol a}{d\tau}=-\frac1d\nabla_{\boldsymbol a}\mathcal L(\boldsymbol a,\boldsymbol\alpha),
  \qquad
  \frac{d\boldsymbol\alpha}{d\tau}=-\kappa\nabla_{\boldsymbol\alpha}\mathcal L(\boldsymbol a,\boldsymbol\alpha).
\]
We need to wait long enough for the steps to approach $h(\boldsymbol\alpha)$, yet keep the coefficients close enough to zero for the integral along LT to predict their displacement.

\begin{localproposition}[Tracking the locally optimal steps]\label{prop:c5-tracking}
\LTstart[11.5pt]{app-c5-tracking}%
Suppose $a_0^0\ne a_1^0$. There are fixed constants $\tau_1,L>0$ such that at $\tau_0=\tau_1+L\log(1/\kappa)$, as $\kappa\to0$ through positive values,
\[
  \boldsymbol\alpha(\tau_0)=\kappa\Gamma(\boldsymbol a^0)+o(\kappa),
  \qquad
  \|\boldsymbol a(\tau_0)-h(\boldsymbol\alpha(\tau_0))\|=O(\kappa^2).\LTend{app-c5-tracking}
\]
\end{localproposition}

\begin{proof}
Near $(\boldsymbol a^\ast,0)$ write $y=\boldsymbol a-h(\boldsymbol\alpha)$. For fixed coefficients the step gradient pulls the steps towards $h(\boldsymbol\alpha)$. As the coefficients evolve, $h(\boldsymbol\alpha)$ itself moves. We first compare these two effects.

By Proposition~\ref{prop:c5-curvature}, we can choose $r,\mu_0>0$ such that for $\|y\|\le r$ and $\|\boldsymbol\alpha\|\le r$ the step Hessian is bounded below by $\mu_0 I_2$ all along the segment from $h(\boldsymbol\alpha)$ to $\boldsymbol a$. We use Euclidean norms throughout. Since the step gradient vanishes at $h(\boldsymbol\alpha)$, integrating the Hessian along this segment gives
\[
  y^\top\nabla_{\boldsymbol a}\mathcal L(\boldsymbol a,\boldsymbol\alpha)
  =\int_0^1 y^\top\nabla^2_{\boldsymbol a}\mathcal L(h(\boldsymbol\alpha)+s y,\boldsymbol\alpha)y\,ds
  \ge \mu_0\|y\|^2.
\]
The coefficient gradient vanishes at $(\boldsymbol a^\ast,0)$. Since $h(0)=\boldsymbol a^\ast$ and $Dh$ is bounded, $\|\boldsymbol a-\boldsymbol a^\ast\|\le\|y\|+C\|\boldsymbol\alpha\|$. Thus smoothness gives, for some $M>0$,
\[
  \|\nabla_{\boldsymbol\alpha}\mathcal L\|
   +\|Dh(\boldsymbol\alpha)\nabla_{\boldsymbol\alpha}\mathcal L\|
   \le M(\|y\|+\|\boldsymbol\alpha\|).
\]
Differentiating $y$ along the flow gives
\[
  \frac{dy}{d\tau}
    =-\frac1d\nabla_{\boldsymbol a}\mathcal L
      +\kappa Dh(\boldsymbol\alpha)\nabla_{\boldsymbol\alpha}\mathcal L.
\]
For $y\ne0$, taking the inner product with $y/\|y\|$ bounds the derivative of $\|y\|$ by
$-(\mu_0/d)\|y\|+M\kappa(\|y\|+\|\boldsymbol\alpha\|)$.
At $y=0$ the upper right derivative $D^+\|y\|$ equals $\|dy/d\tau\|$, and the same bound holds since the step gradient vanishes. Taking $M\kappa\le\mu_0/(2d)$ and writing $c=\mu_0/(2d)$ gives
\begin{equation}\label{eq:tracking}
  D^+\|y\|\le-c\|y\|+M\kappa\|\boldsymbol\alpha\|,\qquad
  \left\|\frac{d\boldsymbol\alpha}{d\tau}\right\|
     \le M\kappa(\|y\|+\|\boldsymbol\alpha\|).
\end{equation}

We next place the trajectory in this neighbourhood. At $\kappa=0$ we have $\boldsymbol\alpha=0$ and $\boldsymbol a(\tau)=\phi_\tau(\boldsymbol a^0)$. By Proposition~\ref{prop:c5-lt}, choose a fixed $\tau_1$ with $\|\phi_{\tau_1}(\boldsymbol a^0)-\boldsymbol a^\ast\|<r/4$. Continuous dependence on $\kappa$ over $[0,\tau_1]$ gives $\|y(\tau_1)\|<r/2$ for small $\kappa$. The coefficient gradient stays bounded on this fixed interval, so integrating from $\boldsymbol\alpha(0)=0$ gives $\|\boldsymbol\alpha(\tau_1)\|=O(\kappa)$.

At first $\|y\|$ may be much larger than $\|\boldsymbol\alpha\|$. To control its contribution to the second inequality in \eqref{eq:tracking}, observe that the first inequality contains $-c\|y\|$. Multiplying it by $M\kappa/c$ cancels the term $M\kappa\|y\|$ when we add the two inequalities. Since $D^+\|\boldsymbol\alpha\|\le\|d\boldsymbol\alpha/d\tau\|$, we obtain
\[
  D^+\left(\|\boldsymbol\alpha\|+\frac{M\kappa}{c}\|y\|\right)
   \le M\kappa\left(1+\frac{M\kappa}{c}\right)\|\boldsymbol\alpha\|
   \le 2M\kappa\left(\|\boldsymbol\alpha\|+\frac{M\kappa}{c}\|y\|\right)
\]
for small $\kappa$. At $\tau_1$ the quantity in parentheses is $O(\kappa)$. For any fixed $Q>0$, Gr\"onwall's inequality therefore gives
\[
  \|\boldsymbol\alpha(\tau)\|\le C\kappa e^{2M\kappa(\tau-\tau_1)}
  \le C\kappa e^{2MQ}\qquad(\tau_1\le\tau\le\tau_1+Q/\kappa)
\]
up to the first exit from the neighbourhood. Substituting into \eqref{eq:tracking} and using the integrating factor $e^{c\tau}$ gives
\[
  \begin{aligned}
  \|y(\tau)\|
  &\le e^{-c(\tau-\tau_1)}\|y(\tau_1)\|
     +M\kappa\int_{\tau_1}^\tau e^{-c(\tau-s)}\|\boldsymbol\alpha(s)\|\,ds\\
  &\le e^{-c(\tau-\tau_1)}\|y(\tau_1)\|+O(\kappa^2),
  \end{aligned}
\]
since the integral of the exponential is at most $1/c$. These estimates rule out a first exit before $\tau_1+Q/\kappa$. Indeed, at such an exit one of the two norms would equal $r$, whereas the bounds keep them below $r$ for small $\kappa$.

It suffices to wait until the initial error, multiplied by $e^{-c(\tau-\tau_1)}$, is of order $\kappa^2$ or smaller. Take $L>2/c$ and $\tau_0=\tau_1+L\log(1/\kappa)$. Then $\kappa(\tau_0-\tau_1)\to0$, so the preceding estimates apply, and
\[
  e^{-c(\tau_0-\tau_1)}=\kappa^{cL},
  \qquad
  \|y(\tau_0)\|\le\kappa^{cL}\|y(\tau_1)\|+O(\kappa^2)=O(\kappa^2).
\]

It remains to identify the leading term of the coefficient displacement. Integrating its equation gives
\[
  \frac{\boldsymbol\alpha(\tau_0)}{\kappa}
  =-\int_0^{\tau_0}\nabla_{\boldsymbol\alpha}\mathcal L(\boldsymbol a(\tau),\boldsymbol\alpha(\tau))\,d\tau.
\]
The upper limit grows as $\kappa\to0$, so fix $R>\tau_1$ and split the integral at $R$. On $[0,R]$ the integrand converges uniformly to $\nabla_{\boldsymbol\alpha}\mathcal L(\phi_\tau(\boldsymbol a^0),0)$ by continuous dependence. On $[R,\tau_0]$ the bounds on $y$ and $\boldsymbol\alpha$ give
\[
  \int_R^{\tau_0}\|\nabla_{\boldsymbol\alpha}\mathcal L(\boldsymbol a(\tau),\boldsymbol\alpha(\tau))\|\,d\tau
  \le C\int_R^{\tau_0}\bigl(e^{-c(\tau-\tau_1)}+\kappa\bigr)\,d\tau
  \le \frac Cc e^{-c(R-\tau_1)}+C\kappa(\tau_0-\tau_1).
\]
The last term tends to zero. We may then take $R$ large enough to make both the exponential term and the tail of the convergent integral defining $\Gamma$ arbitrarily small. Thus $\boldsymbol\alpha(\tau_0)/\kappa\to\Gamma(\boldsymbol a^0)$, as claimed.
\end{proof}

At time $\tau_0$ the displacement along $v$ is $\kappa\psi(\boldsymbol a^0)+o(\kappa)$. A displacement in the other eigendirection can still offset the decrease in loss. We now follow the two components long enough for the one along $v$ to dominate.

\begin{localproposition}[Crossing below the scalar LT minimum]\label{prop:c5-crossing}
\LTstart[11.5pt]{app-c5-crossing}%
If $a_0^0\ne a_1^0$ and $\psi(\boldsymbol a^0)\ne0$, there exists a fixed $q>0$ such that, for all sufficiently small $\kappa>0$, the LT-LC trajectory at $\tau_\ast=\tau_0+q/\kappa$ satisfies
\[
  \mathcal L(\boldsymbol a(\tau_\ast),\boldsymbol\alpha(\tau_\ast))
   <\mathcal L_{\mathrm{LT}}(\boldsymbol a^\ast).\LTend{app-c5-crossing}
\]
\end{localproposition}

\begin{proof}
Write $Sv=-\mu v$ with $\mu>0$, and choose a unit vector $v_\perp$ orthogonal to $v$. Since $S$ is symmetric, $Sv_\perp=\nu v_\perp$, where $\nu\ge0$ by Proposition~\ref{prop:c5-curvature}. We first follow the two components for an arbitrary fixed $q>0$.

First we check that the steps continue to track $h$ throughout $[\tau_0,\tau_0+q/\kappa]$. Since $\kappa(\tau_0-\tau_1)\to0$, this interval lies in $[\tau_1,\tau_1+(q+1)/\kappa]$ for small $\kappa$. Taking $Q=q+1$ in the proof of Proposition~\ref{prop:c5-tracking} gives, uniformly on the interval,
\[
  \|\boldsymbol\alpha\|=O(\kappa),\qquad
  \|y\|=\|\boldsymbol a-h(\boldsymbol\alpha)\|
    \le e^{-c(\tau_0-\tau_1)}\|y(\tau_1)\|+O(\kappa^2)=O(\kappa^2).
\]

Differentiating $W(\boldsymbol\alpha)=\mathcal L(h(\boldsymbol\alpha),\boldsymbol\alpha)$ gives
\[
  \nabla W(\boldsymbol\alpha)
  =Dh(\boldsymbol\alpha)^\top\nabla_{\boldsymbol a}\mathcal L(h(\boldsymbol\alpha),\boldsymbol\alpha)
     +\nabla_{\boldsymbol\alpha}\mathcal L(h(\boldsymbol\alpha),\boldsymbol\alpha).
\]
The first term vanishes by the definition of $h$. Since $\nabla W(0)=0$ and $\nabla^2 W(0)=S$, Taylor expansion gives $\nabla W(\boldsymbol\alpha)=S\boldsymbol\alpha+O(\|\boldsymbol\alpha\|^2)$. Changing the steps from $h(\boldsymbol\alpha)$ to $\boldsymbol a$ changes the coefficient gradient by at most a constant times $\|y\|$. Hence the actual flow satisfies
\[
  \frac{d\boldsymbol\alpha}{d\tau}
    =-\kappa\left(S\boldsymbol\alpha
             +O(\|\boldsymbol\alpha\|^2)+O(\|y\|)\right)
    =-\kappa S\boldsymbol\alpha+O(\kappa^3).
\]

This equation explains the interval of length $q/\kappa$. The coefficients have size $O(\kappa)$ and their velocity has size $O(\kappa^2)$, so a time of order $1/\kappa$ allows a change comparable to their size. To follow this change on a fixed interval, put
\[
  s=\kappa(\tau-\tau_0),\qquad
  u_\kappa(s)=\frac{\boldsymbol\alpha(\tau_0+s/\kappa)}{\kappa},
  \qquad 0\le s\le q.
\]
The two factors of $1/\kappa$, one from the normalisation and one from differentiating the time argument, give
\[
  \frac{du_\kappa}{ds}=\frac1{\kappa^2}\frac{d\boldsymbol\alpha}{d\tau}
      =-S u_\kappa+O(\kappa),
  \qquad u_\kappa(0)\longrightarrow\Gamma(\boldsymbol a^0).
\]
Write $\Gamma(\boldsymbol a^0)=\psi(\boldsymbol a^0)v+\chi v_\perp$. Projecting the differential equation onto the two eigenvectors gives
\[
  \frac{d}{ds}(v^\top u_\kappa)=\mu\,v^\top u_\kappa+O(\kappa),
  \qquad
  \frac{d}{ds}(v_\perp^\top u_\kappa)=-\nu\,v_\perp^\top u_\kappa+O(\kappa).
\]
The integrating factors $e^{-\mu s}$ and $e^{\nu s}$ are bounded on $[0,q]$. Multiplying through and integrating gives
\[
  e^{-\mu q} v^\top u_\kappa(q)-v^\top u_\kappa(0)=O(\kappa),\qquad
  e^{\nu q} v_\perp^\top u_\kappa(q)-v_\perp^\top u_\kappa(0)=O(\kappa).
\]
Substituting the limit of $u_\kappa(0)$ and solving for the two components yields
\[
  v^\top u_\kappa(q)\longrightarrow e^{\mu q}\psi(\boldsymbol a^0),
  \qquad
  v_\perp^\top u_\kappa(q)\longrightarrow e^{-\nu q}\chi.
\]

It remains to evaluate the loss at the actual steps. At fixed $\boldsymbol\alpha$ the linear term in $y$ vanishes because $h(\boldsymbol\alpha)$ minimises the loss in the steps. Taylor expansion first in $y$ and then in $\boldsymbol\alpha$ gives
\[
  \begin{aligned}
    \mathcal L(\boldsymbol a,\boldsymbol\alpha)
      &=W(\boldsymbol\alpha)+O(\|y\|^2)\\
      &=W(0)+\tfrac12\boldsymbol\alpha^\top S\boldsymbol\alpha
           +O(\|\boldsymbol\alpha\|^3)+O(\|y\|^2).
  \end{aligned}
\]
The two remainders are $O(\kappa^3)$ and $O(\kappa^4)$, respectively. At $\tau_\ast=\tau_0+q/\kappa$ we have $\boldsymbol\alpha=\kappa u_\kappa(q)$ and $W(0)=\mathcal L_{\mathrm{LT}}(\boldsymbol a^\ast)$. Dividing the loss difference by $\kappa^2$ therefore gives
\[
  \begin{aligned}
   \frac{\mathcal L(\boldsymbol a(\tau_\ast),\boldsymbol\alpha(\tau_\ast))
         -\mathcal L_{\mathrm{LT}}(\boldsymbol a^\ast)}{\kappa^2}
   &=\tfrac12\left[-\mu\bigl(v^\top u_\kappa(q)\bigr)^2
                   +\nu\bigl(v_\perp^\top u_\kappa(q)\bigr)^2\right]+O(\kappa)\\
   &\longrightarrow \tfrac12\left[-\mu e^{2\mu q}\psi(\boldsymbol a^0)^2
                     +\nu e^{-2\nu q}\chi^2\right].
  \end{aligned}
\]
Since $\psi(\boldsymbol a^0)\ne0$, the negative term grows in magnitude with $q$. The other term decays for $T>2$. For $T=2$ the component along $v_\perp$ need not decay, but $\nu=0$ removes it from the quadratic form. Fix a finite $q$ making the limit negative. The loss difference is then negative for all sufficiently small $\kappa>0$.
\end{proof}

\begin{proof}[Proof of Theorem~\ref{thm:general-start}]
By Proposition~\ref{prop:c5-projection}, almost every pair of scalar centres has distinct entries and satisfies $\psi(\boldsymbol a^0)\ne0$. Fix such a pair. Recall that both models start from $A_j(0)=a_j^0I_d+E_j$, with $\boldsymbol\alpha(0)=0$ for LT-LC, and that
\[
  \varepsilon^2=\|E_0\|_F^2+\|E_1\|_F^2,\qquad
  \ell=\mathcal L_{\mathrm{LT}}(\boldsymbol a^\ast)+\eta,\qquad \eta\ge0.
\]
For LT-LC it suffices to reach the target once. For LT we must rule out every early hit.

Take $\kappa_0>0$ small enough for Proposition~\ref{prop:c5-crossing} to apply and fix $0<\kappa<\kappa_0$. At $\varepsilon=0$ the LT-LC loss at $\tau_\ast$ lies strictly below $\mathcal L_{\mathrm{LT}}(\boldsymbol a^\ast)$. By continuous dependence of the full matrix flow on its initial conditions (Appendix~\ref{app:population-flow}), the change in loss at this fixed time is less than half the gap for all sufficiently small $\varepsilon$, uniformly in the perturbation directions. Hence $\mathcal T_{\mathrm{LT\text{-}LC}}(\ell)\le\tau_\ast$ for all $\eta\ge0$. This bound may depend on $\kappa$ but is independent of $\varepsilon$ and $\eta$.

For LT, first set $\varepsilon=0$. The chosen start cannot be $\boldsymbol a^\ast$, since the LT trajectory from $\boldsymbol a^\ast$ is constant and the coefficient gradient there vanishes, giving $\Gamma(\boldsymbol a^\ast)=0$. Proposition~\ref{prop:c5-lt} therefore gives
\[
  c_0e^{-C\tau}\le
  \mathcal L_{\mathrm{LT}}(\phi_\tau(\boldsymbol a^0))-\mathcal L_{\mathrm{LT}}(\boldsymbol a^\ast)
  \le C_0e^{-c\tau}
\]
with $c_0>0$. The lower bound rules out a finite hit when $\eta=0$. For sufficiently small $\eta>0$ the upper bound guarantees a finite hit, and continuity makes the gap equal to $\eta$ at the first hit. Substitution and taking logarithms give
\[
  \frac1C\log\frac{c_0}{\eta}
  \le\mathcal T_{\mathrm{LT}}(\ell)
  \le\frac1c\log\frac{C_0}{\eta}.
\]
This proves the asserted $\Theta(\log(1/\eta))$ estimate for scalar starts.

Now let $\varepsilon>0$. To bound how much earlier the perturbed LT trajectory could hit the target, we compare the two LT losses at the same time. Write $\bar\theta(\tau)$ for the pair of scalar matrices with steps $\phi_\tau(\boldsymbol a^0)$, and $\theta(\tau)$ for the perturbed pair. Their distance in the product Frobenius norm is $\mathcal D(\tau)=\|\theta(\tau)-\bar\theta(\tau)\|$, with $\mathcal D(0)=\varepsilon$. The reference trajectory together with its limit is compact by Proposition~\ref{prop:c5-lt}. On a fixed closed neighbourhood of radius $r>0$, the loss and its gradient have Lipschitz constants $M_0$ and $B$, respectively. The comparison in \eqref{eq:flow-tube} applies to any two LT solutions in this neighbourhood. Hence until the first time $\tau_r$ that $\mathcal D$ reaches $r$,
\[
  \mathcal D(\tau)\le\varepsilon e^{B\tau},\qquad
  \big|\mathcal L_{\mathrm{LT}}(\theta(\tau))-\mathcal L_{\mathrm{LT}}(\bar\theta(\tau))\big|
  \le M_0\varepsilon e^{B\tau}.
\]
We take $\tau_r=\infty$ if the distance never reaches $r$.

Suppose the target is reached at a finite time $\tau$ before or at $\tau_r$. The reference loss can then exceed the target by at most $M_0\varepsilon e^{B\tau}$. Comparing with its exponential lower bound gives
\[
  c_0e^{-C\tau}
  \le \mathcal L_{\mathrm{LT}}(\bar\theta(\tau))-\mathcal L_{\mathrm{LT}}(\boldsymbol a^\ast)
  \le\eta+M_0\varepsilon e^{B\tau}
  \le(\eta+M_0\varepsilon)e^{B\tau}.
\]
Multiplying by $e^{C\tau}$ and taking logarithms gives
\[
  \tau\ge \frac1{B+C}\log\frac{c_0}{\eta+M_0\varepsilon}.
\]
If the trajectory exits first, the distance estimate at the exit gives
\[
  r=\mathcal D(\tau_r)\le\varepsilon e^{B\tau_r}
  \quad\Longrightarrow\quad
  \tau\ge\tau_r\ge\frac1B\log\frac r\varepsilon.
\]
Since $\eta+M_0\varepsilon\le\max\{1,M_0\}(\eta+\varepsilon)$ and $\varepsilon\le\eta+\varepsilon$, both bounds give $\Omega(\log(1/(\varepsilon+\eta)))$ uniformly over the perturbation directions. If LT never hits the target, its hitting time is infinite. This proves \eqref{eq:general-hitting}.
\end{proof}

\Needspace{9\baselineskip}
\subsection{Learning across input scales}\label{app:scales}

\begin{proof}[Proof of Theorem~\ref{thm:scales}]
\textit{Conditioning on the scale.}
Let $G$ be the unit-scale Gram matrix. Given $c$, the Gram matrix has law $c^2G$ and the independent query has covariance $c^2I_d$. Repeating Appendix~\ref{app:population-average} gives
\[
  \mathcal L_c(\theta)
  =\frac{c^2\omega^2\E_G\|R_T(c^2G)\|_F^2}{2c^2d\omega^2}
  =\frac1{2d}\E_G\!\left[\sum_{i=1}^d r_T(c^2\lambda_i)^2\right],
\]
where only the last equality requires scalar steps. Section~\ref{sec:scales} weights each conditional loss by $c^2/\E_\nu[c^2]$. For $c>0$, any polynomial $q$ satisfying the conditions of Appendix~\ref{app:spectral-representation} still satisfies them after replacing $\lambda$ by $c^2\lambda$. Strict positivity therefore holds at every scale and after averaging. The weighted moment of order $k$ is
\[
  \frac{\E_{c,G}\!\left[c^2\sum_i(c^2\lambda_i)^k\right]}{d\,\E_\nu[c^2]}
  =\frac{\E_\nu[c^{2k+2}]}{\E_\nu[c^2]}\,\frac1d\E_G\!\left[\sum_i\lambda_i^k\right].
\]
It is finite for $0\le k\le4T$, even for unbounded positive scales if $\E_\nu[c^{8T+2}]<\infty$.

\noindent\textit{Gradient flow on the mixture.}
The weighted average preserves the orthogonal invariance of each conditional loss. The moment bound keeps the full matrix loss polynomial, so Appendix~\ref{app:population-flow} gives scalar invariance, global existence and continuous dependence on the initialisation.

In Appendices~\ref{app:first-descent} and~\ref{app:second-descent}, strict positivity again yields strict convexity in the coefficients and two distinct positive optimal steps. The common-step derivative at zero is now $-2T\E_\nu[c^4]/\E_\nu[c^2]<0$. The strict sign in \eqref{eq:equal-alpha-gradient} gives the crossing in Appendix~\ref{app:common-start}. In Appendix~\ref{app:general-start}, the step-gap identity \eqref{eq:step-gap} and Hessian \eqref{eq:alpha-hessian} hold with weighted averages. The positive first moment keeps the polynomial excluding exceptional starts nonzero. Thus the same negative curvature gives a strict crossing for LT-LC, while compactness and local curvature yield the LT lower bounds in \eqref{eq:common-hitting} and \eqref{eq:general-hitting}.
\end{proof}

\Needspace{10\baselineskip}
When the training scales lie in a sufficiently narrow interval, we can strengthen the mixed-loss guarantee of Theorem~\ref{thm:scales}. A single LT-LC iterate improves on scalar LT throughout the interval, even when LT optimises its two steps separately at each scale.

\begin{corollary}[Training on nearby scales]\label{cor:nearby-scales}
\LTstart[11.5pt][9.8pt]{app-nearby-scales}%
Fix $c_0>0$ and initialise $A_j(0)=a_j^0 I_d$ and $\alpha_j(0)=0$ for $j=0,1$. For almost every pair $(a_0^0,a_1^0)$ and each sufficiently small fixed $\kappa>0$, there exist a finite time $\tau_0$ and a radius $0<\delta<c_0$ with the following property. For every distribution $\nu$ supported on $[c_0-\delta,c_0+\delta]$, let $\theta_\nu$ follow LT-LC gradient flow on $\mathcal L_\nu$ from this same initialisation. Then
\[
  \mathcal L_c\bigl(\theta_\nu(\tau_0)\bigr)
    <\min_{a_0,a_1}\mathcal L_c(a_0,a_1,0,0)
    \qquad\text{for every }c\in[c_0-\delta,c_0+\delta].\LTend{app-nearby-scales}
\]
\end{corollary}

\begin{proof}
\textit{A strict gap at the centre scale.}
Let $\theta_{c_0}$ be the LT-LC trajectory trained only at $c_0$. Apply Theorem~\ref{thm:scales} to the distribution that assigns probability one to $c_0$. Its mixed loss equals $\mathcal L_{c_0}$. For almost every initial pair and each sufficiently small fixed $\kappa>0$, the theorem gives a finite time $\tau_0$ at which
\[
  \Delta=\min_{a_0,a_1}\mathcal L_{c_0}(a_0,a_1,0,0)
         -\mathcal L_{c_0}\bigl(\theta_{c_0}(\tau_0)\bigr)>0.
\]
Fix this initialisation, $\kappa$, $\tau_0$ and $\Delta$ before choosing the training distribution $\nu$. We will show that changing the training distribution and the evaluation scale together costs at most half of this gap.

The scalar LT benchmark has the same value at every positive scale. Substituting $c^2\lambda_i$ into \eqref{eq:lt-polynomial} gives
\[
  \mathcal L_c(a_0,a_1,0,0)
  =\frac1{2d}\E_G\!\left[\sum_{i=1}^d
     \bigl((1-c^2a_0\lambda_i)(1-c^2a_1\lambda_i)\bigr)^{2T}\right]
  =\mathcal L_{c_0}\!\left(\frac{c^2}{c_0^2}a_0,\frac{c^2}{c_0^2}a_1,0,0\right).
\]
Thus any optimal pair at $c_0$ gives an optimal pair at $c$ by multiplying both steps by $(c_0/c)^2$. The change of variables is invertible, so minimising over both steps gives
\[
  \min_{a_0,a_1}\mathcal L_c(a_0,a_1,0,0)
  =\min_{a_0,a_1}\mathcal L_{c_0}(a_0,a_1,0,0).
\]

\noindent\textit{How the training distribution changes the gradient flow.}
By Proposition~\ref{prop:scalar-invariance} and the invariance of the mixture established above, we can track both trajectories using $\theta=(\boldsymbol a,\boldsymbol\alpha)$, where $\boldsymbol a=(a_0,a_1)$ and $\boldsymbol\alpha=(\alpha_0,\alpha_1)$. At the same parameter value $\theta$, the velocities for training at scale $c$ and on the mixture are
\[
  F_c(\theta)=
  \begin{bmatrix}
    -d^{-1}\nabla_{\boldsymbol a}\mathcal L_c(\theta)\\
    -\kappa\nabla_{\boldsymbol\alpha}\mathcal L_c(\theta)
  \end{bmatrix},
  \qquad
  F_\nu(\theta)=\frac{\E_{c\sim\nu}[c^2F_c(\theta)]}{\E_{c\sim\nu}[c^2]}.
\]
The second identity follows by differentiating the mixed loss in Section~\ref{sec:scales}. Its weights are independent of $\theta$, and the polynomial loss can be differentiated term by term on a bounded interval of scales.

Choose a closed ball $K$ containing the reference trajectory $\theta_{c_0}([0,\tau_0])$ in its interior. Take $0<\delta\le c_0/2$, so all training scales lie in $[c_0/2,3c_0/2]$. On the product of this fixed interval and $K$, the polynomial $F_c(\theta)$ has a bounded derivative with respect to $c$, say $\|\partial_c F_c(\theta)\|\le M$. The mean value bound gives $\|F_c(\theta)-F_{c_0}(\theta)\|\le M|c-c_0|$. For any $\nu$ supported on $[c_0-\delta,c_0+\delta]$ and any $\theta\in K$,
\[
  \begin{aligned}
    \|F_\nu(\theta)-F_{c_0}(\theta)\|
    &=\left\|\frac{\E_\nu[c^2(F_c(\theta)-F_{c_0}(\theta))]}{\E_\nu[c^2]}\right\|\\
    &\le\frac{\E_\nu[c^2\|F_c(\theta)-F_{c_0}(\theta)\|]}{\E_\nu[c^2]}
    \le\frac{\E_\nu[c^2 M\delta]}{\E_\nu[c^2]}=M\delta.
  \end{aligned}
\]
This bound uses only the width of the interval and holds for every choice of probabilities within it.

\noindent\textit{How far the two trajectories can separate.}
Let $\mathcal D(\tau)=\|\theta_\nu(\tau)-\theta_{c_0}(\tau)\|$. Both runs start at the same parameters, so $\mathcal D(0)=0$. Let $B>0$ be a Lipschitz constant for $F_{c_0}$ on $K$, which exists because its derivative in $\theta$ is bounded there. For $s\le\tau_0$ with $\theta_\nu(s)\in K$, adding and subtracting $F_{c_0}(\theta_\nu(s))$ separates the effects of changing the training distribution and changing the parameters. The triangle inequality gives
\[
  \begin{aligned}
    \|F_\nu(\theta_\nu(s))-F_{c_0}(\theta_{c_0}(s))\|
    &\le \|F_\nu(\theta_\nu(s))-F_{c_0}(\theta_\nu(s))\|\\
    &\quad+\|F_{c_0}(\theta_\nu(s))-F_{c_0}(\theta_{c_0}(s))\|\\
    &\le M\delta+B\mathcal D(s).
  \end{aligned}
\]
Integrating the two flow equations from their common initial point gives
\[
  \mathcal D(\tau)
  =\left\|\int_0^\tau \bigl(F_\nu(\theta_\nu(s))-F_{c_0}(\theta_{c_0}(s))\bigr)\,ds\right\|
  \le M\delta\,\tau+B\int_0^\tau\mathcal D(s)\,ds.
\]
The term $M\delta\,\tau$ accounts for the change in the training distribution over the entire time interval. To apply Gr\"onwall's inequality, set
\[
  H(\tau)=M\delta\,\tau+B\int_0^\tau\mathcal D(s)\,ds.
\]
Since $\mathcal D(\tau)\le H(\tau)$, differentiating $H$ gives $H'(\tau)=M\delta+B\mathcal D(\tau)\le M\delta+BH(\tau)$. Multiplying by $e^{-B\tau}$ and using the product rule yields
\[
  \frac{d}{d\tau}\bigl(e^{-B\tau}H(\tau)\bigr)
  =e^{-B\tau}\bigl(H'(\tau)-BH(\tau)\bigr)
  \le M\delta\,e^{-B\tau}.
\]
Integrating from $0$ to $\tau$, using $H(0)=0$ and multiplying by $e^{B\tau}$ gives
\[
  \mathcal D(\tau)\le H(\tau)
  \le M\delta\,e^{B\tau}\int_0^\tau e^{-Bs}\,ds
  =M\delta\,\frac{e^{B\tau}-1}{B}.
\]
The reference trajectory on $[0,\tau_0]$ is compact and lies inside $K$, so its minimum distance $r$ to the boundary is positive. Choose $\delta$ small enough that $M\delta(e^{B\tau_0}-1)/B<r$. If $\theta_\nu$ first reached the boundary at some $\tau\le\tau_0$, its distance from $\theta_{c_0}(\tau)$ would be at least $r$, contradicting the bound at that time. Thus the estimate holds up to $\tau_0$ for every such $\nu$.

\noindent\textit{Preserving the gap at every evaluation scale.}
On $[c_0/2,3c_0/2]\times K$, the polynomial loss has bounded derivatives. Choose $C>0$ such that
\[
  \|\nabla_\theta\mathcal L_c(\theta)\|\le C,
  \qquad
  |\partial_c\mathcal L_c(\theta)|\le C.
\]
First change the trained parameters while evaluating at $c_0$. Then change the evaluation scale while holding the trained parameters fixed. The two changes in loss satisfy
\[
  \begin{aligned}
    \bigl|\mathcal L_{c_0}(\theta_\nu(\tau_0))-\mathcal L_{c_0}(\theta_{c_0}(\tau_0))\bigr|
      &\le C\mathcal D(\tau_0)\le CM\delta\,\frac{e^{B\tau_0}-1}{B},\\
    \bigl|\mathcal L_c(\theta_\nu(\tau_0))-\mathcal L_{c_0}(\theta_\nu(\tau_0))\bigr|
      &\le C|c-c_0|\le C\delta.
  \end{aligned}
\]
Both upper bounds are proportional to $\delta$ with constants independent of $\nu$ and $c$. Shrink $\delta$ so that each is at most $\Delta/4$. Adding the two bounds and using the equality of the scalar LT minima gives
\[
  \mathcal L_c(\theta_\nu(\tau_0))
    \le\mathcal L_{c_0}(\theta_{c_0}(\tau_0))+\Delta/2
    =\min_{a_0,a_1}\mathcal L_c(a_0,a_1,0,0)-\Delta/2
    <\min_{a_0,a_1}\mathcal L_c(a_0,a_1,0,0).
\]
The same $\delta$ and $\tau_0$ work for every admissible $\nu$. For each $\nu$, the single parameter vector $\theta_\nu(\tau_0)$ satisfies this comparison throughout the interval, including at scales outside the support of $\nu$.
\end{proof}

Panels (b) and (c) of Figure~\ref{fig:scale-comparison} show how the minimum gain changes as the training interval widens.

\Needspace{12\baselineskip}
\subsection{One predictor for every scale}\label{app:scale-extension}

\begin{figure}[!t]
  \centering
  \includegraphics[width=.94\textwidth]{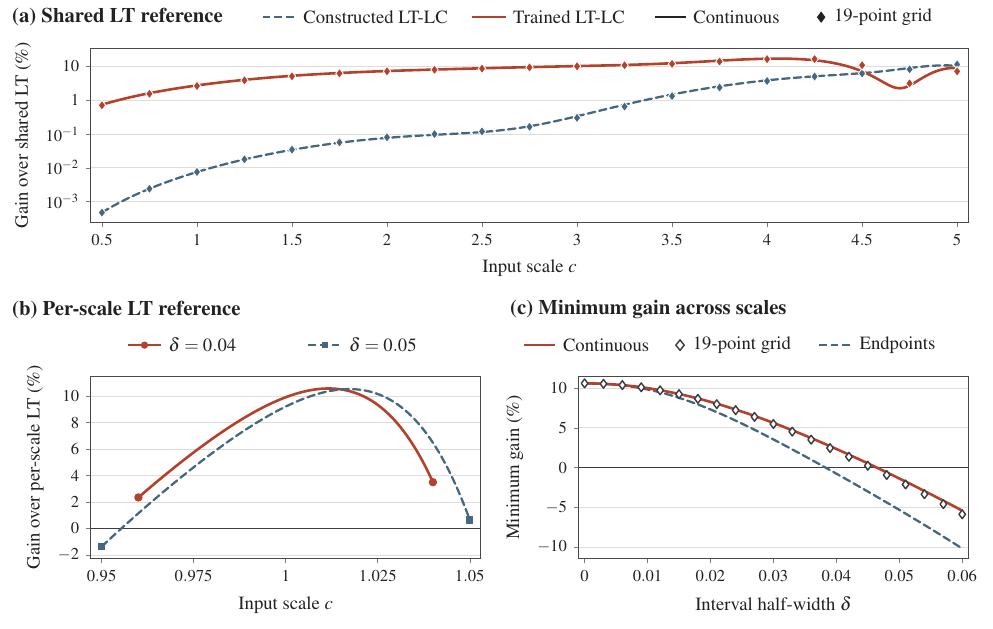}
  \caption{\textbf{Shared and separately optimised LT references.}
  (a) The constructed and trained LT-LC predictors share the same LT reference for each distribution.
  (b) LT optimises its steps separately at each scale, while LT-LC uses one model trained uniformly on $[1-\delta,1+\delta]$ for each $\delta$.
  (c) A positive minimum gain means that the trained predictor beats this stronger reference throughout the interval.}
  \label{fig:scale-comparison}
\end{figure}

We construct one LT-LC predictor that beats the shared scalar LT optimum at every positive scale. Whether gradient flow reaches such a predictor remains open. Figure~\ref{fig:scale-comparison}a compares the construction with a trained model.

\begin{proposition}\label{prop:all-scales}
\LTstart[13pt]{app-all-scales}%
Under the conditions of Theorem~\ref{thm:scales}, a single choice $\widehat\theta$ of scalar steps and loop connection coefficients satisfies $\mathcal L_c(\widehat\theta)<\mathcal L_c(\theta^\ast_\nu)$ for every $c>0$, where $\theta^\ast_\nu$ is the shared scalar LT optimum for the mixture.\LTend{app-all-scales}
\end{proposition}

\begin{proof}
\ifdefined\ispreprint
  \setlength{\abovedisplayskip}{4pt plus 2pt minus 1pt}
  \setlength{\belowdisplayskip}{4pt plus 2pt minus 1pt}
  \setlength{\belowdisplayshortskip}{3pt plus 1pt minus 1pt}
\fi
Fix $\nu$. We use the perturbation from Proposition~\ref{prop:distinct-descent} and bound the higher-order terms relative to the quadratic decrease. This lets us choose the perturbation before specifying the evaluation scale $c$.

\noindent\textit{Constructing the predictor.}
Let $p_\nu(x)=(1-a_0^\ast x)(1-a_1^\ast x)$ for the optimal scalar LT steps on the mixture, which are positive and distinct by Appendix~\ref{app:scales}. Set $(\beta_0,\beta_1)=(v,0)$ in LT-LC. Since $b=v$ and $\beta_0\beta_1=0$, \eqref{eq:two-block-polynomial} gives $r_1=p$ and $r_t=(p-vx)r_{t-1}$ for $t\ge2$. Thus $r_T=p(p-vx)^{T-1}$. To cancel the first-order change, we keep the mean of the $T$ factors equal to $p_\nu(x)$,
\[
  \frac{p(x)+(T-1)(p(x)-vx)}{T}=p_\nu(x)
  \quad\Longrightarrow\quad
  p(x)=p_\nu(x)+\frac{T-1}{T}vx.
\]
Matching coefficients in $p(x)=(1-a_0x)(1-a_1x)$ requires
\[
  a_0+a_1=a_0^\ast+a_1^\ast-\frac{T-1}{T}v,\qquad
  a_0a_1=a_0^\ast a_1^\ast.
\]
Thus the two new steps are the roots of $y^2-(a_0^\ast+a_1^\ast-\frac{T-1}{T}v)y+a_0^\ast a_1^\ast=0$. At $v=0$ its discriminant is $(a_0^\ast-a_1^\ast)^2>0$. For sufficiently small $|v|$ the discriminant, sum and product remain positive, giving two distinct positive steps. Since $\beta_j=a_j\alpha_j$, the parameters $\theta_v=(a_0,a_1,v/a_0,0)$ realise the multiplier
\[
  r_v(x)=\left(p_\nu(x)+\frac{T-1}{T}vx\right)
         \left(p_\nu(x)-\frac{1}{T}vx\right)^{T-1}.
\]

\noindent\textit{The loss change at a fixed scale.}
For $T=2$, we have $r_v(x)=p_\nu(x)^2-v^2x^2/4$. Squaring gives
\[
  \frac{r_v(x)^2-p_\nu(x)^4}{2}
  =-\frac{v^2}{4}x^2p_\nu(x)^2+\frac{v^4}{32}x^4.
\]
For general $T$, the binomial expansion of $r_v(x)$ gives the following coefficients of $vx\,p_\nu(x)^{T-1}$ and $v^2x^2p_\nu(x)^{T-2}$,
\[
  \frac{T-1}{T}-\frac{T-1}{T}=0,\qquad
  \frac{1}{T^2}\left[\binom{T-1}{2}-(T-1)^2\right]=-\frac{T-1}{2T}.
\]
The two quadratic contributions come from the last $T-1$ factors alone and from multiplying their linear term by that of the first factor. In $r_v^2$, the quadratic term pairs with $p_\nu^T$ twice, cancelling the $1/2$ in the loss. Each term of order $k$ contains $k$ factors of $vx$ and $2T-k$ factors of $p_\nu(x)$. Thus for constants $b_k$ depending only on $T$,
\[
  \frac{r_v(x)^2-p_\nu(x)^{2T}}{2}
  =-\frac{T-1}{2T}v^2x^2p_\nu(x)^{2T-2}
   +\sum_{k=3}^{2T} b_k v^kx^kp_\nu(x)^{2T-k}.
\]
At scale $c$, set $x=c^2\lambda_i$ for each eigenvalue of the unit-scale Gram matrix. Averaging as in Appendix~\ref{app:scales} gives
\[
  \begin{aligned}
  H_k(c)&=\frac1d\E_G\!\left[\sum_{i=1}^d
    (c^2\lambda_i)^k p_\nu(c^2\lambda_i)^{2T-k}\right],
  \qquad 2\le k\le 2T,\\
  \mathcal L_c(\theta_v)-\mathcal L_c(\theta^\ast_\nu)
  &=-\frac{T-1}{2T}v^2H_2(c)+\sum_{k=3}^{2T}b_kv^k H_k(c).
  \end{aligned}
\]
For every $c>0$, the polynomial $\lambda\mapsto(c^2\lambda)^2p_\nu(c^2\lambda)^{2T-2}$ is nonnegative because $2T-2$ is even. It is nonzero since $p_\nu(0)=1$. Appendix~\ref{app:spectral-representation} therefore gives $H_2(c)>0$.

\noindent\textit{Choosing one perturbation for all scales.}
At fixed $c$ the negative term dominates for small $|v|$. To compare all scales at once, divide by $v^2H_2(c)>0$ for $v\ne0$,
\[
  \frac{\mathcal L_c(\theta_v)-\mathcal L_c(\theta^\ast_\nu)}{v^2H_2(c)}
  =-\frac{T-1}{2T}+\sum_{k=3}^{2T}b_kv^{k-2}\frac{H_k(c)}{H_2(c)}.
\]
Write $s=c^2$. For $\lambda_i>0$, the lowest power of $s$ in $(s\lambda_i)^kp_\nu(s\lambda_i)^{2T-k}$ is $s^k$ since $p_\nu(0)=1$. The quadratic term of $p_\nu$ gives the highest power $s^{k+2(2T-k)}=s^{4T-k}$. Zero eigenvalues contribute nothing. The corresponding coefficients in $H_k(c)$ are
\[
  \frac1d\E_G\!\left[\sum_i\lambda_i^k\right]
  \quad\text{and}\quad
  (a_0^\ast a_1^\ast)^{2T-k}\frac1d\E_G\!\left[\sum_i\lambda_i^{4T-k}\right].
\]
Both are finite and strictly positive by Appendix~\ref{app:spectral-representation}. For $H_2(c)$, the extreme powers are $s^2$ and $s^{4T-2}$. Thus for $k>2$,
\[
  \frac{H_k(c)}{H_2(c)}=O(s^{k-2})\quad(s\to 0),\qquad
  \frac{H_k(c)}{H_2(c)}=O(s^{(4T-k)-(4T-2)})=O(s^{2-k})\quad(s\to\infty).
\]
The ratio tends to zero at both ends. On the remaining compact interval it is continuous since $H_2(c)>0$, hence bounded. Thus $M_k=\sup_{c>0}|H_k(c)/H_2(c)|<\infty$. For $0<|v|\le1$ and $k\ge3$, we have $|v|^{k-2}\le|v|$, so
\[
  \left|\sum_{k=3}^{2T} b_k v^{k-2}\frac{H_k(c)}{H_2(c)}\right|
  \le |v|\sum_{k=3}^{2T}|b_k|M_k.
\]
Choose one nonzero $v$ small enough to keep both steps positive and the last bound at most $(T-1)/(4T)$. This choice depends on $\nu$ but is independent of $c$. Multiplying back by $v^2H_2(c)>0$ gives
\[
  \mathcal L_c(\theta_v)-\mathcal L_c(\theta^\ast_\nu)
  \le -\frac{T-1}{4T}v^2H_2(c)<0
  \qquad\text{for every }c>0.
\]
Thus $\widehat\theta=\theta_v$ works even at scales outside the support of $\nu$.
\end{proof}

\ifdefined\ispreprint
  \clearpage
\else
  \Needspace{12\baselineskip}
\fi
\subsection{Hidden-state norm bounds across loops}\label{app:state-norms}

Figure~\ref{fig:language-diagnostics}b shows that the hidden-state RMS grows in LT but stays relatively stable in LT-LC. We first prove Theorem~\ref{thm:state-norms}, then study how alignment and the stability of cached updates affect the two models.

\subsubsection{Norm bounds for LT and LT-LC}\label{app:state-bounds}

Fix the input and parameters of the pre-norm Transformer in Section~\ref{sec:lc-blocks}. For any stack of $D\ge1$ layers, we vary the loop count $T$, pass the state directly between loops, and measure it before the final normalisation. For $n$ tokens of width $d$, write
\[
  \langle H,K\rangle=\frac{\operatorname{tr}(H^\top K)}{nd},
  \qquad \|H\|=\sqrt{\langle H,H\rangle}=\frac{\|H\|_F}{\sqrt{nd}},
  \qquad H,K\in\R^{n\times d}.
\]
Thus $\|H\|$ is the RMS over all entries. The bounds rescale directly to the Frobenius norm.

\begin{lemma}[Bounded residual updates]\label{lem:bounded-residual}
\LTstart{app-bounded-residual}%
Consider a pre-norm Transformer layer $B_j$ with fixed parameters. Suppose each normalisation has bounded range and each residual sublayer is continuous on the closure of its normalised input range. Then there exists a constant $M_j<\infty$, independent of the input $H$ and the loop count $T$, such that
\[
  \|f_j(H)\|=\|B_j(H)-H\|\le M_j
  \qquad\text{for all } H\in\R^{n\times d}.\LTend{app-bounded-residual}
\]
\end{lemma}

\begin{proof}
For RMSNorm and LayerNorm, take $u=x$ and $u=x-\bar x\mathbf 1$, respectively. For each token $x$ and $\epsilon>0$,
\[
  N(x)=\gamma\odot\frac{u}{\sqrt{\|u\|_2^2/d+\epsilon}}+b,\qquad
  \|N(x)\|_2\le\|\gamma\|_\infty\frac{\|u\|_2}{\sqrt{\|u\|_2^2/d+\epsilon}}+\|b\|_2
  \le\sqrt d\,\|\gamma\|_\infty+\|b\|_2.
\]
For fixed $n$ and $d$, the closure of each normalised input range is closed and bounded in $\R^{n\times d}$, hence compact. Each attention or feed-forward sublayer receives a normalised input, so continuity bounds the norm of its update on this compact set. Write $M_{j\ell}$ for this bound at sublayer $\ell$ of layer $j$.

Each sublayer adds its update to the running state. Subtracting the initial input $H$ from $B_j(H)$ therefore leaves the sum of all $L_j$ updates. By the triangle inequality,
\[
  \|f_j(H)\|=\|B_j(H)-H\|\le\sum_{\ell=1}^{L_j}M_{j\ell}=:M_j<\infty.
\]
The same $M_j$ applies at every visit, even if the unnormalised states grow.
\end{proof}

Layer $j$ passes its update from loop $t$ to $t+1$ with coefficient $\alpha_j^{(t)}$ (Appendix~\ref{app:language-protocol}). For shared coefficients, $\alpha_j^{(t)}=\alpha_j$. The following proposition gives the upper bound in Theorem~\ref{thm:state-norms} together with a lower bound.

\begin{localproposition}[Hidden-state bounds for arbitrary loop coefficients]\label{prop:state-norms}
\LTstart{app-state-norms}%
Let $X_T$ and $Y_T$ denote the LT and LT-LC states after $T\ge1$ loops, starting from $H_{\rm in}$. Write $h=\|H_{\rm in}\|$, $[x]_+=\max\{x,0\}$ and, with the bounds from Lemma~\ref{lem:bounded-residual}, define
\[
 M=\sum_{j=0}^{D-1}M_j,\qquad
 \mathcal B_T=\sum_{t=0}^{T-2}\sum_{j=0}^{D-1}|1+\alpha_j^{(t)}|M_j,\qquad \mathcal B_1=0.
\]
For any real coefficients,
\[
 [h-TM]_+\le\|X_T\|\le h+TM,\qquad
 [h-M-\mathcal B_T]_+\le\|Y_T\|\le h+M+\mathcal B_T.
\]
Each bound holds with the input norm and residual bounds of the corresponding model.\LTend{app-state-norms}
\end{localproposition}

\begin{proof}
Let $U_t$ be the sum of the $D$ updates that LT computes in loop $t$. Lemma~\ref{lem:bounded-residual} gives $\|U_t\|\le M$, so $\|X_T-H_{\rm in}\|=\|\sum_{t=0}^{T-1}U_t\|\le TM$.

In LT-LC, $V_j^{(t)}$ is the update cached after $t$ loops, with $V_j^{(0)}=0$ and $\widetilde H_j^{(0)}=H_j^{(0)}$. In loop $t$, \eqref{eq:lc-tokens} gives
\[
 V_j^{(t+1)}=f_j(\widetilde H_j^{(t)}),\qquad
 H_{j+1}^{(t)}=\widetilde H_j^{(t)}+V_j^{(t+1)},\qquad
 \widetilde H_j^{(t+1)}=H_j^{(t+1)}+\alpha_j^{(t)}V_j^{(t+1)}.
\]
The residual connection adds $V_j^{(t+1)}$ once. If another loop follows, the loop connection adds the same update again with weight $\alpha_j^{(t)}$. Since $H_D^{(t)}=H_0^{(t+1)}$, summing all additions gives
\[
 \begin{aligned}
 Y_T-H_{\rm in}
 &=\sum_{t=0}^{T-1}\sum_j V_j^{(t+1)}
   +\sum_{t=0}^{T-2}\sum_j\alpha_j^{(t)}V_j^{(t+1)}\\
 &=\sum_j V_j^{(T)}
   +\sum_{t=0}^{T-2}\sum_j(1+\alpha_j^{(t)})V_j^{(t+1)}.
 \end{aligned}
\]
Only the last loop's updates retain unit weight regardless of the coefficients. Since $\|V_j^{(t+1)}\|\le M_j$, the two sums on the last line have norms at most $M$ and $\mathcal B_T$, respectively. Thus $\|Y_T-H_{\rm in}\|\le M+\mathcal B_T$.

Writing the final state as the input plus the total change and applying the triangle inequality gives
\[
 \|Y_T\|=\|H_{\rm in}+(Y_T-H_{\rm in})\|
 \le \|H_{\rm in}\|+\|Y_T-H_{\rm in}\|
 \le h+M+\mathcal B_T.
\]
For the lower bound, write the input as the final state minus the same change. The triangle inequality now gives
\[
 h=\|H_{\rm in}\|=\|Y_T-(Y_T-H_{\rm in})\|
 \le \|Y_T\|+\|Y_T-H_{\rm in}\|
 \le \|Y_T\|+M+\mathcal B_T.
\]
Subtracting $M+\mathcal B_T$ from both sides gives $\|Y_T\|\ge h-M-\mathcal B_T$. If this lower bound is negative, the nonnegativity of the norm gives the stronger bound $0$. Combining the two gives
\[
 \|Y_T\|\ge\max\{h-M-\mathcal B_T,0\}=[h-M-\mathcal B_T]_+.
\]
For LT, applying the same argument to $\|X_T-H_{\rm in}\|\le TM$ gives $[h-TM]_+\le\|X_T\|\le h+TM$.
\end{proof}

\paragraph{Effect of the loop coefficients.}
For coefficients shared across loops, $\mathcal B_T=(T-1)\sum_j|1+\alpha_j|M_j$. If every layer uses the same $\alpha$, this simplifies to
\[
 \|Y_T\|\le h+\bigl[1+(T-1)|1+\alpha|\bigr]M.
\]
At $\alpha=0$ we recover the LT bound. To isolate the effect of the coefficients, we now compare the two upper bounds using the same $h$ and the same bounds $M_j$ for both models.

\begin{corollary}[A smaller upper bound]\label{cor:state-smaller}
\LTstart[12.7pt][6.8pt]{app-state-smaller}%
Let $T\ge2$ and $M>0$. If $-2<\alpha_j^{(t)}<0$ for every layer and transition, then $h+M+\mathcal B_T<h+TM$. More generally, it suffices that $\sum_{t=0}^{T-2}|1+\alpha_j^{(t)}|<T-1$ for each layer with $M_j>0$.\LTend{app-state-smaller}
\end{corollary}

\begin{proof}
The interval $(-2,0)$ is precisely where $|1+\alpha_j^{(t)}|<1$. Summing over transitions gives the more general condition. Multiplying each layer's inequality by $M_j$ and summing over the layers with $M_j>0$ gives $\mathcal B_T<(T-1)M$.
\end{proof}

In Figure~\ref{fig:language-diagnostics}a, $47$ of the $70$ learned coefficients lie in $[-1.1,-0.9]$, so each corresponding update retains at most $0.1$ of its original weight in magnitude. Two coefficients are positive. Even so, using the values rounded to two decimal places, the largest sum of $|1+\alpha_j^{(t)}|$ over the seven transitions is $3.98$ at layer $j=4$. Hence $\mathcal B_8\le3.98M$, giving an upper bound of $h+4.98M$ compared with $h+8M$ for LT. Ordering the actual norms requires information about the update directions.

\begin{corollary}[Exact replacement and uniform boundedness]\label{cor:state-replacement}
\LTstart[10.5pt][7.2pt]{app-state-replacement}%
For fixed $h$ and $M_j$, the smallest LT-LC upper bound in Proposition~\ref{prop:state-norms} is $h+M$. Exact replacement, $\alpha_j^{(t)}=-1$, attains it for every $T$ and gives
\[
 Y_T=H_{\rm in}+\sum_j V_j^{(T)},\qquad [h-M]_+\le\|Y_T\|\le h+M.
\]
More generally, $\sup_{T\ge1}\|Y_T\|<\infty$ whenever $\sum_{t\ge0}\sum_j|1+\alpha_j^{(t)}|M_j<\infty$.\LTend{app-state-replacement}
\end{corollary}

\begin{proof}
All terms of $\mathcal B_T$ are nonnegative. For $T\ge2$ they vanish exactly when $\alpha_j^{(t)}=-1$ at every transition with $M_j>0$. In the expansion of $Y_T$, each earlier update then cancels with its weighted copy, leaving only the latest update per layer. For the final claim, the infinite sum bounds every partial sum $\mathcal B_T$.
\end{proof}

Exact replacement also bounds intermediate states. At entry to layer $j$ in loop $t$, each earlier layer $i<j$ has already replaced its update. The others still contribute their previous updates. Starting from $Y_t$ gives
\[
 H_j^{(t)}
 =H_{\rm in}+\sum_i V_i^{(t)}+\sum_{i<j}(V_i^{(t+1)}-V_i^{(t)})
 =H_{\rm in}+\sum_{i<j}V_i^{(t+1)}+\sum_{i\ge j}V_i^{(t)}.
\]
Thus $\|H_j^{(t)}-H_{\rm in}\|\le M$. Removing $V_j^{(t)}$ gives $\|\widetilde H_j^{(t)}-H_{\rm in}\|\le M-M_j$.

For example, if $|1+\alpha_j^{(t)}|\le 2^{-(t+1)}$ for all $j,t$, then $\mathcal B_T\le M\sum_{t\ge0}2^{-(t+1)}=M$. Thus $\|Y_T\|\le h+2M$ for every $T$, even if no coefficient ever equals $-1$.

A small fixed deviation from $-1$ can still allow linear growth. Take a unit vector $e$, $H_{\rm in}=he$ and one layer with $f_j(H)=M_je$, $M_j>0$. Let all other layers be identities. With a fixed $\alpha_j\ne-1$,
\[
 \|Y_T\|=\big|h+M_j+(T-1)(1+\alpha_j)M_j\big|=\Theta(T).
\]
Thus, for shared coefficients, a uniform bound over all admissible maps requires $\alpha_j=-1$ at each layer with $M_j>0$.

\subsubsection{Growth of the LT norm under aligned updates}\label{app:state-growth}

The LT upper bound in Proposition~\ref{prop:state-norms} grows linearly with $T$. Whether the norm itself grows depends on how much the updates cancel. For $T\ge2$, let
\[
 E_T=\frac1T\sum_{t=0}^{T-1}\|U_t\|^2,\qquad
 C_T=\frac{2}{T(T-1)}\sum_{0\le r<t<T}\langle U_r,U_t\rangle .
\]
Here $E_T$ is the mean squared norm of a complete loop update $U_t=X_{t+1}-X_t$. The mean inner product $C_T$ measures how much these updates reinforce or cancel one another across all pairs of loops.

\begin{localproposition}[Growth from aligned loop updates]\label{prop:state-growth}
\LTstart[10.5pt][7.2pt]{app-state-growth}%
For $T\ge2$,
\[
 \|X_T\|\ge \bigl[\sqrt{TE_T+T(T-1)C_T}-h\bigr]_+.
\]
If $E_T\ge s^2$ and $C_T\ge\rho s^2$ for $s>0$ and $\rho\ge0$, then
\[
 \|X_T\|\ge\bigl[s\sqrt{T[1+(T-1)\rho]}-h\bigr]_+.\LTend{app-state-growth}
\]
\end{localproposition}

\begin{proof}
Expanding the square and collecting the diagonal and off-diagonal terms gives
\[
 \|X_T-H_{\rm in}\|^2
 =\left\|\sum_{t=0}^{T-1}U_t\right\|^2
 =\sum_{t=0}^{T-1}\|U_t\|^2+2\sum_{0\le r<t<T}\langle U_r,U_t\rangle
 =TE_T+T(T-1)C_T.
\]
Since $\|X_T-H_{\rm in}\|\le\|X_T\|+h$, taking square roots and subtracting $h$ gives the first bound after using $\|X_T\|\ge0$.

Since $T$ and $T(T-1)$ are positive, substituting the lower bounds on $E_T$ and $C_T$ gives
\[
 \begin{aligned}
 \|X_T-H_{\rm in}\|^2
 &=TE_T+T(T-1)C_T\\
 &\ge Ts^2+T(T-1)\rho s^2\\
 &=Ts^2\bigl[1+(T-1)\rho\bigr].
 \end{aligned}
\]
Since $s>0$, taking square roots and applying the same triangle inequality gives
\[
 \|X_T\|\ge\|X_T-H_{\rm in}\|-h\ge s\sqrt{T[1+(T-1)\rho]}-h.
\]
Taking the maximum of this lower bound and zero gives the claimed positive part.
\end{proof}

If $\langle H_{\rm in},\sum_t U_t\rangle\ge0$, expanding $\|X_T\|^2$ directly gives the stronger bound $\|X_T\|\ge\sqrt{h^2+TE_T+T(T-1)C_T}$.

\begin{figure}[!t]
  \centering
  \includegraphics[width=.97\linewidth]{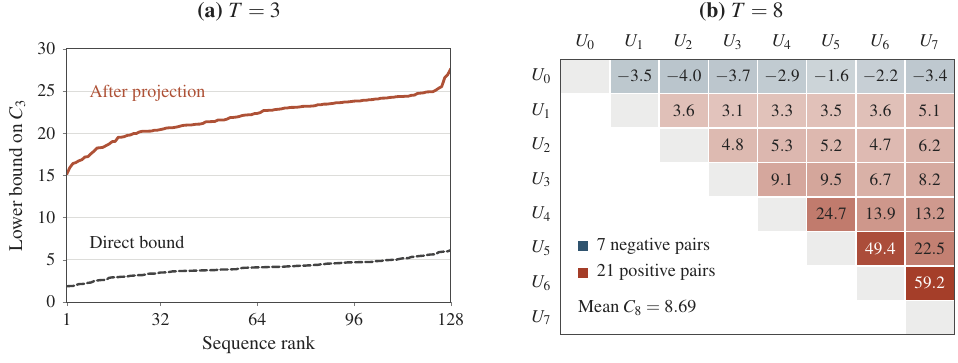}
  \caption{\textbf{Alignment of loop updates in the LT baselines of Section~\ref{sec:experiment-language}.}
  (a) Lower bounds on $C_3$ for 128 validation sequences, sorted independently for each bound. We apply Cauchy--Schwarz directly to $U_0,U_2$ (dashed) or to their components orthogonal to $U_1$ (solid).
  (b) Each cell shows $\langle U_i,U_j\rangle$ averaged over four validation sequences. We show each pair once.}
  \label{fig:loop-alignment}
\end{figure}

\paragraph{Alignment in trained LTs.}
For any sequence, the change in RMS gives $|\|X_{t+1}\|-\|X_t\||\le\|U_t\|$, but the norms alone do not determine the sign of $C_T$. We therefore measure alignment across passes through the $D=10$ shared layers. Cosine similarities can vary in sign \citep[Section~4.3]{wang2026loopmup}, and $C_T$ weights each cosine by both update norms.

Figure~\ref{fig:loop-alignment}a uses the training setup of the unscaled LT baseline in the residual scaling experiment ($T=3$, Figure~\ref{fig:language-diagnostics}c, Appendix~\ref{app:language-scaling}). The update norms and adjacent inner products are known, leaving only the last term to bound in
\[
 3C_3=\langle U_0,U_1\rangle+\langle U_1,U_2\rangle+\langle U_0,U_2\rangle.
\]
The dashed curve uses $\langle U_0,U_2\rangle\ge-\|U_0\|\|U_2\|$, giving $C_3>1.86$ on every sequence. The solid curve uses the known projections of $U_0$ and $U_2$ onto $U_1$. Write $e=U_1/\|U_1\|$ and $U_i=b_i e+W_i$ for $i\in\{0,2\}$, where $b_i=\langle U_i,e\rangle$ and $W_i\perp e$. Applying Cauchy--Schwarz only to the orthogonal components gives
\[
 \langle U_0,U_2\rangle
 =b_0b_2+\langle W_0,W_2\rangle
 \ge b_0b_2-\sqrt{(\|U_0\|^2-b_0^2)(\|U_2\|^2-b_2^2)}.
\]
This improves the lower bound to $C_3>15.15$ on every sequence. We also find $E_3>58.60$ throughout.

Figure~\ref{fig:loop-alignment}b uses the $T=8$ LT baseline from the main language modelling experiment (Figure~\ref{fig:language-training}c, Appendix~\ref{app:language-protocol}). The seven negative inner products involving $U_0$ (blue first row) are outweighed by the $21$ positive ones, especially those in the final loops. Across sequences, $C_8$ ranges from $7.92$ to $9.74$ (mean $8.69$) and $E_8>50.59$.

Both experiments support the two conditions in Proposition~\ref{prop:state-growth}. On every tested sequence, the updates retain substantial magnitude ($E_T>50$) and reinforce one another on average ($C_T>7.9$). At $T=8$, the alignment term $56C_8$ accounts for over half of $\|X_8-H_{\rm in}\|^2=8E_8+56C_8$, helping explain the RMS growth in Figure~\ref{fig:language-diagnostics}b.

\paragraph{Conditions for linear growth.}
Dividing the identity in the proof of Proposition~\ref{prop:state-growth} by $T^2$ gives
\[
 \left\|\frac1T\sum_{t=0}^{T-1} U_t\right\|^2
 =\frac{E_T}{T}+\frac{T-1}{T}C_T.
\]
Since $\|U_t\|\le M$, we have $E_T/T\le M^2/T\to0$. Thus a uniform positive lower bound on $C_T$ for large $T$ is equivalent to the mean update having norm bounded away from zero. Pre-normalisation alone gives no such guarantee.

If the conditions of Proposition~\ref{prop:state-growth} hold for all sufficiently large $T$ with fixed $s>0$, then $\rho=0$ gives $\|X_T\|=\Omega(\sqrt T)$. For fixed $\rho>0$, combining the lower bound with Proposition~\ref{prop:state-norms} gives $\|X_T\|=\Theta(T)$.

Two geometric conditions suffice individually for linear growth. First, $\|U_t\|\ge s$ and pairwise cosine similarities at least $\rho>0$ imply $\langle U_r,U_t\rangle\ge\rho s^2$ for $r\ne t$. Second, if a unit vector $e$ satisfies $\langle e,U_t\rangle\ge\gamma>0$ at every loop, then
\[
 \|X_T\|\ge\langle e,X_T\rangle=\langle e,H_{\rm in}\rangle+\sum_{t=0}^{T-1}\langle e,U_t\rangle
 \ge\langle e,H_{\rm in}\rangle+T\gamma .
\]

\subsubsection{Stability of LT-LC across loops}\label{app:state-stability}

At fixed $T$, let $h_X,h_Y$ be the input norms and use the LT-LC residual bounds for $M_Y$ and $\mathcal B_T$. Comparing the LT lower bound in Proposition~\ref{prop:state-growth} with the LT-LC upper bound in Proposition~\ref{prop:state-norms} gives
\[
 s\sqrt{T[1+(T-1)\rho]}>h_X+h_Y+M_Y+\mathcal B_T
 \quad\Longrightarrow\quad \|X_T\|>\|Y_T\|.
\]
This comparison uses the conditions on $E_T$ and $C_T$ only at the specified $T$. Under exact replacement, $\mathcal B_T=0$.

\paragraph{Change between two loop counts.}
For $1\le b\le T$, compare the LT-LC states after $b$ and $T$ loops of the same run. When we subtract their expansions, the historical terms with $t<b-1$ cancel. The terms with $b-1\le t\le T-2$ have total norm at most $\mathcal B_T-\mathcal B_b$. Thus
\[
 V_{b,T}:=\sum_j\|V_j^{(T)}-V_j^{(b)}\|,\qquad
 \big|\|Y_T\|-\|Y_b\|\big|\le\|Y_T-Y_b\|\le V_{b,T}+\mathcal B_T-\mathcal B_b.
\]
Under exact replacement this gives $[\|Y_b\|-V_{b,T}]_+\le\|Y_T\|\le\|Y_b\|+V_{b,T}$. In particular, if $V_{1,T}\le r<\|Y_1\|$ for all $T$, then $\|Y_T\|\ge\|Y_1\|-r>0$ uniformly.

We can also compare the two models using only the updates after loop count $b$. Let $p_t=\langle X_t,U_t\rangle/\|X_t\|$ if $X_t\ne0$ and $p_t=0$ otherwise. Projecting $X_{t+1}=X_t+U_t$ onto $X_t/\|X_t\|$ gives $\|X_{t+1}\|\ge\|X_t\|+p_t$, which also holds at $X_t=0$. Summing over $t$ and subtracting the upper bound on $\|Y_T\|$ gives
\[
 \|X_T\|-\|Y_T\|\ge\|X_b\|-\|Y_b\|+\sum_{t=b}^{T-1}p_t-V_{b,T}-(\mathcal B_T-\mathcal B_b).
\]

\paragraph{Stabilisation of cached updates.}
The lower bound in Proposition~\ref{prop:state-norms} can vanish. Under exact replacement we can sharpen it using the largest change in any layer's cache during the last loop, $\Delta_T=\max_j\|V_j^{(T)}-V_j^{(T-1)}\|$.

\begin{localproposition}[A positive lower bound when the caches stabilise]\label{prop:state-lower}
\LTstart[10.5pt][12pt]{app-state-lower}%
Under exact replacement, suppose $\|f_j(H)\|\le L\|H\|$ at the adjusted input to each layer in the last loop, with $0\le L<1$. Then
\[
 \|Y_T\|\ge
 \frac{\bigl[(1-L)h-\tfrac12 LD(D-1)\Delta_T\bigr]_+}{1+(D-1)L}.
\]
If the same $L$ works for every loop, $h>0$ and $\Delta_T\to0$, then
\[
 \liminf_{T\to\infty}\|Y_T\|\ge\frac{(1-L)h}{1+(D-1)L}>0.\LTend{app-state-lower}
\]
\end{localproposition}

\begin{proof}
After layer $j$ adds $V_j^{(T)}$ to its adjusted input, each later layer $i>j$ changes the state by $V_i^{(T)}-V_i^{(T-1)}$. Undoing these changes recovers the input at which the new residual was evaluated,
\[
 \widetilde H_j^{(T-1)}=Y_T-V_j^{(T)}-\sum_{i>j}(V_i^{(T)}-V_i^{(T-1)}).
\]
There are $D-1-j$ later layers. Taking norms and using the relative bound gives
\[
 \|V_j^{(T)}\|=\|f_j(\widetilde H_j^{(T-1)})\|
 \le L\bigl(\|Y_T\|+\|V_j^{(T)}\|+(D-1-j)\Delta_T\bigr).
\]
Move $L\|V_j^{(T)}\|$ to the left and sum over $j$. Since $\sum_{j=0}^{D-1}(D-1-j)=D(D-1)/2$, we obtain
\[
 (1-L)\sum_j\|V_j^{(T)}\|
 \le LD\|Y_T\|+\tfrac12 LD(D-1)\Delta_T.
\]
Now $H_{\rm in}=Y_T-\sum_j V_j^{(T)}$, so $h\le\|Y_T\|+\sum_j\|V_j^{(T)}\|$. Multiplying by $1-L$ and using the preceding estimate yields
\[
 (1-L)h\le[1+(D-1)L]\|Y_T\|+\tfrac12 LD(D-1)\Delta_T.
\]
Rearranging and using $\|Y_T\|\ge0$ proves the finite-depth bound. Taking the lower limit gives the second claim.
\end{proof}

\phantomsection\label{app:update-angles}
\paragraph{Reading the geometry in Figure~\ref{fig:residual-comparison}d.}
We follow both trained models through the last four of their eight loops, starting at the output of loop four. At each layer boundary, we concatenate the hidden states across the same held-out sequences and valid positions (Appendix~\ref{app:language-protocol}) and use the RMS norm. The distance from the centre gives this norm. Circles mark loop boundaries, and the gold band spans the smallest and largest LT-LC radii across all layer boundaries shown.

To draw each path, we place the starting state on a common ray. Given successive states $H$ and $H'$, we turn clockwise through the angle $\theta$ determined by the cosine rule,
\[
 \cos\theta=\frac{\|H\|^2+\|H'\|^2-\|H'-H\|^2}{2\|H\|\|H'\|}.
\]
This unfolding preserves each layer's input norm, output norm and displacement length. The clockwise direction is a drawing convention. Angles between non-adjacent states or between models have no geometric interpretation.

The lower diagram compares two directions within the same trained LT-LC. For each layer and each pair of consecutive loops, we take the layer's cached update $V_j^{(t)}$ as the horizontal reference. The fresh update is $V_j^{(t+1)}$. Relative to the state entering the layer, the net update is
\[
 H_{j+1}^{(t)}-H_j^{(t)}
 = V_j^{(t+1)}+\alpha_j^{(t-1)} V_j^{(t)},\qquad 1\le t<T.
\]
The second term changes only the component parallel to the previous update. A negative coefficient can therefore cancel much of that component while preserving the orthogonal component of the fresh update.

We pool the same sequences and positions as above for each of the ten layers and seven transitions. We measure the fresh and net displacements from $\widetilde H_j^{(t)}$ and $H_j^{(t)}$, respectively, to the common output $H_{j+1}^{(t)}$. To recover the reference direction from the recorded states, we divide $\widetilde H_j^{(t)}-H_j^{(t)}$ by the corresponding learned coefficient, which is nonzero in all $70$ cases. Each faint ray gives one angle to this reference. The purple and gold arrows mark the median angles for the fresh and net updates, respectively. These angles are $37.6^\circ$ and $100.4^\circ$. In $66$ of the $70$ pairs, the net update is closer to orthogonal than the fresh update. This comparison concerns alignment with one earlier update. The change in RMS also depends on the rest of the incoming state.

\paragraph{Summary.}
Pre-normalisation bounds each layer's update, but LT accumulates these updates across loops. When $E_T$ and $C_T$ have uniform positive lower bounds for all sufficiently large $T$, this accumulation gives $\|X_T\|=\Theta(T)$ (Proposition~\ref{prop:state-growth}). Figure~\ref{fig:loop-alignment} shows that the updates reinforce one another at both loop counts tested. In LT-LC, each earlier update contributes with weight $1+\alpha_j^{(t)}$. Exact replacement retains only the latest update from each layer, so $\|Y_T\|\le h+M$ for every $T$ (Proposition~\ref{prop:state-norms}). If the caches stabilise and the relative update bound in Proposition~\ref{prop:state-lower} holds with $h>0$, the norm also stays bounded away from zero, giving $\|Y_T\|=\Theta(1)$. These results help explain the different RMS profiles in Figure~\ref{fig:language-diagnostics}b.

\clearpage
\section{Linear Regression with Noisy Context Labels}\label{app:noisy}

Reusing an update also reuses its noise. We show when this reverses the initial direction in Proposition~\ref{prop:equal-descent}.

\subsection{When the first update changes sign}\label{app:noise-direction}

We keep the query label clean and draw $\xi\sim\N(0,\sigma^2 I_n)$ as in Appendix~\ref{app:task-distributions}. Write $\delta=\sigma^2/(n\omega^2)$ for the effective noise level. Draw $G$ and choose one of its $d$ eigenvalues $\lambda$ uniformly, counting multiplicities. Then $\E_\lambda[q(\lambda)]=d^{-1}\E_G[\sum_i q(\lambda_i)]$.

For scalar steps, $L_T(G)$ in Proposition~\ref{prop:linearity} is a polynomial in $G$ by \eqref{eq:lc-coefficients}. Since $R_T(G)=I_d-L_T(G)G$, the eigenvalue of $L_T(G)$ at $\lambda>0$ is $(1-r_T(\lambda))/\lambda$. Each such direction contributes $\lambda[(1-r_T(\lambda))/\lambda]^2$ to the trace in \eqref{eq:population-noisy}. Thus
\begin{equation}\label{eq:noisy-risk}
  \mathcal L_\delta
  =\frac12\E_\lambda[r_T(\lambda)^2]
  +\frac{\delta}{2}\E_\lambda\!\left[\frac{(1-r_T(\lambda))^2}{\lambda}\right].
\end{equation}
Since $r_T$ is a polynomial with $r_T(0)=1$, the noise term extends continuously to zero at $\lambda=0$. For $\lambda>0$, reducing $r_T$ from $1$ towards $0$ lowers the signal error but raises the noise cost. Their sum is minimal at $r_T(\lambda)=\delta/(\lambda+\delta)$.

\begin{proposition}[Noise reverses the first update]\label{prop:noisy-direction}
\LTstart{app-noisy-direction}%
Fix $n,d\ge1$, $T\ge2$ and $\delta\ge0$. Let $a$ minimise $\mathcal L_{\delta,\mathrm{LT}}(u,u)$. Set
\[
 J_\delta=\E_\lambda\!\left[\lambda\big((\lambda+\delta)(1-a\lambda)^{2T}-\delta\big)(1-a\lambda)^{2T-2}\right].
\]
Then $a>0$. At $(a_0,a_1,\alpha_0,\alpha_1)=(a,a,0,0)$, the coefficient derivatives and the effect of splitting the LT steps satisfy
\begin{align}
 \partial_{\alpha_j}\mathcal L_{\delta,\mathrm{LT\text{-}LC}}
 &=-(T-1)a^2J_\delta,\qquad j=0,1,\label{eq:noisy-direction}\\
 \mathcal L_{\delta,\mathrm{LT}}(a-\Delta,a+\Delta)-\mathcal L_{\delta,\mathrm{LT}}(a,a)
 &=-T J_\delta\Delta^2+O(\Delta^4).\label{eq:noisy-split}
\end{align}
For every such minimiser, $J_\delta>0$ at sufficiently low noise and $J_\delta<0$ at sufficiently high noise. Under \eqref{eq:training-flow} both coefficients initially increase at low noise and decrease at high noise.\LTend{app-noisy-direction}
\end{proposition}

\begin{proof}
The signal term tends to infinity as $|u|\to\infty$, so a minimiser exists. Negative steps give loss above $1/2$, while the loss at zero is $1/2$ with derivative $-2T$. Hence every minimiser is positive.

At $r_T=(1-a\lambda)^{2T}$, let $F=(\lambda+\delta)(1-a\lambda)^{2T}-\delta$. For $\lambda>0$, the derivative of the integrand in \eqref{eq:noisy-risk} with respect to $r_T$ is $r_T-\delta(1-r_T)/\lambda=F/\lambda$. Thus $\partial_\gamma\mathcal L_\delta=\E_\lambda[(F/\lambda)\partial_\gamma r_T]$, with zero contribution at $\lambda=0$ since $r_T(0)=1$ for all parameters. As $\partial_a r_T=-2T\lambda(1-a\lambda)^{2T-1}$, stationarity gives $\E_\lambda[F(1-a\lambda)^{2T-1}]=0$. By \eqref{eq:lc-derivatives} and $1=(1-a\lambda)+a\lambda$,
\[
 \partial_{\alpha_j}\mathcal L_{\delta,\mathrm{LT\text{-}LC}}
 =-(T-1)a\,\E_\lambda[F(1-a\lambda)^{2T-2}]
 =-(T-1)a\big(\E_\lambda[F(1-a\lambda)^{2T-1}]+aJ_\delta\big).
\]
This proves \eqref{eq:noisy-direction}. For the split pair, the binomial theorem gives
\[
 \big((1-a\lambda)^2-\Delta^2\lambda^2\big)^T
 =(1-a\lambda)^{2T}-T\Delta^2\lambda^2(1-a\lambda)^{2T-2}+O(\Delta^4).
\]
Taking $\gamma=\Delta^2$ in the same derivative gives $-T\E_\lambda[\lambda F(1-a\lambda)^{2T-2}]=-TJ_\delta$ at $\gamma=0$, proving \eqref{eq:noisy-split}.

The signal term is at most $1/2$, so $a$ stays bounded. As $\delta\to0$, every limit point minimises the noiseless loss, giving $J_\delta\to C>0$ by Proposition~\ref{prop:equal-descent}. As $\delta\to\infty$, the expectation multiplying $\delta/2$ in \eqref{eq:noisy-risk} tends to zero. It vanishes only at $a=0$ by Appendix~\ref{app:spectral-representation}, so $a\to0$.

Write $m_i=\E_\lambda[\lambda^i]$, so $m_1=1$. Stationarity gives $\E_\lambda[\lambda(1-a\lambda)^{4T-1}]=\delta\,\E_\lambda[(1-a\lambda)^{2T-1}-(1-a\lambda)^{4T-1}]$. Expanding at zero gives $1+O(a)=\delta(2Ta+O(a^2))$, hence $\delta a=1/(2T)+O(a)$. By the binomial theorem,
\[
 F=(1-2T\delta a)\lambda+\left(\tbinom{2T}{2}\delta a^2-2Ta\right)\lambda^2+O(a^2)
  =(1-2T\delta a)\lambda-\tfrac{2T+1}{2}a\lambda^2+O(a^2).
\]
All remainders hold coefficientwise, and all moments are finite. Since $F=O(a)$, stationarity gives $0=\E_\lambda[F]+O(a^2)$, so $1-2T\delta a=\tfrac{2T+1}{2}a m_2+O(a^2)$. Hence
\[
 J_\delta=\E_\lambda[\lambda F]+O(a^2)
  =-\tfrac{2T+1}{2}a(m_3-m_2^2)+O(a^2)<0
\]
for sufficiently large $\delta$, since $m_3-m_2^2=\E_\lambda[\lambda(\lambda-m_2)^2]>0$ by Appendix~\ref{app:spectral-representation}.
\end{proof}

\clearpage
\begin{figure}[!t]
  \centering
  \includegraphics[width=.80\linewidth]{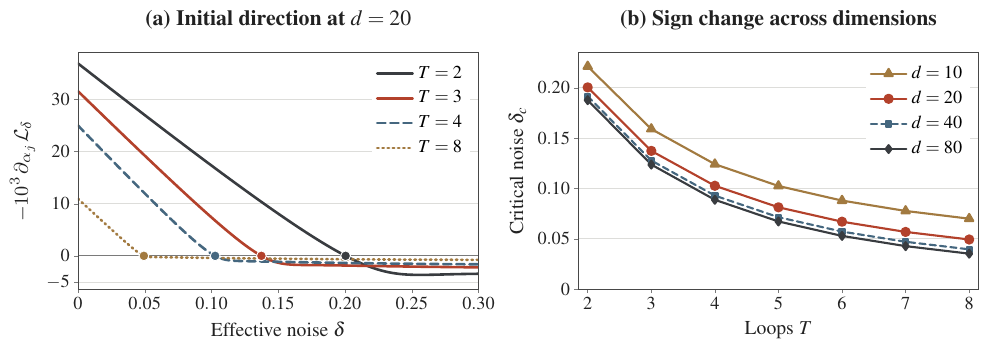}
  \caption{\textbf{Effect of label noise on the first update.} (a) Negative loss derivative for $n=40$, $d=20$. (b) We estimate where $J_\delta$ changes sign by bisection on $[0,0.3]$ for $n=2d$, $d\in\{10,20,40,80\}$ and $T=2,\ldots,8$.}
  \label{fig:noisy-directions}
\end{figure}

For each $T$ and $\delta$, we evaluate \eqref{eq:noisy-direction} at the optimal common LT step with $\alpha_0=\alpha_1=0$. In Figure~\ref{fig:noisy-directions}a, the estimated crossing $\delta_c$ falls from $0.200$ at $T=2$ to $0.049$ at $T=8$. At fixed noise $\delta=0.1$, the first update therefore increases both coefficients at $T=2$ and decreases them at $T=8$. Figure~\ref{fig:noisy-directions}b shows that $\delta_c$ decreases with $T$ at every dimension tested.

\subsection{Training time near the best common step}\label{app:noisy-times}

For $J_\delta>0$, symmetry prevents LT from splitting equal steps as in \eqref{eq:noisy-split}. LT-LC can still lower the loss via \eqref{eq:noisy-direction}.

\begin{theorem}[Hitting times with noisy labels]\label{thm:noisy-times}
\LTstart[10.5pt][11pt]{app-noisy-times}%
Let $a$ be as in Proposition~\ref{prop:noisy-direction} with $J_\delta>0$. Fix $\kappa>0$. Initialise both models at $A_j(0)=aI_d+E_j$ and set $\alpha_j(0)=0$ in LT-LC. Write $\varepsilon^2=\|E_0\|_F^2+\|E_1\|_F^2$. For every fixed target $\ell$ sufficiently close to $\mathcal L_{\delta,\mathrm{LT}}(a,a)$ from below, both models can attain $\ell$ and, as $\varepsilon\to0$,
\[
 \mathcal T_{\mathrm{LT\text{-}LC}}(\ell)=O(1),\qquad
 \mathcal T_{\mathrm{LT}}(\ell)=\Omega\big(\log(1/\varepsilon)\big).
\]
For the scalar perturbation $E_0=-E_1=\varepsilon I_d/\sqrt{2d}$, the LT hitting time satisfies
\begin{equation}\label{eq:noisy-time}
  \mathcal T_{\mathrm{LT}}(\ell)=\frac{d}{TJ_\delta}\log(1/\varepsilon)+O(1).\LTend{app-noisy-times}
\end{equation}
\end{theorem}

\begin{proof}
At $\varepsilon=0$, the two step derivatives coincide by symmetry and sum to zero by optimality. Proposition~\ref{prop:scalar-invariance} then gives zero matrix gradients. LT stays fixed, whereas \eqref{eq:noisy-direction} gives
\[
  \left.\frac{d\mathcal L_{\delta,\mathrm{LT\text{-}LC}}}{d\tau}\right|_{\tau=0}
  =-2\kappa(T-1)^2a^4J_\delta^2<0.
\]
Hence LT-LC crosses each sufficiently close target strictly in finite time. Continuous dependence on the initial matrices preserves this crossing for small $\varepsilon$. LT can represent a predictor below the same target by \eqref{eq:noisy-split}. To reach it, training must first leave a fixed ball about the stationary point. The distance bound \eqref{eq:flow-tube} applies because the noisy loss is polynomial in the parameters. For a ball of radius $r$ and a local Lipschitz constant $B>0$, exit requires $\varepsilon e^{B\tau}\ge r$, giving the lower bound.

For the sharper estimate, differentiating the common loss twice gives
\[
 \left.\frac{d^2}{du^2}\mathcal L_{\delta,\mathrm{LT}}(u,u)\right|_{u=a}
 =(2T)^2\E_\lambda[\lambda(\lambda+\delta)(1-a\lambda)^{4T-2}]+2T(2T-1)J_\delta>0.
\]
Write $a_0=a+u+h$, $a_1=a+u-h$. Initially $u=0$ and $h=\varepsilon/\sqrt{2d}$. Both coordinates follow the negative partial derivatives of the LT loss divided by $2d$. By evenness in $h$, the positive curvature above and \eqref{eq:noisy-split} give, for some $c>0$,
\[
 \frac{du}{d\tau}=-cu+O(u^2+h^2),\qquad
 \frac{d\log h}{d\tau}=\frac{TJ_\delta}{d}+O(|u|+h^2).
\]
\Needspace{9\baselineskip}
Set $b=TJ_\delta/d>0$. In a sufficiently small neighbourhood of $(0,0)$, we have $d\log h/d\tau\ge b/2$, so $h$ increases for $\varepsilon>0$. In the first equation, the $O(u^2)$ term is bounded by $c|u|/2$. Hence $d|u|/d\tau\le -c|u|/2+Ch^2$ almost everywhere. Integrating from $u(0)=0$ and using $h(s)\le h(\tau)$ for $s\le\tau$ gives
\[
 |u(\tau)|\le C\int_0^\tau e^{-c(\tau-s)/2}h(s)^2\,ds\le \frac{2C}{c}h(\tau)^2.
\]
Choose $h_0>0$ small enough that this bound keeps $(u,h)$ in the neighbourhood until $h=h_0$. The lower bound on $d\log h/d\tau$ ensures that $h$ reaches $h_0$ in finite time.

To locate the target, expand the loss about $(a,a)$. The linear term in $u$ vanishes by optimality, and evenness in $h$ rules out odd powers of $h$. By \eqref{eq:noisy-split},
\[
 \mathcal L_{\delta,\mathrm{LT}}(a,a)-\mathcal L_{\delta,\mathrm{LT}}(a+u+h,a+u-h)
 =TJ_\delta h^2+O(u^2+|u|h^2+h^4)=TJ_\delta h^2+O(h^4).
\]
Reducing $h_0$ if necessary, the drop lies between $TJ_\delta h^2/2$ and $3TJ_\delta h^2/2$. Fix $g=\mathcal L_{\delta,\mathrm{LT}}(a,a)-\ell$ with $0<g<TJ_\delta h_0^2/2$. For sufficiently small $\varepsilon$, the initial drop is less than $g$, whereas at $h=h_0$ it exceeds $g$. At the first hitting time $\tau_\ell$, the drop equals $g$, so
\[
 \frac{2g}{3TJ_\delta}\le h(\tau_\ell)^2\le\frac{2g}{TJ_\delta}.
\]
Thus $h(\tau_\ell)$ is bounded above and away from zero independently of $\varepsilon$. Since $|u|=O(h^2)$, the second equation gives $dh/d\tau=h(b+O(h^2))$. We can use $h$ as the integration variable because it increases strictly. Taking the reciprocal gives
\[
 \frac{d\tau}{dh}=\frac{1}{h(b+O(h^2))}=\frac{1}{bh}+O(h).
\]
The integral of the remainder is bounded by a constant times $h_0^2$, independently of $\varepsilon$. Substituting $h(0)=\varepsilon/\sqrt{2d}$ therefore yields
\[
 \mathcal T_{\mathrm{LT}}(\ell)
 =\int_{\varepsilon/\sqrt{2d}}^{h(\tau_\ell)}\left(\frac{1}{bh}+O(h)\right)\,dh
 =\frac{1}{b}\log\frac{h(\tau_\ell)\sqrt{2d}}{\varepsilon}+O(1)
 =\frac{d}{TJ_\delta}\log(1/\varepsilon)+O(1).\qedhere
\]
\end{proof}

\subsection{Best attainable loss at low and high noise}\label{app:noisy-optima}

Theorem~\ref{thm:noisy-times} compares the time each model takes to reach a common target. We now compare the best population losses when both models can optimise their two scalar steps independently. This extends the strict loss comparison in Proposition~\ref{prop:distinct-descent} to sufficiently low and sufficiently high noise.

\begin{proposition}[Strict improvement at low and high noise]\label{prop:noisy-optima}
\LTstart{app-noisy-optima}%
Fix $n,d\ge1$ and $T\ge2$. There exist $0<\delta_-<\delta_+<\infty$, depending on $n,d,T$, such that for every $\delta\in[0,\delta_-)\cup(\delta_+,\infty)$,
\begin{equation}\label{eq:noisy-optima}
  \inf_{a_0,a_1,\alpha_0,\alpha_1\in\R}
      \mathcal L_{\delta,\mathrm{LT\text{-}LC}}
  <\min_{a_0,a_1\in\R}\mathcal L_{\delta,\mathrm{LT}}.
\end{equation}
The parameters may depend on $\delta$. The comparison leaves intermediate noise levels open.\LTend{app-noisy-optima}
\end{proposition}

\begin{proof}
The LT loss attains a minimum at every noise level. Indeed, the signal term in \eqref{eq:noisy-risk} is the noiseless loss, which tends to infinity as $\|(a_0,a_1)\|_2\to\infty$ by Appendix~\ref{app:second-descent}. The noise term is nonnegative and continuous.

At $\delta=0$, Proposition~\ref{prop:distinct-descent} gives a fixed LT-LC predictor whose loss lies strictly below the minimum LT loss. By \eqref{eq:noisy-risk}, its loss is affine in $\delta$ with finite slope. For every fixed pair of LT steps the slope is nonnegative, so the minimum LT loss cannot decrease as $\delta$ increases. Thus the same LT-LC predictor retains a strict advantage for all sufficiently small $\delta\ge0$.

\Needspace{12\baselineskip}
At high noise, Proposition~\ref{prop:noisy-direction} gives $J_\delta<0$ at the best common LT step $a$. By \eqref{eq:noisy-split}, a small split of the two steps raises the loss. To compare with \emph{every} LT pair, we must also rule out a better pair far from $(a,a)$.

Let $u$ be the mean step and $v$ the square of half the gap between the steps,
\[
  u=\frac{a_0+a_1}{2},\qquad v=\frac{(a_0-a_1)^2}{4}.
\]
The steps $u\pm\sqrt v$ realise every $(u,v)\in\R\times[0,\infty)$. Equal steps correspond to $v=0$. In these coordinates,
\[
  p(\lambda)=(1-a_0\lambda)(1-a_1\lambda)
  =(1-u\lambda)^2-v\lambda^2
  =1-2u\lambda+(u^2-v)\lambda^2.
\]
Put $\eta=1/\delta$. Since $r_{\mathrm{LT},T}=p^T$, multiplying \eqref{eq:noisy-risk} by $\eta>0$ leaves the minimisers unchanged and gives
\[
  \Phi_\eta(u,v)=\frac12\E_\lambda\!\left[
      \eta p(\lambda)^{2T}+\frac{(1-p(\lambda)^T)^2}{\lambda}\right].
\]
At any minimiser, $\Phi_\eta(u,v)\le\Phi_\eta(0,0)=\eta/2$. Bounding each nonnegative term separately yields
\[
  \E_\lambda[p(\lambda)^{2T}]\le1,\qquad
  \E_\lambda\!\left[\frac{(1-p(\lambda)^T)^2}{\lambda}\right]\le\eta .
\]
The first bound keeps both steps bounded by Appendix~\ref{app:second-descent}. As $\eta\to0$, the second expectation vanishes at every limit point. By Appendix~\ref{app:spectral-representation}, this forces $p^T\equiv1$, hence $p\equiv1$ since $p(0)=1$. Comparing coefficients gives $u=v=0$. Thus all minimisers approach the origin. The same argument applies to the minimum over $v=0$, since $(0,0)$ is still feasible.

We next show that $\Phi_\eta$ is strictly convex near the origin for small $\eta$. The quotient in its definition is a polynomial because $p(0)=1$, so the Hessian is continuous in $(\eta,u,v)$. Along $(u,v)=(tr,ts)$, the binomial theorem gives
\[
  \begin{aligned}
    p(\lambda)&=1-t\lambda(2r+s\lambda)+t^2r^2\lambda^2,\\
    1-p(\lambda)^T&=Tt\lambda(2r+s\lambda)+O(t^2).
  \end{aligned}
\]
Substituting into $\Phi_0$ gives
\[
  \Phi_0(tr,ts)=\frac{T^2t^2}{2}\E_\lambda[\lambda(2r+s\lambda)^2]+O(t^3).
\]
For every $(r,s)\ne(0,0)$, Appendix~\ref{app:spectral-representation} therefore yields
\[
  \left.\frac{d^2}{dt^2}\Phi_0(tr,ts)\right|_{t=0}
    =T^2\E_\lambda[\lambda(2r+s\lambda)^2]>0.
\]
Thus the Hessian remains positive definite on a fixed ball containing all minimisers and $(a,0)$ for sufficiently small $\eta>0$.

At $(a,0)$, optimality along the common-step line and the substitution $v=\Delta^2$ in \eqref{eq:noisy-split} give, respectively,
\[
  \partial_u\Phi_\eta(a,0)=0,\qquad
  \partial_v\Phi_\eta(a,0)=-\eta T J_\delta>0.
\]
For any global minimiser $(u,v)$, convexity on the segment from $(a,0)$ to $(u,v)$ now gives
\[
  \begin{aligned}
    \Phi_\eta(u,v)-\Phi_\eta(a,0)
    &\ge (u-a)\,\partial_u\Phi_\eta(a,0)+v\,\partial_v\Phi_\eta(a,0)\\
    &=-\eta T J_\delta v\ge0.
  \end{aligned}
\]
Hence $(a,a)$ attains the minimum over both LT steps. Starting there with $\alpha_0=\alpha_1=0$, LT-LC has the same loss. By \eqref{eq:noisy-direction},
\[
  \partial_{\alpha_j}\mathcal L_{\delta,\mathrm{LT\text{-}LC}}=-(T-1)a^2J_\delta>0,\qquad j=0,1.
\]
A small negative change in either coefficient therefore lowers the loss strictly below the LT minimum.
\end{proof}

\clearpage
\begin{figure}[!t]
  \centering
  \includegraphics[width=.98\linewidth]{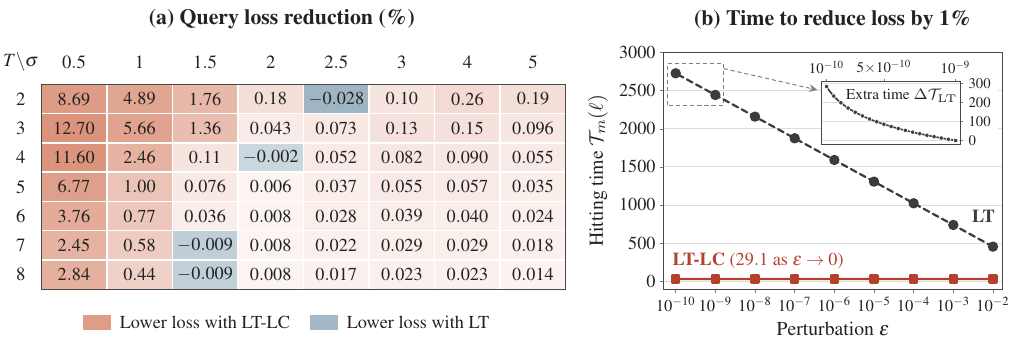}
  \caption{\textbf{Training with noisy context labels} at $n=40$ and $d=20$.
  (a) Relative loss reduction $100(1-\mathcal L_{\delta,\mathrm{LT\text{-}LC}}/\mathcal L_{\delta,\mathrm{LT}})$ at $\tau=3000$. Colour intensity scales separately for gains and losses. (b) Time to reach $99\%$ of the best common LT loss at $T=2$, $\sigma=1$. The linear-scale inset shows extra LT time relative to $\varepsilon=10^{-9}$ (dots) and the logarithmic term $\frac{d}{TJ_\delta}\log(10^{-9}/\varepsilon)$ from \eqref{eq:noisy-time} (curve).}
  \label{fig:noisy-training}
\end{figure}
\begin{table}[!t]
  \centering
  \caption{\textbf{Contributions to the loss reduction at two loops.} The population columns give LT minus LT-LC for the two terms of \eqref{eq:noisy-risk} and their sum. Paired estimates use 200,000 fresh prompts per row. All loss differences are in units of $10^{-3}$. The last two columns report the learned coefficients.}
  \label{tab:noisy-gains}
  \small
  \renewcommand{\arraystretch}{1.08}
  \begin{tabular*}{.96\linewidth}{@{\extracolsep{\fill}}crrrrcrr@{}}
  \toprule
  & \multicolumn{3}{c}{Population} & \multicolumn{2}{c}{Fresh prompts} & \multicolumn{2}{c}{LT-LC} \\
  \cmidrule(lr){2-4}\cmidrule(lr){5-6}\cmidrule(l){7-8}
  $\sigma$ & Signal & Noise & Total & Mean & 95\% interval & $\alpha_0$ & $\alpha_1$ \\
  \midrule
  $0.5$ & $+3.170$ & $-0.275$ & $+2.895$ & $+2.904$ & $[2.815,2.994]$ & $+0.266$ & $+0.118$\\
  $1$   & $+3.071$ & $-0.954$ & $+2.117$ & $+2.133$ & $[2.051,2.216]$ & $+0.247$ & $+0.110$\\
  $1.5$ & $+2.581$ & $-1.526$ & $+1.056$ & $+1.064$ & $[0.998,1.130]$ & $+0.205$ & $+0.093$\\
  $2$   & $+1.124$ & $-0.977$ & $+0.147$ & $+0.141$ & $[0.115,0.167]$ & $+0.118$ & $+0.058$\\
  $2.5$ & $-0.041$ & $+0.010$ & $-0.031$ & $-0.030$ & $[-0.033,-0.026]$ & $+0.039$ & $+0.025$\\
  $3$   & $-1.498$ & $+1.646$ & $+0.148$ & $+0.150$ & $[0.123,0.178]$ & $-0.041$ & $-0.039$\\
  $4$   & $+0.381$ & $+0.134$ & $+0.515$ & $+0.515$ & $[0.502,0.527]$ & $-0.087$ & $-0.083$\\
  $5$   & $+0.706$ & $-0.260$ & $+0.445$ & $+0.443$ & $[0.430,0.456]$ & $-0.083$ & $-0.079$\\
  \bottomrule
  \end{tabular*}
\end{table}

\subsection{Experiments with noisy context labels}\label{app:noisy-experiments}

We use $n=40$, $d=20$ and $\omega^2=1$, so $\delta=\sigma^2/40$. Both models follow population gradient flow \eqref{eq:training-flow} with matched initial steps. LT-LC learns both coefficients from zero at $\kappa=0.01$. We first compare the losses after a fixed training budget and then vary the initialisation to test the time dependence in \eqref{eq:noisy-time}.

For each $T\in\{2,\ldots,8\}$ and $\sigma\in\{0.5,1,1.5,2,2.5,3,4,5\}$, we train both models from $(a_0,a_1)=(0.3,0.1)$ to $\tau=3000$. LT-LC achieves lower loss in 52 of 56 settings (Figure~\ref{fig:noisy-training}a). In the remaining four, its relative loss increase is below $0.03\%$. For $T=2$, Table~\ref{tab:noisy-gains} shows how the source of the gain changes with the noise level. At $\sigma=1$, a reduction in signal error outweighs an increase in sensitivity to noise. At $\sigma=3$, the reduction in noise error outweighs an increase in signal error.

At $T=2,4$ we also freeze the two trained models and evaluate them on the same 200,000 fresh prompts per setting. We divide each difference in squared query errors by $2d$ and report the sample mean plus or minus $1.96$ paired standard errors. All 16 means agree in sign with the population differences. The intervals cover the population differences in 15 of 16 settings, with the exception of $T=4$, $\sigma=2$.

For the hitting-time comparison, we fix $T=2$, $\sigma=1$ and $\ell=0.99\mathcal L_{\delta,\mathrm{LT}}(a,a)$. We perturb the optimal common step as in Theorem~\ref{thm:noisy-times}, taking $\varepsilon=10^{-j}$ for $j=2,\ldots,10$. As $\varepsilon$ decreases, the LT hitting time grows from $453.7$ to $2727.9$, while the LT-LC time stays near $29.1$ (Figure~\ref{fig:noisy-training}b). We repeat the LT experiment at 19 equally spaced perturbations in $[10^{-10},10^{-9}]$. Reducing $\varepsilon$ from $10^{-9}$ to $10^{-10}$ adds $284.27$ units of training time, matching $\frac{d}{TJ_\delta}\log 10$ in \eqref{eq:noisy-time} to two decimal places.

\clearpage
\section{Additional Experimental Results}\label{app:experiments}
The subsection numbers below match the experiments in Section~\ref{sec:experiments}.
\subsection{Additional experiments on linear regression}\label{app:regression-experiments}

\paragraph{Experimental setup.}
Our baseline setting uses $n=40$ labelled examples and one query in $d=20$ dimensions. For each prompt, we draw $w^\ast\sim\N(0,I_d)$, sample the inputs independently from $\N(0,c^2I_d)$ and assign the noiseless labels $x^\top w^\ast$. We use $c=1$ for the local perturbation and baseline training experiments. In the mixed-scale experiments, we draw one $c$ per prompt and apply it to both the context and the query.

Both models repeat $D=2$ restricted linear self-attention layers. Each layer has its own matrix $A_j$, shared across loops. We first measure how prescribed changes to scalar steps $A_j=a_j I_d$ and loop connection coefficients affect the loss. We then train LT and LT-LC from matched initial matrices to test whether population gradient flow \eqref{eq:training-flow} finds lower-loss predictors.

\begin{table}[!t]
\centering
\caption*{\textbf{Linear regression experiments at $n=40$, $d=20$ and $T=2$.}}
\small
\renewcommand{\arraystretch}{1.12}
\begin{tabular*}{\linewidth}{@{\extracolsep{\fill}}llll@{}}
\toprule
Experiment & Reference or initial steps & What varies & Measurement \\
\midrule
Loop connections & Common optimum $(a,a)$ & $(\alpha_0,\alpha_1)\in[-0.1,0.1]^2$ & Loss change at fixed steps \\
Step splitting & Common optimum $(a,a)$ & $\Delta\in[-0.1,0.1]$ & Loss at matched steps \\
Joint perturbation & Distinct optimum $(a_0^\ast,a_1^\ast)$ & $v\in[-0.25,0.25]$ & Loss at matched steps \\
\midrule
Near symmetry & Perturbed $(0.2,0.2)$ & Initial perturbation $\varepsilon$ & Time to a fixed target \\
Near the LT optimum & $(0.3,0.1)$ & Target gap $\eta$ & Time to each target \\
Mixed scales & $(0.3,0.1)$ & Grid or interval $[0.5,5]$ & Gain at $\tau=3000$ \\
\bottomrule
\end{tabular*}
\end{table}

\subsubsection{Local changes in loss}\label{app:experiment-flow}

We test whether loop connections can lower the loss at two LT optima, first when the steps must coincide and then when they can vary independently. We measure the loss after each prescribed perturbation without retraining.

At the best common step $a$, we first ask whether either loop connection alone can reduce the loss below $\mathcal L_{\mathrm{LT}}(a,a)$. We fix $a_0=a_1=a$ and vary $\alpha_0$ and $\alpha_1$ independently over $[-0.1,0.1]$ in increments of $0.0125$. For $T=2$, Proposition~\ref{prop:equal-descent} predicts the same negative slope for both coefficients,
\[
  \left.\partial_{\alpha_j}\mathcal L_{\mathrm{LT\text{-}LC}}\right|_{\alpha_0=\alpha_1=0}
  =-a^2C<0,\qquad j=0,1.
\]

Splitting the common step can itself lower the LT loss. To isolate the effect of loop connections, we give both models the same steps $(a-\Delta,a+\Delta)$ for $\Delta\in[-0.1,0.1]$. For LT, we test the quadratic prediction in \eqref{eq:equal-split},
\[
  \mathcal L_{\mathrm{LT}}(a-\Delta,a+\Delta)-\mathcal L_{\mathrm{LT}}(a,a)
  =-2C\Delta^2+O(\Delta^4).
\]
We then fix $\alpha_0=\alpha_1=0.05$ in LT-LC. At each $\Delta$, the loss difference between the two models measures the contribution of loop connections.

At the best distinct steps $(a_0^\ast,a_1^\ast)$ with $\alpha_0=\alpha_1=0$, all first derivatives vanish. We therefore test whether changing the steps and one loop connection together can lower the loss to second order. For each $v\in[-0.25,0.25]$, both models use the same steps satisfying $p(\lambda)=p_\ast(\lambda)+v\lambda/2$. LT-LC also sets $\alpha_0=v/a_0(v)$ and $\alpha_1=0$. For sufficiently small $|v|$, Proposition~\ref{prop:distinct-descent} predicts a quadratic decrease for either sign of $v$,
\[
  \mathcal L_{\mathrm{LT\text{-}LC}}(v)-\mathcal L_{\mathrm{LT}}(a_0^\ast,a_1^\ast)
  =-\frac K4v^2+O(v^3).
\]

\phantomsection\label{app:experiment-prompts}%
Across all three experiments, we check the predicted slopes and quadratic coefficients against the population loss. We also compare each perturbed predictor with its LT reference on the same $100{,}000$ fresh prompts and report $95\%$ confidence intervals for the paired loss changes.

\begin{table}[!t]
  \centering
  \caption{\textbf{Hitting times from scalar initialisations.} We fix $\varepsilon=10^{-6}$ for the common centre and $\eta=10^{-7}$ for distinct centres. Both models use the same target at each loop count $T$.}
  \label{tab:depth-times}
  \small
  \setlength{\tabcolsep}{0pt}
  \begin{tabular*}{0.82\linewidth}{@{\extracolsep{\fill}}lcrrrr@{}}
    \toprule
    & & & \multicolumn{3}{c}{LT-LC} \\
    \cmidrule(l){4-6}
    Centres & $T$ & LT & $\kappa=0.001$ & $\kappa=0.003$ & $\kappa=0.01$ \\
    \midrule
    $(0.2,0.2)$ & 2 & 1533.7 & 912.2 & 324.0 & 119.8 \\
                & 3 & 2260.5 & 758.6 & 274.8 & 121.5 \\
                & 4 & 3023.5 & 803.1 & 289.5 & 140.6 \\
    \midrule
    $(0.3,0.1)$ & 2 & 1143.4 & 722.8 & 550.3 & 377.9 \\
                & 3 & 1562.6 & 1027.8 & 799.2 & 554.5 \\
                & 4 & 2007.0 & 1400.1 & 1109.7 & 782.3 \\
    \bottomrule
  \end{tabular*}
\end{table}

\subsubsection{Hitting times and matrix perturbations}\label{app:experiment-times}

To test whether training finds the descent directions in Appendix~\ref{app:experiment-flow}, we train LT and LT-LC by population gradient flow \eqref{eq:training-flow} from identical initial matrices across models, with $\alpha_0(0)=\alpha_1(0)=0$ in LT-LC. We compare the times $\mathcal T_m(\ell)$ at which the two models first reach a common target loss $\ell$ (Definition~\ref{def:hitting-time}). The two main experiments use $(n,d,T)=(40,20,2)$, $c=1$ and $\kappa=0.01$.

The first experiment varies how close the initial steps are to each other while holding the target fixed. We choose a target below the best common-step loss but above the best distinct-step loss. Both models can attain this target, but LT must separate its steps to do so. We keep the mean initial step fixed and vary the perturbation size $\varepsilon\in\{10^{-2},10^{-3},\ldots,10^{-9}\}$,
\[
  a_0(0)=0.2+\frac{\varepsilon}{\sqrt{2d}},\qquad
  a_1(0)=0.2-\frac{\varepsilon}{\sqrt{2d}},\qquad
  \ell=0.95\,\mathcal L_{\mathrm{LT}}(a,a).
\]
We restart both models for each $\varepsilon$. For targets sufficiently close to the common-step minimum from below and sufficiently small fixed $\kappa>0$, Theorem~\ref{thm:common-start} predicts
\[
  \mathcal T_{\mathrm{LT}}(\ell)=\Omega\bigl(\log(1/\varepsilon)\bigr),\qquad
  \mathcal T_{\mathrm{LT\text{-}LC}}(\ell)=O(1)
  \qquad (\varepsilon\to0).
\]
We also test $\varepsilon=0$. Here LT cannot reach the target because the steps remain equal. We check whether learning the loop connections lets LT-LC reach the same target while preserving this symmetry.

The second experiment fixes two distinct initial steps with $\varepsilon=0$ and moves the target closer to the scalar LT minimum. We vary only the gap $\eta$ between the target and this minimum, recording the first crossing of each target along a single training trajectory per model,
\[
  (a_0(0),a_1(0))=(0.3,0.1),\qquad
  \ell=\mathcal L_{\mathrm{LT}}(a_0^\ast,a_1^\ast)+\eta,\qquad
  \eta\in\{10^{-2},10^{-3},\ldots,10^{-9}\}.
\]
For almost every pair of scalar initial steps and sufficiently small fixed $\kappa>0$, Theorem~\ref{thm:general-start} predicts
\[
  \mathcal T_{\mathrm{LT}}(\ell)=\Theta\bigl(\log(1/\eta)\bigr),\qquad
  \mathcal T_{\mathrm{LT\text{-}LC}}(\ell)=O(1)
  \qquad (\eta\to0).
\]
We also set $\eta=0$ to test whether LT-LC reaches the scalar LT minimum in finite time. To examine the slowdown of LT in both experiments, we additionally vary $\varepsilon$ or $\eta$ over $19$ equally spaced values in $[10^{-10},10^{-9}]$ and measure the extra training time relative to $10^{-9}$.

To test how the difference in hitting times depends on the loop count and learning rate, we repeat both comparisons for $T\in\{2,3,4\}$ and $\kappa\in\{0.001,0.003,0.01\}$ (Table~\ref{tab:depth-times}). For each $T$, we use the corresponding LT optima to set the targets. We fix $\varepsilon=10^{-6}$ near symmetry and $\eta=10^{-7}$ for distinct steps.

\begin{table}[!t]
  \centering
  \caption{\textbf{Hitting times with unrestricted matrix updates.} Each entry is the median over $16$ perturbation directions at $(n,d,T)=(4,2,2)$. We use a fixed target for the common centre and $\eta=\varepsilon$ for the distinct centres.}
  \label{tab:matrix-times}
  \small
  \renewcommand{\arraystretch}{1.16}
  \setlength{\tabcolsep}{0pt}
  \begin{tabular*}{0.86\linewidth}{@{\extracolsep{\fill}}lccrrrr@{}}
    \toprule
    & & & \multicolumn{2}{c}{Unit scale} & \multicolumn{2}{c}{Mixture} \\
    \cmidrule(lr){4-5}\cmidrule(l){6-7}
    Centres & $\varepsilon$ & $\eta$ & LT & LT-LC & LT & LT-LC \\
    \midrule
    $(0.2,0.2)$ & $10^{-2}$ & --- & 17.17 & 14.19 & 18.31 & 15.33 \\
                & $10^{-5}$ & --- & 40.82 & 17.15 & 42.51 & 18.84 \\
                & $10^{-8}$ & --- & 64.53 & 17.15 & 66.76 & 18.84 \\
    \midrule
    $(0.3,0.1)$ & $10^{-3}$ & $10^{-3}$ & 11.20 & 10.35 & 13.26 & 12.00 \\
                & $10^{-6}$ & $10^{-6}$ & 23.83 & 13.90 & 27.15 & 15.01 \\
                & $10^{-9}$ & $10^{-9}$ & 35.99 & 13.91 & 40.59 & 15.01 \\
    \bottomrule
  \end{tabular*}
\end{table}

\Needspace{9\baselineskip}
We next vary the input scale across prompts to test Theorem~\ref{thm:scales}. With $T=2$ and $\kappa=0.01$, we repeat both experiments, drawing one scale $c$ uniformly from $\{0.5,0.75,1\}$ for each prompt. Each model shares its parameters across all three scales. Although the scales are equally likely, the normalisation in Section~\ref{sec:scales} weights their losses by $c^2$, giving
\[
  \mathcal L_\nu(\theta)
  =\frac{0.5^2\mathcal L_{0.5}(\theta)+0.75^2\mathcal L_{0.75}(\theta)+\mathcal L_1(\theta)}
         {0.5^2+0.75^2+1}.
\]
We set the targets relative to the LT optima for this mixed loss and measure the time each model takes to reach them.

For both the unit scale and the mixture, we check whether the comparison near the scalar LT minimum depends on the initial pair $(0.3,0.1)$. We draw $32$ pairs uniformly from $[0.05,0.55]^2$ and reuse each pair across models and distributions. We set $\eta=10^{-9}$ relative to the scalar LT minimum for each distribution and also test $\eta=0$ for LT-LC.

\phantomsection\label{app:experiment-matrices}%
All initialisations so far keep both matrices scalar throughout training (Proposition~\ref{prop:scalar-invariance}). To test whether the hitting-time comparison persists outside this family, we perturb both initial matrices and train all their entries. We use $(n,d,T)=(4,2,2)$ and $\kappa=0.1$ to keep $d\kappa$ unchanged. Both models start from the same matrices
\[
  A_j(0)=a_j^0 I_d+E_j,\qquad
  \|E_0\|_F^2+\|E_1\|_F^2=\varepsilon^2.
\]
We draw $16$ pairs of Gaussian perturbation matrices and rescale each pair jointly to the prescribed size $\varepsilon$. We reuse these directions across models, centres, perturbation sizes and input distributions.

For each input distribution, we recompute the scalar LT optima at $(n,d)=(4,2)$. The first three rows of Table~\ref{tab:matrix-times} use a common centre. We vary the perturbation size while keeping the target fixed below the best common-step loss,
\[
  (a_0^0,a_1^0)=(0.2,0.2),\qquad
  \ell=0.95\min_u\mathcal L_{\mathrm{LT}}(u,u),\qquad
  \varepsilon\in\{10^{-2},10^{-5},10^{-8}\}.
\]
The last three rows use distinct centres. As the perturbation shrinks, we move the target towards the best loss attainable with two independent scalar steps,
\[
  (a_0^0,a_1^0)=(0.3,0.1),\qquad
  \ell=\min_{a_0,a_1}\mathcal L_{\mathrm{LT}}(a_0,a_1)+\eta,\qquad
  \eta=\varepsilon\in\{10^{-3},10^{-6},10^{-9}\}.
\]
This tests the prediction of Theorem~\ref{thm:general-start} when both quantities vary,
\[
  \mathcal T_{\mathrm{LT}}(\ell)=\Omega\!\left(\log\frac{1}{\varepsilon+\eta}\right),\qquad
  \mathcal T_{\mathrm{LT\text{-}LC}}(\ell)=O(1)
  \qquad (\varepsilon+\eta\to0).
\]
Table~\ref{tab:matrix-times} reports median hitting times over the $16$ directions. For both input distributions and both initialisations, the median LT hitting time continues to increase as $\varepsilon$ decreases, while the LT-LC median changes little between the two smallest perturbation sizes.

\clearpage
\begin{table}[!t]
  \caption{\textbf{Training across scales.} We compare both models at $\tau=3000$ with the best scalar LT shared across scales. Gain is the percentage reduction in mixed loss relative to this optimum. Crossing time is the first time LT-LC reaches it.}
  \label{tab:scale-losses}
  \centering
  \small
  \begin{tabular}{@{}lrrrrr@{}}
    \toprule
    Scales & LT minimum & Trained LT & Trained LT-LC & Gain (\%) & Crossing time \\
    \midrule
    $[0.5,5]$ & 0.0676092 & 0.0676092 & 0.0615655 & 8.9391 & 1.3132 \\
    Grid on $[0.5,5]$ & 0.0673965 & 0.0673965 & 0.0613912 & 8.9104 & 1.2105 \\
    \midrule
    $[0.5,1]$ & 0.0493775 & 0.0493775 & 0.0440729 & 10.7429 & 421.6456 \\
    Grid on $[0.5,1]$ & 0.0504014 & 0.0504014 & 0.0450334 & 10.6506 & 405.3134 \\
    \bottomrule
  \end{tabular}
\end{table}

\begin{figure}[!t]
  \centering
  \includegraphics[width=0.88\textwidth]{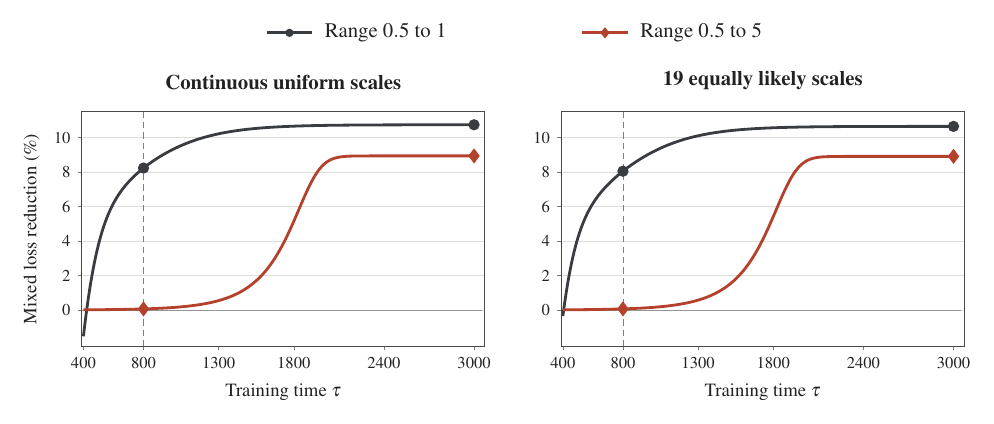}
  \caption{\textbf{Gain over the best shared scalar LT during training.} We compare the reduction in mixed loss under continuous and discrete sampling on $[0.5,1]$ and $[0.5,5]$. The reference is optimised separately for each training distribution.}
  \label{fig:scale-training}
\end{figure}

\subsubsection{Training across input scales}\label{app:experiment-scales}

We now examine how a model trained across input scales performs both on average and at individual scales. We draw one scale $c\sim\nu$ per prompt and share each model's parameters across scales. For each $\nu$, we train LT and LT-LC from $(a_0(0),a_1(0))=(0.3,0.1)$ to $\tau=3000$ with $(n,d,T)=(40,20,2)$. LT-LC learns both loop connection coefficients from zero at $\kappa=0.01$.

We consider two intervals, $[0.5,1]$ and $[0.5,5]$. On each, we sample uniformly either from the full interval or from $19$ equally spaced points including both endpoints. Our reference $\theta^\ast_\nu$ minimises the mixed loss over scalar LT predictors that share one pair of steps across scales. For almost every scalar initialisation and sufficiently small fixed $\kappa>0$, Theorem~\ref{thm:scales} predicts
\[
  \mathcal L_\nu\bigl(\theta_\nu(\tau)\bigr)<\mathcal L_\nu(\theta^\ast_\nu)
  \qquad\text{at some finite }\tau.
\]
We record the first crossing of this minimum by LT-LC and compare both models with it at $\tau=3000$ (Table~\ref{tab:scale-losses}).

Because the mixed loss weights each scale by $c^2$, an average improvement can hide worse predictions at small scales. We therefore compare each trained model with the same $\theta^\ast_\nu$ at individual scales in $[0.5,5]$. We evaluate all $19$ training scales for the discrete distribution and $901$ equally spaced scales for the continuous distribution.

To see how closely discrete training approximates continuous training on $[0.5,5]$, we vary the number of equally spaced scales over $K\in\{3,4,5,7,10,13,19,25,37,49,73\}$, always including both endpoints. We retrain both models and refit the shared LT optimum on each grid, then compare the percentage reductions in mixed loss. For the $19$-point grid, we also evaluate trained LT-LC and $\theta^\ast_\nu$ on the same $100{,}000$ fresh prompts and check whether the $95\%$ confidence interval for the paired loss change contains the population loss change.

\clearpage

The preceding experiments evaluate a finite set of scales. Proposition~\ref{prop:all-scales} goes further by constructing a single LT-LC predictor for each mixture that improves on the shared LT optimum at every positive scale,
\[
  \mathcal L_c(\widehat\theta)<\mathcal L_c(\theta^\ast_\nu)
  \qquad\text{for every }c>0.
\]
For the continuous and $19$-point distributions on $[0.5,5]$, we apply the joint perturbation with $v=0.01$ to $\theta^\ast_\nu$ without retraining. We check the inequality over all $c>0$ for this construction. We then test whether the independently trained LT-LC predictor also improves on $\theta^\ast_\nu$ at each evaluation scale in $[0.5,5]$.

Finally, we strengthen the reference by allowing LT to choose its best pair of steps separately for each $c$. LT-LC still uses a single trained predictor throughout the interval. For almost every scalar initialisation and sufficiently small fixed $\kappa>0$, Corollary~\ref{cor:nearby-scales} predicts that on a sufficiently narrow interval there is a finite training time $\tau_0$ at which
\[
  \mathcal L_c\bigl(\theta_\nu(\tau_0)\bigr)
  <\min_{a_0,a_1}\mathcal L_c(a_0,a_1,0,0)
  \qquad\text{for every }c\in[1-\delta,1+\delta].
\]
We vary the interval radius over $\delta\in\{0,0.001,\ldots,0.06\}$. At each radius we draw $c$ uniformly from the full interval, from a grid of $19$ equally spaced points, or from the two endpoints alone. We train one LT-LC model per radius and distribution from the same initialisation to $\tau=3000$.

For each model, we measure the smallest percentage reduction in loss relative to the separately optimised LT over the entire interval, including scales absent from the training distribution. This tests how far the interval can widen before the advantage disappears at some scale.

\clearpage
\begin{figure}[!t]
  \centering
  \includegraphics[width=\textwidth]{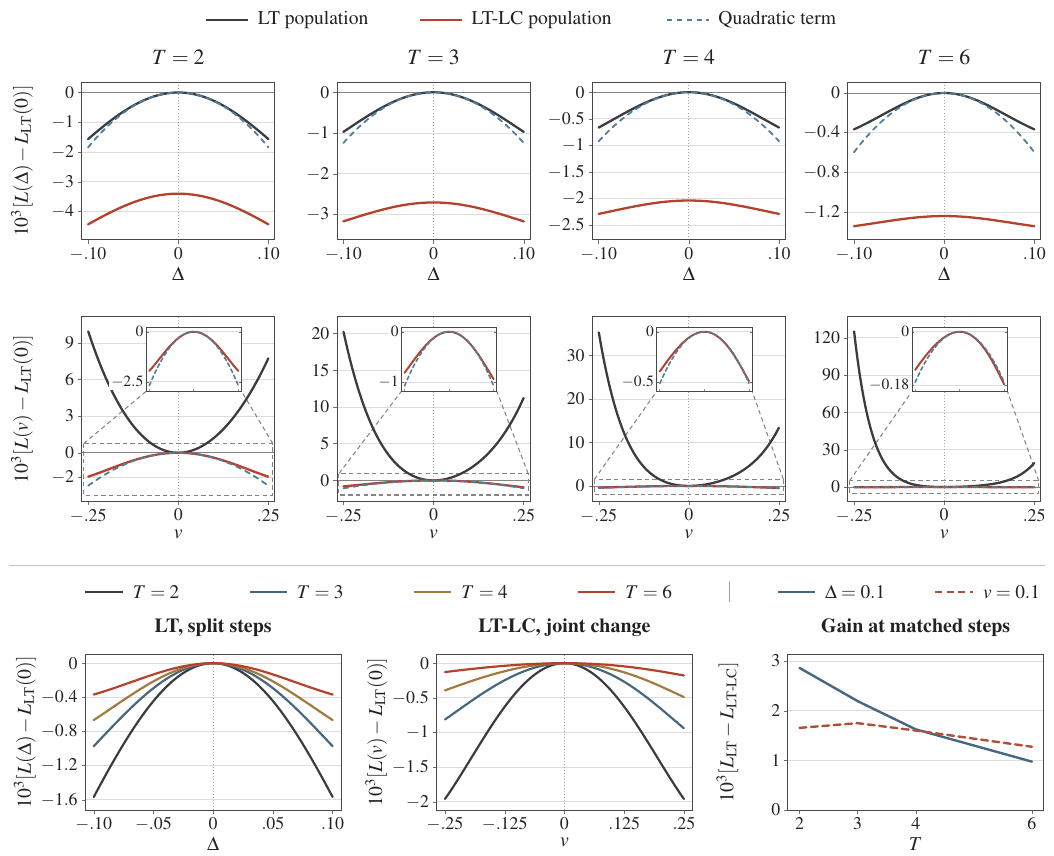}
  \caption{\textbf{Population loss and the effect of loop connections.} The top and middle rows show changes from the best common and distinct LT steps, respectively. Dashed curves give the quadratic approximations for LT in \eqref{eq:equal-split} and LT-LC in \eqref{eq:distinct-descent}. Insets magnify LT-LC. The bottom row compares these two loss changes across $T$ (left, centre) and the gain from loop connections at fixed steps (right).}
  \label{fig:depth-descent}
\end{figure}
\subsubsection{Varying the loop count and input dimension}\label{app:experiment-sizes}

We test Propositions~\ref{prop:equal-descent} and~\ref{prop:distinct-descent} at $(n,d,c)=(40,20,1)$. For each $T\in\{2,3,4,6\}$, we perturb both LT optima without retraining and evaluate the population loss at $201$ equally spaced points along each path.

At the common optimum, both models use $(a-\Delta,a+\Delta)$ for $\Delta\in[-0.1,0.1]$, with $\alpha_0=\alpha_1=0.05$ in LT-LC. At the distinct optimum, both use the steps corresponding to $p(\lambda)=p_\ast(\lambda)+(T-1)v\lambda/T$ for $v\in[-0.25,0.25]$, with $\alpha_0=v/a_0(v)$ and $\alpha_1=0$ in LT-LC. We test both signs because the LT-LC loss need not be symmetric in $v$ for $T>2$.

At the distinct optimum, the quadratic terms have opposite signs. With $K$ from Appendix~\ref{app:second-descent}, we obtain
\[
\mathcal L_{\mathrm{LT}}(v)-\mathcal L_{\mathrm{LT}}(0)
  =\frac{(T-1)^2(2T-1)}{2T}K v^2+O(v^3),\quad
\mathcal L_{\mathrm{LT\text{-}LC}}(v)-\mathcal L_{\mathrm{LT}}(0)
  =-\frac{T-1}{2T}K v^2+O(v^3).
\]

For each $T$, splitting the steps lowers LT loss. Every nonzero $v$ tested raises LT loss and lowers LT-LC loss relative to the distinct optimum (Figure~\ref{fig:depth-descent}). Table~\ref{tab:paired-gains} reports the gains at matched steps. Across all four loop counts and $d\in\{10,20,40,80\}$ with $n=2d$, the maximum relative error of the finite-difference estimates of the coefficients in \eqref{eq:equal-alpha-gradient}--\eqref{eq:distinct-descent} is approximately $1.60\times10^{-5}$ at $h=5\times10^{-4}$.

\clearpage
\begin{table}[!t]
  \centering
  \caption{\textbf{Gain at matched steps, $10^3(\mathcal L_{\mathrm{LT}}-\mathcal L_{\mathrm{LT\text{-}LC}})$.} Each range is the paired mean $\pm 1.96$ times its empirical standard error, computed from the per-prompt differences on $100{,}000$ shared prompts. At $T=6$, both population gains lie outside these ranges. Higher powers of $G$ amplify the effect of rare large eigenvalues.}
  \label{tab:paired-gains}
  \small
  \setlength{\tabcolsep}{0pt}
  \begin{tabular*}{0.90\linewidth}{@{\extracolsep{\fill}}ccccccc@{}}
    \toprule
    \multirow{2}{*}{$T$} & \multicolumn{3}{c}{Split steps, $\Delta=0.1$} & \multicolumn{3}{c}{Joint perturbation, $v=0.1$} \\
    \cmidrule(lr){2-4}\cmidrule(lr){5-7}
    & Population & Paired mean & Range & Population & Paired mean & Range \\
    \midrule
    2 & $2.864$ & $2.875$ & $[2.813,2.938]$ & $1.656$ & $1.639$ & $[1.504,1.775]$ \\
    3 & $2.195$ & $2.200$ & $[2.113,2.288]$ & $1.751$ & $1.746$ & $[1.350,2.143]$ \\
    4 & $1.626$ & $1.624$ & $[1.513,1.735]$ & $1.603$ & $1.514$ & $[0.862,2.166]$ \\
    6 & $0.976$ & $0.921$ & $[0.882,0.960]$ & $1.276$ & $0.441$ & $[0.319,0.564]$ \\
    \bottomrule
  \end{tabular*}
\end{table}

\subsection{Numerical ICL with causal Transformers}\label{app:experiment-numerical}

\paragraph{Experimental setup.}
We compare LT and LT-LC on the noiseless linear regression task used by \citet{garg2022what} and \citet{yang2024looped}. For each prompt, we independently draw a task vector $w^\ast$, $n=40$ context inputs $x_1,\ldots,x_n$ and a query $x_q$ from $\N(0,I_d)$ with $d=20$. The same linear function $f_{w^\ast}(x)=x^\top w^\ast$ generates all labels within a prompt. We present the sequence $(x_1,y_1,\ldots,x_n,y_n,x_q)$, where $y_i=f_{w^\ast}(x_i)$. At each $x_i$, the causal Transformer predicts $y_i$ using only $x_i$ and the $i-1$ preceding examples. At $x_q$, it uses all $40$ examples to predict the withheld label $y_q=f_{w^\ast}(x_q)$.

We train both models for $500{,}000$ steps at each $T\in\{16,20\}$. Training loss averages the squared prediction error over all $n+1=41$ input positions. Last context loss averages the squared error at the final query across validation prompts. We divide both losses by $d$ and record training loss every $100$ steps and last context loss every $1{,}000$ steps.

\paragraph{Minimum expected loss at a single position.}
After $k$ examples, let $P_k$ be the orthogonal projector onto the span of $x_1,\ldots,x_k$, with $P_0=0$. To see why the minimum expected normalised squared error is $(d-\min\{k,d\})/d$, decompose the task vector as
\[
  w^\ast=P_k w^\ast+(I_d-P_k)w^\ast.
\]
The labels $y_i=x_i^\top w^\ast$ for $i\le k$ determine the first component. Indeed, they give the inner product of $w^\ast$ with every linear combination of the observed inputs. The second component is orthogonal to every observed input, so it contributes nothing to these labels.

Conditional on the observed inputs, the two components are independent because they are orthogonal projections of a standard Gaussian vector. Thus, even after observing the labels, $(I_d-P_k)w^\ast$ has mean zero and covariance $I_d-P_k$. For an independent input $x$, the target is
\[
  x^\top w^\ast = x^\top P_k w^\ast + x^\top(I_d-P_k)w^\ast.
\]
The first term is the conditional mean. The second term has conditional mean zero and variance $x^\top(I_d-P_k)x$. Thus the cross term vanishes when we expand the squared error and take the conditional expectation. For any prediction $\widehat y$ based on the examples and $x$,
\[
  \E\!\left[(\widehat y-x^\top w^\ast)^2
     \,\middle|\, (x_i,y_i)_{i=1}^k,x\right]
  =(\widehat y-x^\top P_k w^\ast)^2+x^\top(I_d-P_k)x.
\]
Choosing $\widehat y=x^\top P_k w^\ast$ makes the first term zero. To average the remaining term over $x\sim\N(0,I_d)$, use $\E_x[xx^\top]=I_d$ to obtain
\[
  \frac1d\E_x\!\left[x^\top(I_d-P_k)x\right]
  =\frac1d\operatorname{tr}\!\left((I_d-P_k)\E_x[xx^\top]\right)
  =\frac{d-\operatorname{rank}(P_k)}{d}
  =\frac{d-\min\{k,d\}}{d}.
\]
The last equality holds almost surely because independent Gaussian inputs span a space of dimension $\min\{k,d\}$.

\paragraph{Averaging over positions.}
The same prediction rule attains the minimum at every position. Each of the first $d$ examples removes one unknown direction, after which the labels determine $w^\ast$ exactly. Thus for $n\ge d$ the minimum expected last context loss is zero, while the minimum expected training loss is
\[
  \frac{1}{n+1}\sum_{k=0}^{n}\frac{d-\min\{k,d\}}{d}
  =\frac{d+(d-1)+\cdots+1}{d(n+1)}
  =\frac{d+1}{2(n+1)}.
\]
For $n=2d$ this equals $\tfrac14+\tfrac{1}{4(2d+1)}$, which is $21/82\approx 0.2561$ at $d=20$ and converges to $0.25$ as $d\to\infty$. These are population minima. Individual training batches can fall below the expected training minimum.

\clearpage
\begin{table}[!t]
  \centering
  \caption{\textbf{Computational overhead of loop connections on NVIDIA A100 GPUs.} Figure~\ref{fig:language-diagnostics}d reports the increases ($\Delta$) in latency and GPU memory relative to LT.}
  \label{tab:language-costs}
  \small
  \setlength{\tabcolsep}{0pt}
  \renewcommand{\arraystretch}{1.10}
  \begin{tabular*}{0.80\linewidth}{@{\extracolsep{\fill}}crrrrrr@{}}
    \toprule
    & \multicolumn{3}{c}{Latency (ms)} & \multicolumn{3}{c}{GPU memory (GiB)} \\
    \cmidrule(lr){2-4}\cmidrule(l){5-7}
    $T$ & LT & LT-LC & $\Delta$ (\%) & LT & LT-LC & $\Delta$ (GiB) \\
    \midrule
    $4$ & 172.73 & 175.13 & 1.39 & 9.809 & 9.823 & 0.014 \\
    $6$ & 249.37 & 252.58 & 1.29 & 13.019 & 13.037 & 0.018 \\
    $8$ & 325.36 & 329.87 & 1.39 & 16.226 & 16.257 & 0.031 \\
    \bottomrule
  \end{tabular*}
\end{table}

\subsection{Language modelling experiments}\label{app:language}

\subsubsection{Training and evaluation}\label{app:language-protocol}

\paragraph{Models.}
Following \citet{bae2025mor}, we use the SmolLM configuration \citep{benallal2024smollm} and match the backbone, data order and training schedule at each $T$. The ten shared layers contain 117.99M parameters. We count these weights once per loop and the input embedding and output head only once. This gives an effective parameter count of approximately $212+(T-1)\times 117.99$ million, reaching 1.04B at $T=8$. LT-LC caches $B_j(H)-H$ as described in Section~\ref{sec:lc-blocks}. Learning one loop connection coefficient per layer and transition adds $10(T-1)$ parameters.

\paragraph{Pretraining.}
For the $T=4,6,8$ comparisons in Table~\ref{tab:language-results}, we train from scratch on deduplicated FineWeb-Edu and reserve a separate validation shard. We run $19{,}072$ steps with $256$ sequences of $2{,}048$ tokens on eight 40\,GB A100 GPUs using BF16 and FlashAttention-2 \citep{dao2024flashattention2}. We use AdamW \citep{loshchilov2019adamw} with $(\beta_1,\beta_2)=(0.9,0.95)$ and weight decay $0.1$. After $952$ warmup steps the learning rate follows a cosine schedule from $0.003$ to $0.0003$.

\paragraph{Evaluation.}
We average NLL over valid targets in $4{,}096$ held-out blocks. Using the Language Model Evaluation Harness \citep{gao2024harness}, we evaluate each model on LAMBADA \citep{paperno-etal-2016-lambada}, HellaSwag \citep{zellers-etal-2019-hellaswag}, PIQA \citep{bisk2020piqa}, WinoGrande \citep{sakaguchi2020winogrande} and ARC \citep{clark2018arc}. The reported mean gives equal weight to all five benchmarks.
We use the same $T=8$ models for Figures~\ref{fig:residual-comparison}d and~\ref{fig:language-diagnostics}b, with LT-LC coefficients learnt from $-1$. Figure~\ref{fig:residual-comparison}d pools the $2{,}047$ valid positions of $128$ held-out sequences before computing RMS. Figure~\ref{fig:language-diagnostics}b averages per-sequence RMS over $32$ held-out sequences of $2{,}048$ positions each.

\subsubsection{Comparison with residual scaling}\label{app:language-scaling}

\paragraph{Experimental setup.}
Figure~\ref{fig:language-diagnostics}c compares LT, LT with residual scaling and LT-LC in a separate experiment with $T=3$ loops and $D=10$ shared layers. We train all three models on the first $12$ FineWeb-Edu shards in the same order, with untied input embeddings and output weights. On each of four A100 GPUs, we accumulate $32$ microbatches of eight sequences, giving $1{,}024$ sequences of $2{,}048$ tokens per step. We use $238$ warmup steps and a cosine schedule with a horizon of $4{,}768$ steps. We evaluate all three models at step $2{,}856$ (about 6B tokens) on the same $4{,}096$ held-out blocks as in Table~\ref{tab:language-results}.

\paragraph{Residual updates.}
LT adds each residual at unit weight. The residual scaling baseline multiplies each residual update by $1/T=1/3$ \citep{wang2026loopmup}. LT-LC keeps the full update and fixes $\alpha_j=-1$ for every layer and loop transition in \eqref{eq:lc-tokens}. Starting in the second loop, each layer subtracts its own previous residual before computing a replacement.

\paragraph{Results.}
We report the mean NLL over valid next-token targets and compute perplexity as $\exp(\mathrm{NLL})$. Relative to residual scaling, LT-LC reduces perplexity by $1-20.6243/20.8727\approx 1.19\%$. The corresponding reduction in validation NLL is $\log(20.8727/20.6243)\approx 0.01197$.

\subsubsection{Computational overhead}\label{app:language-overhead}
Table~\ref{tab:language-costs} reports latency and GPU memory for both models. At each $T$, we divide the latency increase by the LT latency and report the memory increase in GiB. Figure~\ref{fig:language-diagnostics}d summarises these differences.

\clearpage
\section{Extended Related Work}\label{app:extended-related-work}

\subsection{In-Context Learning with Looped Transformers}

\citet{yang2024looped} showed that looped Transformers can learn regression algorithms in context and studied how performance varies with the number of layers per loop. Their model adds the original embedded prompt to the hidden state before each pass through the shared stack. A loop connection acts inside the stack. Each layer receives its own update from the preceding loop, so the information it reuses depends on what it computed on the previous pass. Section~\ref{sec:experiment-numerical} compares LT and LT-LC at matched loop counts on the linear regression task of \citet{garg2022what}.

For a single shared linear attention layer, \citet{gatmiry2024can} characterised population minimisers that implement multiple steps of preconditioned gradient descent and proved convergence guarantees for gradient flow. \citet[Appendix~A.3]{huang2025transformers} sharpened the loss bound for isotropic Gaussian inputs and sufficiently long contexts. For logistic regression, \citet{zhang2026normalized} showed that a softmax attention layer trained to reproduce one gradient step can implement normalised gradient descent when applied repeatedly.

Looped language models also admit an optimisation interpretation. In OperLoop, the shared layers predict a target at each depth, and a gradient step on a local objective updates the hidden state \citep{huang2026optimizers}. In our linear model, every layer evaluates the gradient of the same least-squares loss $R_{X,y}$ on the prompt. With two layers per loop, a loop connection combines gradients evaluated at two successive estimates. Varying only the loop connection coefficients recovers several classical two-step methods (Theorem~\ref{thm:two-step}).

\citet{gatmiry2024role} studied how depth and weight sharing affect expressivity and robustness when input covariances vary in condition number. In Theorem~\ref{thm:scales}, every covariance $c^2 I_d$ has condition number one. Changing $c$ rescales the gradient by $c^2$, so a single pair of learned steps must work across prompts with different gradient magnitudes.

\subsection{Optimisation and learnability of in-context algorithms}

\citet{ahn2023transformers} and \citet{mahankali2024one} characterised when gradient descent and its preconditioned variants are optimal for single-layer linear attention. \citet{ahn2023transformers} also studied the structure of global minimisers in two-layer models with symmetric weights and identified approximate stationary points in deeper models. For a single layer, \citet{zhang2024trained} proved global convergence of population gradient flow under suitable initialisation. Later work examined invariant sets and saddles \citep{lu2024dynamical} and the dependence of training dynamics on the attention parameterisation \citep{zhang2025training}.

For noiseless regression with randomly rotated structured covariances, \citet{bordelon2026theory} showed that tied and untied models initialised at the same scalar matrix follow identical loss trajectories up to a rescaling of time. Our two LT steps likewise remain equal from a common start. LT-LC improves on the best common step without breaking this symmetry (Theorem~\ref{thm:common-start}). At that step, both LT gradients vanish, yet increasing the LC coefficients from zero lowers the loss to first order (Proposition~\ref{prop:equal-descent}).

With noisy context labels, extra loops at test time can increase risk even under stable recurrent dynamics \citep{xiao2026overthinking}. Theorems~\ref{thm:common-start} and~\ref{thm:general-start} fix the loop count $T$ and compare training times to a common target. Appendix~\ref{app:noisy} studies the effect of noise at fixed $T$.

\subsection{Reusing residual updates across loops}

ARLoop attends to a window of residual blocks along depth \citep{yao2026arloop}. LoopRes distinguishes visits to shared layers using learned keys for recent outputs \citep{zhao2026loopres}. Loopback separates the stack input and combines updates via attention with a geometric decay prior \citep{ouyang2026loopback}. LC selects the same layer's previous update and weights it by a signed coefficient in \eqref{eq:lc-tokens}.

DeltaLoop rescales the component of each attention head's output aligned with its previous direction before the output projection \citep{chai2026deltaloop}. LC acts on the entire layer's input before attention. For example, $\alpha_0=-1$ removes layer~0's previous update while preserving the intervening update from layer~1.

Loop-$\mu$P scales residual branches by $1/(T\sqrt{D})$ to transfer hyperparameters across loop counts and depths \citep{wang2026loopmup}. Figure~\ref{fig:language-diagnostics}c compares scaling each update by $1/T$ with LC at $-1$, which replaces the previous update with the new one at full strength.

\end{document}